\documentclass[10pt,twocolumn,letterpaper]{article}

\usepackage[pagenumbers]{cvpr} 

\definecolor{cvprblue}{rgb}{0.21,0.49,0.74}
\usepackage[pagebackref,breaklinks,colorlinks,allcolors=cvprblue]{hyperref}

\usepackage{booktabs}
\usepackage{makecell}
\usepackage{pifont}
\usepackage[table]{xcolor}
\usepackage{graphicx}
\usepackage{multirow}
\usepackage{tabularx,array}

\usepackage{longtable}
\usepackage{array}

\def\confName{CVPR}
\def\confYear{2027}

\title{Unknown Sources, Known Ancestors: Benchmarking Hierarchical Open-Set Synthetic Image Source Attribution}

\author{
Meiling Li$^{1}$ \quad
Pietro Bongini$^{2}$ \quad
Kai Zeng$^{2}$ \quad
Zhenxing Qian$^{1}$ \quad
Xinpeng Zhang$^{1}$ \\
Benedetta Tondi$^{2}$ \quad
Mauro Barni$^{2}$ \\[3pt]
$^{1}$Fudan University \qquad
$^{2}$University of Siena
}

\begin{document}
\maketitle

\begin{abstract}
Passive synthetic image source attribution (SIA) seeks to identify the generating source from observable forensic evidence. However, source identity is hierarchical: an unseen generator instance may still belong to a known family and generation paradigm. Existing benchmarks primarily adopt fixed-granularity labels, limiting the evaluation of what remains attributable under source novelty. To address this gap, we introduce HieraSIA-Bench, comprising 1.828 million synthetic images from 183 generator instances across 54 families and 3 generation paradigms. Our hierarchical evaluation protocol distinguishes known instances (Known), unseen instances within known families (U-L3), and unseen families within known paradigms (U-L2). We systematically evaluate classifier-based and reference-based approaches under sample-only source access, assessing valid-ancestor identification, unknown-source rejection, full-path correctness, and cross-level prediction consistency. Experiments reveal that strong known-source identification does not guarantee reliable ancestor recovery: a classifier achieving 97.14\% family-level accuracy on Known queries attains only 39.98\% on U-L3. At a 95\% known-validation acceptance target, its full-path correctness reaches only 7.81\% on U-L3 and 11.22\% on U-L2. Moreover, independently inferred reference-based predictions can be hierarchically inconsistent even when derived from shared evidence. These findings demonstrate that hierarchical attribution reliability cannot be adequately characterized by isolated identification and rejection metrics. The HieraSIA-Bench dataset is available \href{https://huggingface.co/datasets/Meilinger00/HieraSIA-Bench}{here}.
\end{abstract}

\vspace{-4mm}

\section{Introduction}
\label{sec:introduction}

The rapid evolution of image generation has produced an increasingly diverse landscape of generative adversarial networks (GANs), diffusion and flow-matching models, and autoregressive (AR) models, spanning numerous families and model variants. Beyond distinguishing synthetic from real images, passive synthetic image source attribution (SIA) seeks to identify the generating source from observable forensic evidence, without relying on embedded provenance signals~\cite{marra2019gans,li2026survey}. Existing approaches broadly follow two paradigms: learning source-discriminative representations from labeled images~\cite{yang2022deepfake,bui2022repmix,sha2023defake,zhu2025maid} and comparing queries with source-associated references in a feature space~\cite{cioni2024clip,nguyen2025fsd,yang2025modelsynthesis,li2026refprint,wang2026lida,wu2026few}. Prior datasets and studies examined unseen generators and configurations~\cite{yang2023progressive,wu2026few}, semantic variation and distribution shifts~\cite{bertazzini2025dragon,mou2026imageattributionbench}, and post-processing robustness~\cite{bongini2025wild}. Recent work has also explored hierarchical source relationships for incremental attribution and coarse-to-fine identification~\cite{qin2026increfa,wang2026dna}. Nevertheless, differences in source definitions and evaluation protocols limit systematic assessment of what remains attributable when the exact generating source is unseen.

\begin{figure}[t]
    \centering
    \includegraphics[width=\linewidth]{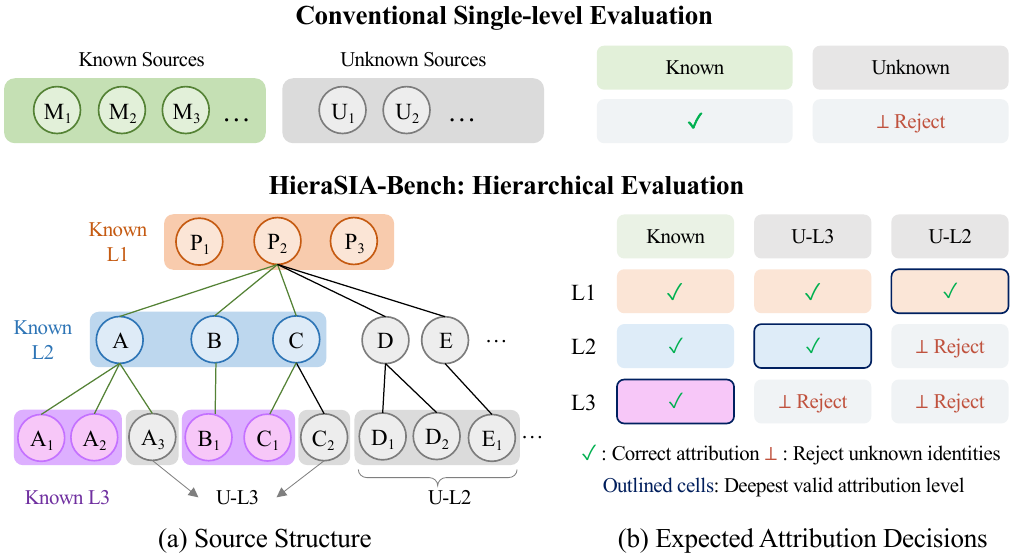}
    \caption{Hierarchical structural novelty in source attribution. (a) Conventional single-level evaluation distinguishes known and unknown sources, whereas HieraSIA-Bench organizes source identities into generation paradigms (L1), model families (L2), and model instances (L3). (b) Expected decisions under three source-knowledge conditions.}
    \label{fig:motivation}
    \vspace{-5mm}
\end{figure}

\begin{table*}[t]
    \centering
    \caption{Comparison of representative synthetic image attribution datasets. Image counts exclude real samples; source units follow their original definitions. DM denotes diffusion/flow models.}
    \label{tab:dataset_comparison}
    \footnotesize
    \resizebox{\textwidth}{!}{
    \begin{tabular}{rccll}
        \hline
        \textbf{Dataset} & \textbf{\# Synth.} & \textbf{Paradigms} & \textbf{Source Structure} & \textbf{Evaluation Focus} \\
        \hline
        Attribution88~\cite{bui2022repmix} & 0.924M & GAN & 7 architectures; 77 models & Architecture identification; cross-instance / semantic \\
        DNA-Det~\cite{yang2022deepfake} & 0.668M & GAN & 10 architectures; 59 models & Architecture identification; cross-configuration \\
        OSMA~\cite{yang2023progressive} & 0.281M & GAN & 67 models & Open-set model identification \\
        WILD~\cite{bongini2025wild} & 0.020M & GAN, DM & 20 generators & Open-set identification; robustness \\
        ImageAttributionBench~\cite{mou2026imageattributionbench} & $\approx$0.620M & DM, AR & 31 generator labels & Semantic shifts; degradation \\
        DRAGON~\cite{bertazzini2025dragon} & 2.600M & DM & 25 generator labels & Prompt-structured detection / attribution \\
        OmniFake~\cite{wu2026few} & $\approx$1.170M & GAN, DM, AR & 45 categories & Few-shot novel-source enrollment \\
        IABench~\cite{qin2026increfa}
        & 0.519M & GAN, DM, AR & 28 generator labels & Incremental open-set attribution \\
        DNA-30K~\cite{wang2026dna} & 0.027M & DM & 6 families; 24 models & Family screening; within-family identification \\
        \hline
        \textbf{HieraSIA-Bench} & \textbf{1.828M} & \textbf{GAN, DM, AR} & \textbf{3 paradigms; 54 families; 183 models} & \textbf{(ancestor) source identification + rejection} \\
        \hline
    \end{tabular}}
    \vspace{-4mm}
\end{table*}

A key observation is that source identity can be defined at multiple, hierarchically related levels. A generated image can be attributed to its generation paradigm (L1), model family (L2), or specific model instance (L3). As illustrated in \cref{fig:motivation}, an unseen instance may still belong to a known family, while an unseen family may belong to a known paradigm. Thus, a source unknown at one level may remain identifiable at a coarser level. Conventional single-level evaluation, which typically focuses on identifying enrolled sources or rejecting unseen ones, does not fully capture this distinction. Hierarchical attribution instead requires \textit{identifying valid known ancestors} while \textit{rejecting unsupported finer-grained identities}. Crucially, both decisions must be correct for the same query, and predictions across levels should respect the source hierarchy. This motivates an evaluation that goes beyond individual identification and rejection metrics to assess the completeness and consistency of hierarchical attribution.

To address this gap, we introduce \textbf{HieraSIA-Bench}, a large-scale benchmark for hierarchical and open-set synthetic image source attribution. By integrating heterogeneous datasets and newly generated images, reconciling source identities, and auditing their provenance, we establish an evidence-grounded three-level source taxonomy. The benchmark comprises \textbf{1,828,000 synthetic images} from \textbf{183 model instances}, spanning \textbf{54 families} and \textbf{three generation paradigms}. More importantly, we define three source-knowledge conditions with distinct attribution targets (\cref{fig:motivation}): \textbf{Known}, requiring identification at all three levels; \textbf{U-L3}, involving unseen instances within known families and requiring L1/L2 identification with L3 rejection; and \textbf{U-L2}, involving unseen families within known paradigms and requiring L1 identification with L2/L3 rejection. All held-out instances are excluded from benchmark training, validation, reference enrollment, and threshold calibration. These conditions enable systematic evaluation of the deepest valid known source identity and the rejection of unsupported finer-grained identities.

We benchmark representative classifier-based and reference-based approaches under sample-only source access, examining source identification, unknown-source rejection, and hierarchical attribution reliability. Our experiments reveal that strong identification performance on enrolled sources does not necessarily translate into reliable recovery of known ancestors under source novelty. Moreover, independently inferred source identities can be hierarchically inconsistent, even when derived from shared reference evidence. These findings demonstrate the importance of evaluating not only individual attribution decisions, but also their joint correctness and consistency across source levels. Our contributions are threefold:

\begin{itemize}
    \item \textbf{A hierarchical structural open-set evaluation protocol.} We define Known, U-L3, and U-L2 conditions to assess valid-ancestor identification and finer-level rejection, both individually and jointly, under different levels of structural source novelty.
    \item \textbf{A large-scale, evidence-grounded attribution benchmark.} We integrate heterogeneous synthetic-image collections, reconcile source identities, and construct a three-level taxonomy supporting structural source holdouts.
    \item \textbf{A systematic diagnostic evaluation of hierarchical attribution.} We benchmark representative attribution approaches, revealing limitations in known-ancestor recovery, unknown-source rejection, joint attribution correctness, and hierarchical prediction consistency.
\end{itemize}

\section{Related Work}
\label{sec:related_work}

\subsection{Attribution Datasets and Source Identity}

Synthetic image attribution datasets differ in generator coverage, source granularity, and evaluation settings, as summarized in \cref{tab:dataset_comparison}. Early GAN-focused resources, including Attribution88~\cite{bui2022repmix}, DNA-Det~\cite{yang2022deepfake}, and OSMA~\cite{yang2023progressive}, investigate architecture-level attribution and generalization across generator instances or configurations. Subsequent datasets extend generator coverage and evaluation scope. WILD~\cite{bongini2025wild} supports open-set attribution and post-processing robustness, while DRAGON~\cite{bertazzini2025dragon} and ImageAttributionBench~\cite{mou2026imageattributionbench} provide resources for studying diverse diffusion models and semantic distribution shifts, respectively. More recent resources include OmniFake~\cite{wu2026few}, IABench~\cite{qin2026increfa}, and DNA-30K~\cite{wang2026dna}, supporting few-shot source enrollment, temporally incremental attribution, and coarse-to-fine family/model identification.

\begin{figure*}[t!]
    \centering
    \includegraphics[width=\textwidth]{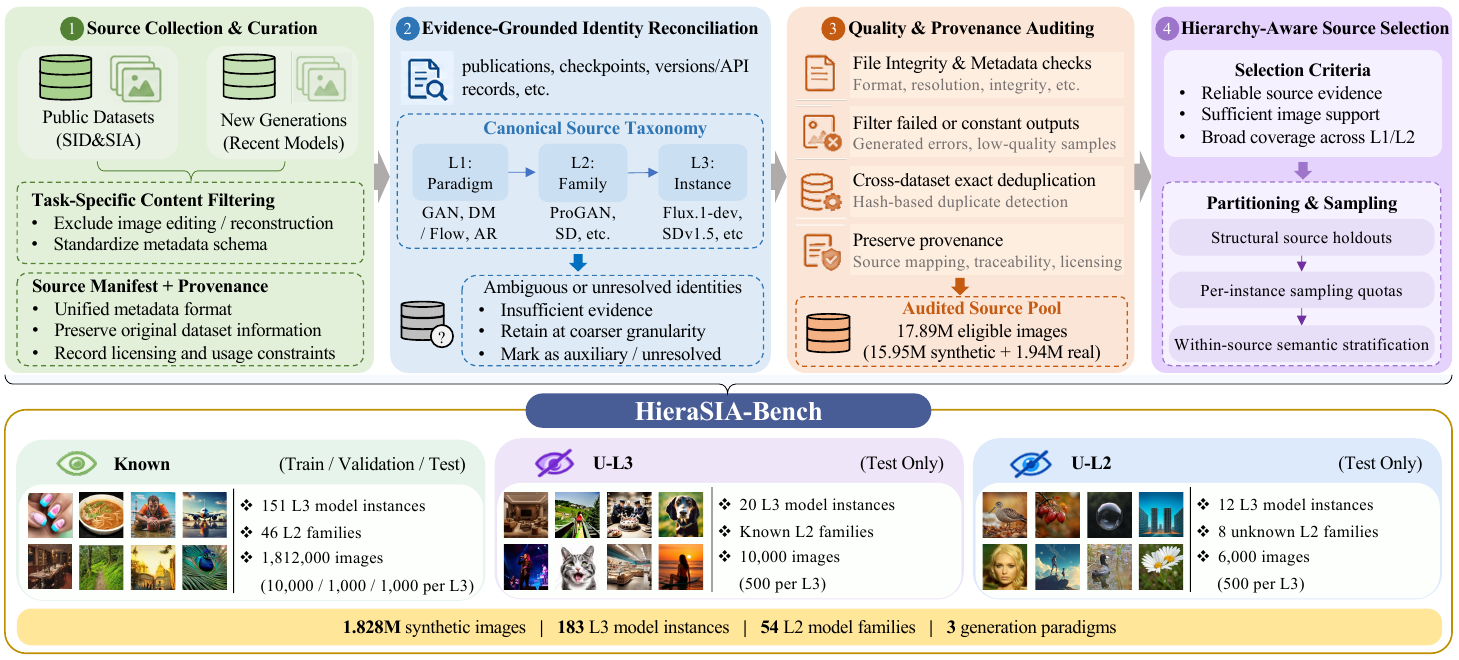}
    \caption{Construction of HieraSIA-Bench. Heterogeneous image collections undergo source-identity reconciliation and quality auditing, followed by hierarchy-aware source selection and sampling.} 
    \label{fig:construction_pipeline}
    \vspace{-4mm}
\end{figure*}

Beyond differences in coverage and evaluation scope, source labels may represent different levels of generator identity. For example, an architecture-level label (e.g., ProGAN in Attribution88~\cite{bui2022repmix}) may encompass multiple independently trained generators, whereas a model-specific label (e.g., CogView4 in OmniFake~\cite{wu2026few}) refers to an identifiable generator model. Moreover, similar labels do not necessarily identify the same generator, while distinct labels may refer to a common underlying source. Establishing a consistent source taxonomy therefore requires reconciling source identities using model lineage. 

\subsection{Attribution Methods and Source Access}

Passive SIA methods broadly follow two paradigms~\cite{li2026survey}. \emph{Classifier-based} methods learn source-discriminative representations or decision functions from labeled images~\cite{xuan2019scalable,yang2022deepfake,bui2022repmix,sha2023defake}, whereas \emph{reference-based} methods compare queries with source-associated evidence, including reference images, feature distributions, or resynthesized outputs~\cite{cioni2024clip,li2024handcrafted,nguyen2025fsd,yang2025modelsynthesis,wang2026lida,li2026refprint}. Beyond these methodological distinctions, attribution approaches differ in their access to candidate generators. White-box methods may exploit model parameters or internal components~\cite{albright2019inversion,hirofumi2022did,wang2026dna}. Black-box methods may query candidate generators without accessing their internals~\cite{bongini2025training,bongini2026source}, whereas sample-only methods rely on pre-collected, source-labeled images.

Open-set attribution methods further involve different assumptions about source enrollment and adaptation. POSE~\cite{yang2023progressive} and BOSC~\cite{wang2025bosc} investigate attribution and rejection under unseen generator configurations or architectures. Other approaches accommodate novel sources through enrollment or adaptation: OmniDFA~\cite{wu2026few} uses few-shot references, while IncreFA~\cite{qin2026increfa} exploits hierarchical relationships for temporally incremental attribution. These studies address complementary aspects of source novelty but differ in their attribution objectives and source-access assumptions. In contrast, HieraSIA-Bench fixes the enrolled source hierarchy and evaluates unseen instances and families under sample-only source access. Its protocol assesses both valid-ancestor identification and finer-level rejection, also examining the consistency of predictions across source levels.

\begin{figure*}[t]
    \centering
    \includegraphics[width=\textwidth]{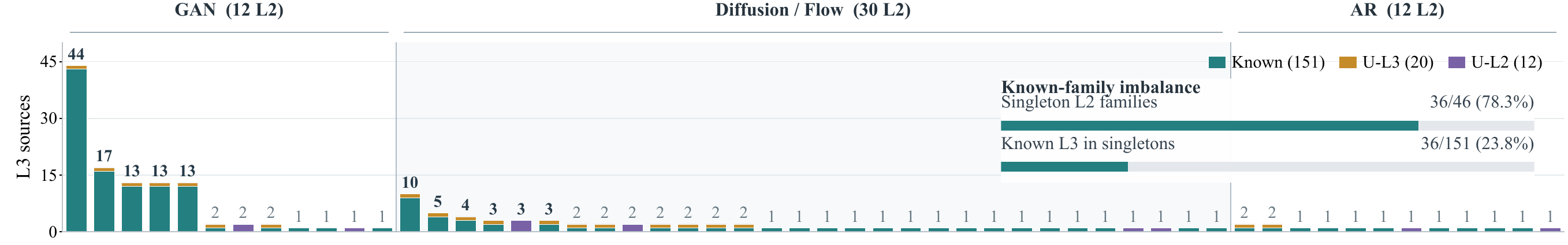}
    {\small (a) Hierarchical source composition\par}
    \includegraphics[width=\textwidth]{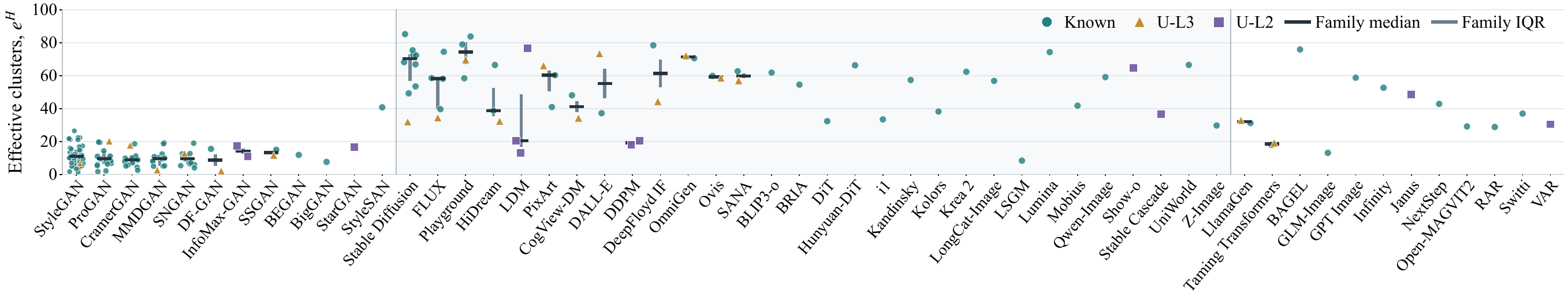}
    {\small (b) Semantic diversity across model families\par}
    \caption{Hierarchical source composition and semantic diversity of HieraSIA-Bench. (a) Distribution of 183 L3 instances across 54 L2 families and 3 generation paradigms, partitioned into Known, U-L3, and U-L2. (b) Effective semantic cluster counts of individual L3 instances, with family-level medians and interquartile ranges (IQRs; 25th--75th percentiles), which reflects between-instance variation.}
    \label{fig:benchmark_statistics}
    \vspace{-3mm} 
\end{figure*}

\section{HieraSIA-Bench}
\label{sec:hierasia}

As displayed in \cref{fig:construction_pipeline}, HieraSIA-Bench is constructed through four stages: data collection and curation, evidence-grounded source-identity reconciliation, quality and provenance auditing, and hierarchy-aware source selection and sampling. Each stage is introduced as below.

\subsection{Data Collection and Curation}
\label{sec:data_collection}

We integrate existing synthetic-image detection and attribution datasets with images from recent generators underrepresented in these collections. For reused images, we preserve original source labels and available provenance metadata. For newly generated images, they share a common prompt pool, and we record model or API identifiers, versions, prompts, seeds, and generation settings. We organize the collected images into a unified manifest linking original records to reconciled source identities, while preserving available licensing and usage restrictions. The primary attribution task focuses on fully synthesized images, excluding editing, translation, or reconstruction outputs. Real-image records are retained separately for auditing. 

\subsection{Image Auditing and Quality Control}
\label{sec:data_audit}

We inspect image readability, formats, dimensions, and metadata consistency, and exclude failed generations such as blank, near-constant, and safety-blocked outputs. Conflicting source annotations are reviewed during identity reconciliation. Byte-identical images are deduplicated across collections using file hashes while preserving provenance. Potential perceptual near-duplicates are examined separately, although exhaustive removal of visually similar or re-encoded images is not claimed. After eligibility filtering and duplicate reconciliation, the audited pool contains approximately 17.89 million images, including 15.95 million synthetic and 1.94 million real images. The final benchmark is selected from this pool based on source-identity reliability, image availability, and hierarchical coverage.

\begin{table}[t]
    \centering
    \caption{Source collections represented in HieraSIA-Bench}
    \label{tab:source_collections}
    \footnotesize
    \resizebox{\columnwidth}{!}{%
    \begin{tabular}{lclc}
        \toprule
        \multicolumn{2}{c}{\textbf{Attribution-oriented Dataset}} &
        \multicolumn{2}{c}{\textbf{Detection-oriented Dataset}} \\
        \cmidrule(lr){1-2}\cmidrule(l){3-4}
        \textbf{Collection} & \textbf{Year} &
        \textbf{Collection} & \textbf{Year} \\
        \midrule
        Attribution88~\cite{bui2022repmix} & 2022 &
        FakeImageDataset~\cite{lu2023seeing} & 2023 \\
        DNA-Det~\cite{yang2022deepfake} & 2022 &
        GenImage~\cite{zhu2023genimage} & 2023 \\
        AbadyBench~\cite{abady2024siamese} & 2024 &
        DRCT-2M~\cite{chen2024drct} & 2024 \\
        DRAGON~\cite{bertazzini2025dragon} & 2025 &
        ARForensics~\cite{zhang2025d3qe} & 2025 \\
        DARG~\cite{damm2026prada} & 2026 &
        Co-Spy-Bench~\cite{cheng2025cospy} & 2025 \\
        IABench~\cite{qin2026increfa} & 2026 &
        CommunityForensics~\cite{park2025community} & 2025 \\
        ImageAttributionBench~\cite{mou2026imageattributionbench} & 2026 &
        DFBench~\cite{wang2025dfbench} & 2025 \\
        OmniFake~\cite{wu2026few} & 2026 &
        OpenFake~\cite{livernoche2025openfake} & 2025 \\
        & &
        WildFake~\cite{hong2025wildfake} & 2025 \\
        \midrule
        \multicolumn{4}{@{}l}{\textbf{General collections}} \\
        ShareGPT-4o~\cite{chen2025sharegpt4o} & 2025 &
        Kempner FLUX.2~\cite{naeem_khoshnevis_2026} & 2026 \\
        \midrule
        \multicolumn{4}{@{}l}{\textbf{Additional generation:} Self-Generated Subset} \\
        \bottomrule
    \end{tabular}}
    \vspace{-8mm}
\end{table}

\subsection{Evidence-Grounded Source Taxonomy}
\label{sec:taxonomy}

For an image $x$ with a resolved source, we define its hierarchical identity as
\begin{equation}
    y(x)=\bigl(y^{(1)}(x),y^{(2)}(x),y^{(3)}(x)\bigr),
    \label{eq:source_hierarchy}
\end{equation}
where \textbf{L1} denotes the generation paradigm (GAN, diffusion/flow, or AR), \textbf{L2} a model family or lineage, and \textbf{L3} an identifiable model instance or version. Each L3 instance maps to one L2 family, and each L2 family belongs to one L1 paradigm. Family membership follows documented model lineage rather than architectural resemblance alone.


\subsection{Hierarchy-Aware Partitioning and Sampling}
\label{sec:benchmark_partitioning}

We select sources with documented identities and sufficient valid images, seeking broad coverage across model families and generation paradigms. Entire L3 sources are assigned to evaluation conditions before image sampling. Known comprises 151 enrolled instances from 46 L2 families. U-L3 holds out 20 instances within known families, each with at least one enrolled sibling. U-L2 holds out 12 instances from 8 families absent from Known but belonging to known paradigms. Together, these populations comprise 183 L3 instances from 54 L2 families across 3 generation paradigms. \Cref{tab:source_collections} summarizes the 20 source collections represented in the final benchmark. 

Afterwards, we sample 12,000 images per Known instance, allocated as 10,000/1,000/1,000 for training, validation, and testing. Each unknown instance contributes 500 test images. To approximately preserve each Known source's empirical semantic distribution across splits, we use frozen OpenCLIP ViT-g/14 features~\cite{cherti2023reproducible} and a shared spherical $k$-means codebook ($K=256$). Images are sampled with approximately proportional cluster quotas, using dataset origin, image format, and resolution as secondary balancing criteria. The resulting benchmark contains 1,828,000 synthetic images, comprising 1,812,000 Known images and 16,000 test-only images from U-L3 (10,000 queries) and U-L2 (6,000 queries). 

\subsection{Benchmark Statistics}
\label{sec:benchmark_statistics}

HieraSIA-Bench comprises model instances from 110 GANs, 59 diffusion/flows, and 14 ARs, distributed across 12, 30, and 12 model families, respectively (\cref{fig:benchmark_statistics}(a)). The enrolled hierarchy exhibits substantial family-size imbalance: 36 of the 46 known families contain only one enrolled instance, while the remaining ten account for 115 instances, including 43 in the largest family. Consequently, singleton families represent 78.3\% of enrolled L2 classes but only 23.8\% of known test queries. Semantic diversity also varies considerably across sources (\cref{fig:benchmark_statistics}(b)). Using a shared OpenCLIP feature-space codebook, we estimate effective semantic cluster counts from 500 images per instance. The median counts are 10.02, 58.48, and 32.02 for GAN, diffusion/flow, and AR instances, respectively. These differences reflect heterogeneous content coverage, including domain-specific GANs and more broadly conditioned text-to-image generators. They characterize the selected sources rather than intrinsic properties of the underlying generation paradigms. For more analysis on the benchmark, please refer to the Supplementary Material.


\begin{table*}[t]
\centering
\caption{Classifier-based attribution on all 167,000 test queries with separate L1/L2/L3 predictors (\%).}
\vspace{-2mm}
\label{tab:classifier_main}
\resizebox{\textwidth}{!}{%
\begin{tabular}{l|ccc|cccc|ccccc}
\hline
\multirow{3}{*}{Method} & \multicolumn{3}{c|}{L1: Paradigm} & \multicolumn{4}{c|}{L2: Family} & \multicolumn{5}{c}{L3: Instance} \\ \cline{2-13} 
 & $K$ & $U_3$ & \multicolumn{1}{c|}{$U_2$} & $K$ & $U_3$ & \multicolumn{2}{c|}{$U_2$} & $K$ & \multicolumn{2}{c}{$U_3$} & \multicolumn{2}{c}{$U_2$} \\
 & ACC & ACC & \multicolumn{1}{c|}{ACC} & ACC & ACC & AUROC & \multicolumn{1}{c|}{AU-OSCR} & ACC & AUROC & AU-OSCR & AUROC & AU-OSCR \\ 
\hline
\multicolumn{1}{l|}{DNA-Det~\cite{yang2022deepfake}} & \textbf{97.78} & 89.11 & \multicolumn{1}{c|}{57.63} & 54.60 & 21.72 & 51.40 & \multicolumn{1}{c|}{32.69} & 46.79 & 71.20 & 41.93 & 52.02 & 29.82 \\
\multicolumn{1}{l|}{RepMix~\cite{bui2022repmix}} & 93.78 & 87.17 & \multicolumn{1}{c|}{55.37} & 90.42 & 35.62 & \textbf{77.41} & \multicolumn{1}{c|}{\textbf{73.61}} & 86.21 & 74.86 & 69.68 & \textbf{72.30} & 67.95 \\
\multicolumn{1}{l|}{DE-FAKE~\cite{sha2023defake}} & 93.95 & 79.57 & \multicolumn{1}{c|}{60.45} & 69.63 & 14.83 & 48.82 & \multicolumn{1}{c|}{38.96} & 70.39 & 67.39 & 54.16 & 53.33 & 44.19 \\
\multicolumn{1}{l|}{POSE~\cite{yang2023progressive}} & 87.89 & 80.19 & \multicolumn{1}{c|}{54.18} & 63.73 & 19.67 & 59.66 & \multicolumn{1}{c|}{51.12} & 65.14 & 76.63 & 62.30 & 66.00 & 54.77 \\
\multicolumn{1}{l|}{UA (CLIP-B/16@224)~\cite{cioni2024clip} \quad} & 86.85 & 78.94 & \multicolumn{1}{c|}{54.57} & 78.96 & 30.39 & 46.11 & \multicolumn{1}{c|}{40.20} & 82.61 & 71.66 & 64.45 & 48.34 & 43.51 \\
UA (CLIP-L/14@336)~\cite{cioni2024clip} & 97.55 & \textbf{92.08} & \textbf{73.28} & \textbf{97.14} & \textbf{39.98} & 68.93 & 68.28 & \textbf{97.14} & \textbf{88.58} & \textbf{87.59} & 70.78 & \textbf{70.14} \\ 
\hline
\end{tabular}}
\vspace{-2mm}
\end{table*}

\begin{table*}[t]
\centering
\caption{Reference-based attribution on the 18,300-query diagnostic subset (\%) with 100 references per query.}
\vspace{-2mm}
\label{tab:reference_main}
\resizebox{\textwidth}{!}{
\begin{tabular}{l|ccc|cccc|ccccc}
\hline
\multirow{3}{*}{Representation} & \multicolumn{3}{c|}{L1: Paradigm} & \multicolumn{4}{c|}{L2: Family} & \multicolumn{5}{c}{L3: Instance} \\ \cline{2-13} 
 & $K$ & $U_3$ & $U_2$ & $K$ & $U_3$ & \multicolumn{2}{c|}{$U_2$} & $K$ & \multicolumn{2}{c}{$U_3$} & \multicolumn{2}{c}{$U_2$} \\
 & ACC & ACC & ACC & ACC & ACC & AUROC & AU-OSCR & ACC & AUROC & AU-OSCR & AUROC & AU-OSCR \\ \hline
CLIP-B/16@224 (L6)~\cite{cherti2023reproducible} & 80.98 & 83.85 & \textbf{68.92} & 40.84 & 12.05 & 38.72 & 19.00 & 64.10 & \textbf{71.24} & 49.33 & 73.24 & 50.19 \\
CLIP-L/14@336 (L12)~\cite{radford2021learning} & 85.41 & 86.15 & 65.00 & \textbf{49.45} & 20.90 & 46.81 & \textbf{28.64} & \textbf{76.34} & 69.97 & \textbf{55.90} & \textbf{82.38} & \textbf{64.79} \\ 
Model Synthesis~\cite{yang2025modelsynthesis} & 38.05 & 67.55 & 55.33 & 32.19 & \textbf{22.40} & 44.79 & 18.13 & 68.46 & 57.52 & 40.83 & 61.79 & 43.50 \\
LIDA-Full~\cite{wang2026lida} & 84.12 & 87.65 & 40.58 & 8.52 & 7.60 & 58.21 & 5.32 & 6.29 & 57.72 & 3.59 & 63.42 & 3.86 \\
OmniDFA-Part1~\cite{wu2026few} & 79.28 & \textbf{90.50} & 49.00 & 24.27 & 19.90 & 42.97 & 13.43 & 39.72 & 52.90 & 24.25 & 60.96 & 27.19 \\
OmniDFA-Part2~\cite{wu2026few} & 75.95 & 71.80 & 51.33 & 20.50 & 17.85 & 54.66 & 13.60 & 41.97 & 59.68 & 27.55 & 63.94 & 29.60 \\
OmniDFA-Part3~\cite{wu2026few} & \textbf{88.46} & 90.40 & 43.17 & 23.46 & 18.80 & 54.51 & 14.93 & 44.13 & 53.41 & 26.44 & 67.21 & 32.14 \\
OmniDFA-ZeroShot~\cite{wu2026few} & 71.67 & 77.15 & 46.92 & 24.25 & 17.40 & 46.76 & 14.74 & 42.21 & 57.00 & 27.20 & 59.30 & 28.38 \\
FSD-Attr~\cite{nguyen2025fsd} & 83.40 & 89.50 & 50.25 & 14.67 & 10.55 & \textbf{75.68} & 10.20 & 21.56 & 62.67 & 11.46 & 77.38 & 15.57 \\
\hline
\end{tabular}}
\vspace{-4mm}
\end{table*}

\section{Experiments}
\label{sec:experiments}

\subsection{Evaluation Protocol and Experimental Setup}
\label{sec:protocols}

\begin{figure}[t]
    \centering
    \includegraphics[width=\columnwidth]{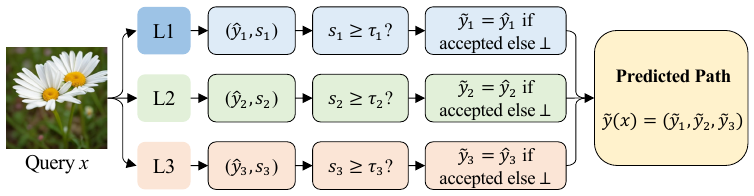}
    \caption{Independent hierarchical attribution of a query image. At each level, a candidate identity and knownness score are obtained.} 
    \label{fig:hierarchical_attribution_path}
    \vspace{-4mm}
\end{figure}

\noindent\textbf{Evaluation protocol.}~We evaluate attribution at the paradigm (L1), family (L2), and instance (L3) levels defined in \cref{sec:taxonomy}. As illustrated in \cref{fig:hierarchical_attribution_path}, each level $\ell\in\{1,2,3\}$ independently predicts a candidate label $\hat y_\ell(x)$ and knownness score $s_\ell(x)$ for query $x$. Given a level-specific threshold $\tau_\ell$, the candidate is accepted if $\hat y_\ell(x)\in\mathcal E_\ell$ and $s_\ell(x)\ge\tau_\ell$, and rejected ($\bot$) otherwise, where $\mathcal E_\ell$ denotes the enrolled identities. These decisions form a predicted path $\tilde{\mathbf y}(x)=(\tilde y_1,\tilde y_2,\tilde y_3)$. Let $K$, $U_3$, and $U_2$ denote Known, U-L3, and U-L2 queries, respectively. Their target paths are
\begin{equation}
\label{eq:hierarchical_targets}
\mathbf y^*(x)=
\begin{cases}
(y^{(1)},y^{(2)},y^{(3)}), & x\in K,\\
(y^{(1)},y^{(2)},\bot), & x\in U_3,\\
(y^{(1)},\bot,\bot), & x\in U_2.
\end{cases}
\end{equation}
Since all L1 paradigms are enrolled, no U-L1 condition is considered. L1 acceptance contributes to full-path correctness but not unknown-source rejection evaluation. We assess both level-wise and joint correctness. The full test set contains 167,000 queries (151,000/10,000/6,000 in $K/U_3/U_2$), while a fixed diagnostic subset contains 18,300 (15,100/2,000/1,200), with 100 queries per L3 source.


\noindent\textbf{Attribution methods.}~We evaluate two attribution tracks under sample-only source access. The \emph{classifier-based} track includes DNA-Det~\cite{yang2022deepfake}, RepMix~\cite{bui2022repmix}, DE-FAKE~\cite{sha2023defake}, POSE~\cite{yang2023progressive}, and two configurations of Universal Attribution (UA)~\cite{cioni2024clip}. UA applies logistic regression to frozen intermediate features extracted from LAION-2B-pretrained CLIP ViT-B/16@224~\cite{cherti2023reproducible} (L6) or OpenAI-pretrained CLIP ViT-L/14@336~\cite{radford2021learning} (L12). Each method trains separate predictors for L1, L2, and L3, using 50,000 images per paradigm, 10,000 per family, and 10,000 per instance, respectively.
Training samples at coarser levels are drawn from their constituent known instances, and model selection relies exclusively on known-source validation data. The \emph{reference-based} track evaluates nine representations, including the same two CLIP features, Model Synthesis~\cite{yang2025modelsynthesis}, LIDA-Full~\cite{wang2026lida}, four OmniDFA variants~\cite{wu2026few}, and FSD-Attr~\cite{nguyen2025fsd}. All representations share a fixed reference set of 100 images per enrolled L3 instance. Let $\phi(x)$ be the representation of image $x$, and $\mathcal R_g$ the reference set of enrolled instance $g$. We define hierarchical attribution scores as
\begin{equation}
\label{eq:hierarchy_mean}
\begin{aligned}
s_3(x,g)&=\max_{r\in\mathcal R_g}\frac{\langle\phi(x),\phi(r)\rangle}{\|\phi(x)\|_2\,\|\phi(r)\|_2},\\
\bar s_2(x,a)&=\frac{1}{|\mathcal G_a|}\sum_{g\in\mathcal G_a}s_3(x,g),\\
\bar s_1(x,p)&=\frac{1}{|\mathcal A_p|}\sum_{a\in\mathcal A_p}\bar s_2(x,a),
\end{aligned}
\end{equation}
where $\mathcal G_a$ denotes the enrolled instances of family $a$, and $\mathcal A_p$ the enrolled families of paradigm $p$. Instance scores are computed using maximum cosine similarity, while family and paradigm scores are obtained by averaging the scores of their enrolled children. At each level, the highest-scoring identity is selected independently.

During test, classifier-based methods use the full test set, whereas reference-based methods use the diagnostic subset. As the two tracks differ in training, scoring, and query populations, we interpret their results within each track rather than directly comparing performance. More implementation details are given in the Supplementary Material. 

\noindent\textbf{Evaluation metrics.}~For level-wise evaluation, we report top-1 accuracy (ACC) whenever the target identity is known: L1 on all populations, L2 on $K$ and $U_3$, and L3 on $K$. Unknown-source rejection is evaluated using the area under the receiver operating characteristic curve (AUROC) and the area under the open-set classification-rate curve (AU-OSCR). AUROC measures known-unknown score separation, whereas AU-OSCR additionally accounts for correct identification of accepted $K$ queries. At L2, we compare $K$ against $U_2$, while evaluating known-family identification separately on $U_3$. At L3, we compare $K$ against $U_3$ and $U_2$ separately. All open-set comparisons use $K$ as the known-positive population. Let $\mathcal E_\ell$ denote the enrolled identities at level $\ell$, and $\tau_\ell$ a threshold calibrated to target 95\% acceptance on known validation queries. The acceptance and rejection indicators are
\begin{equation}
\label{eq:acceptance}
\begin{aligned}
a_\ell(x)
&=\mathbf{1}\!\left[
\hat y_\ell(x)\in\mathcal E_\ell
\land s_\ell(x)\ge\tau_\ell
\right],\\
r_\ell(x)&=1-a_\ell(x).
\end{aligned}
\end{equation}

Since level-wise metrics do not establish whether all required decisions are correct for the same query, we additionally evaluate full-path correctness (FPC). For a level with a known target, let $c_\ell(x)=\mathbf{1}[\hat y_\ell(x)=y^{(\ell)}]$. The population-specific correctness indicators are
\begin{equation}
\label{eq:fpc}
\begin{aligned}
z_K &= a_1c_1\,a_2c_2\,a_3c_3,\\
z_{U_3} &= a_1c_1\,a_2c_2\,r_3,\\
z_{U_2} &= a_1c_1\,r_2r_3.
\end{aligned}
\end{equation}
We report $\mathrm{FPC}(D)=|D|^{-1}\sum_{x\in D}z_D(x)$. For $D\in\{U_3,U_2\}$, we further decompose FPC into joint unknown-level rejection (Rej.) and correct ancestor recovery (CAR) conditional on rejection. Let $q_{U_3}=r_3$ and $q_{U_2}=r_2r_3$. Then $\mathrm{Rej.}=|D|^{-1}\sum_{x\in D}q_D(x)$ and $\mathrm{CAR}=\sum_{x\in D}z_D(x)/\sum_{x\in D}q_D(x)$, provided the denominator is nonzero. Thus, $\mathrm{FPC}=\mathrm{Rej.}\times\mathrm{CAR}$.

\begin{figure}[t]
    \centering
    \includegraphics[width=\columnwidth]{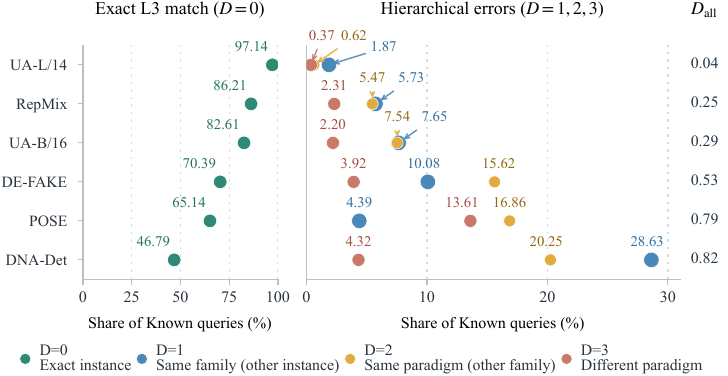}
    \caption{Hierarchical composition of L3 predictions for classifier-based methods on 151,000 $K$ test images.} 
    \label{fig:classifier_l3_hierarchical_distance}
    \vspace{-6mm}
\end{figure}

\subsection{Attribution of Known Sources}
\label{sec:exp_known}

We evaluate attribution of enrolled sources at three levels of granularity (\cref{tab:classifier_main,tab:reference_main}).

\noindent\textbf{Known-source identification.}~Among classifier-based methods, DNA-Det leads L1 accuracy (97.78\%), while UA (CLIP-L/14@336) leads at both L2 and L3 (97.14\%). Compared with its CLIP-B/16 counterpart, the latter improves L2 and L3 accuracy by 18.18/14.53 percentage points (pp). In the reference-based track, OmniDFA-Part3 performs best at L1 (88.46\%), while CLIP-L/14@336 achieves the highest L2 (49.45\%) and L3 (76.34\%) accuracy. Notably, the latter performs substantially better at L3 than at L2, despite the coarser label space at L2. These results reveal granularity-dependent performance patterns, although differences in class counts, training objectives, and score aggregation preclude attributing them to granularity alone.

\begin{figure*}[t]
    \centering
    \includegraphics[width=\textwidth]{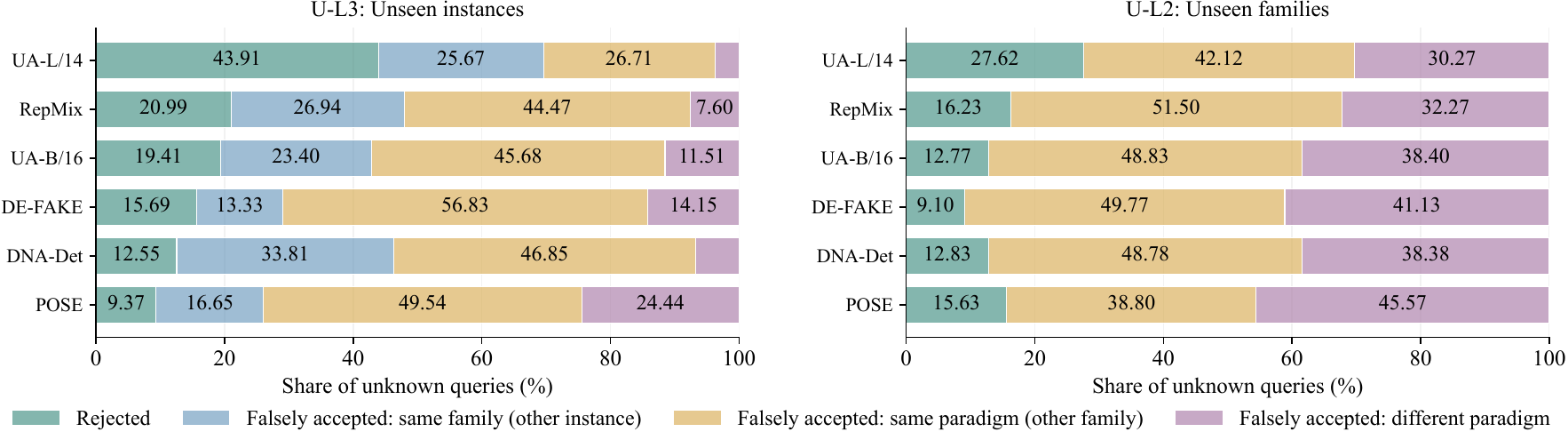}
    \caption{L3 rejection and false-acceptance outcomes on $U_3$ and $U_2$ for classifier-based methods.}
    \label{fig:unknown_hierarchical_false_attribution}
    \vspace{-4mm}
\end{figure*}

\noindent\textbf{Hierarchical error severity.}~Exact-instance accuracy does not capture how incorrect predictions relate to the true source. We therefore adapt lowest-common-ancestor height~\cite{bertinetto2020making} to measure hierarchical error distance. We assign $d=0$ to an exact L3 match, $d=1$ to another instance within the same family, $d=2$ to a different family within the same paradigm, and $d=3$ to a different paradigm. The mean distance $D_{\mathrm{all}}$ is computed over all $K$ queries, with lower values indicating less severe attribution errors. 

As shown in \cref{fig:classifier_l3_hierarchical_distance}, UA (CLIP-L/14@336) achieves the lowest mean distance ($D_{\mathrm{all}}=0.042$), with 65.39\% of its incorrect predictions remaining within the correct family. However, error severity is not determined by exact-instance accuracy alone. Although POSE substantially outperforms DNA-Det in L3 accuracy (65.14\% versus 46.79\%), their mean distances are similar (0.79 versus 0.82). Among incorrect predictions, 53.81\% of DNA-Det errors remain within the correct family, compared with only 12.58\% for POSE. Thus, hierarchical distance provides complementary information about attribution errors beyond top-1 accuracy.

\subsection{Attribution under Source Novelty}
\label{sec:exp_unknown}

We first examine whether unseen sources can still be attributed to their enrolled ancestors, and next assess rejection of unsupported identities (\cref{tab:classifier_main,tab:reference_main}).

\noindent\textbf{Known-ancestor recovery.}~On $U_3$, the family remains known, yet classifier-based L2 accuracy ranges from only 14.83\% to 39.98\%. Notably, UA (CLIP-L/14@336) achieves 97.14\% on $K$ but only 39.98\% on $U_3$, despite retaining 92.08\% L1 accuracy. On $U_2$, where only the paradigm remains enrolled, classifier-based L1 accuracy ranges from 54.18\% to 73.28\%. Similar limitations appear in the reference-based track, where the highest $U_3$ L2 accuracy is 22.40\% (Model Synthesis), and the highest $U_2$ L1 accuracy is 68.92\% (CLIP-B/16@224). These results indicate that accurate identification of enrolled sources does not necessarily extend to valid ancestors of unseen sources.

\noindent\textbf{Unknown-source rejection.}~At L2 ($K$ versus $U_2$), RepMix achieves the highest classifier-based AUROC (77.41\%) and AU-OSCR (73.61\%). At L3 ($K$ versus $U_3$), UA (CLIP-L/14@336) leads in both metrics (88.58\% and 87.59\%, respectively). Against $U_2$ at L3, RepMix obtains the highest AUROC (72.30\%), whereas UA (CLIP-L/14@336) achieves the highest AU-OSCR (70.14\%). In the reference-based track, CLIP-L/14@336 performs best at L3 against $U_2$, with 82.38\% AUROC and 64.79\% AU-OSCR. Notably, FSD-Attr achieves the highest reference-based L2 AUROC (75.68\%) against $U_2$, despite only 14.67\% $K$ L2 accuracy and 10.20\% AU-OSCR. This discrepancy illustrates that separating known from unknown queries does not necessarily imply correct attribution of accepted sources.

\begin{table}[t!]
\centering
\caption{Full-path correctness (FPC) and its decomposition into Rej. and CAR for classifier-based methods (\%).}
\label{tab:fpc}
\resizebox{\columnwidth}{!}{%
\begin{tabular}{lccccccc}
\toprule
\multirow{2}{*}{Method} & $K$ & \multicolumn{3}{c}{$U_3$: unseen instance} & \multicolumn{3}{c}{$U_2$: unseen family} \\ \cmidrule(lr){2-2} \cmidrule(lr){3-5} \cmidrule(l){6-8} 
 & FPC & Rej. & CAR & FPC & Rej. & CAR & FPC \\ 
 \midrule
DNA-Det~\cite{yang2022deepfake} & 30.02 & 12.55 & 7.17 & 0.90 & 2.77 & 63.86 & 1.77 \\
RepMix~\cite{bui2022repmix} & 75.30 & 20.99 & 10.96 & 2.30 & 7.45 & 51.68 & 3.85 \\
DE-FAKE~\cite{sha2023defake} & 53.95 & 15.69 & 3.19 & 0.50 & 3.95 & 53.59 & 2.12 \\
POSE~\cite{yang2023progressive} & 55.57 & 9.37 & 2.13 & 0.20 & 1.12 & 35.82 & 0.40 \\
UA (CLIP-B/16@224)~\cite{cioni2024clip} & 58.97 & 19.41 & 6.96 & 1.35 & 6.33 & 50.26 & 3.18 \\
UA (CLIP-L/14@336)~\cite{cioni2024clip} & \textbf{85.67} & \textbf{43.91} & \textbf{17.79} & \textbf{7.81} & \textbf{17.48} & \textbf{64.16} & \textbf{11.22} \\ 
\bottomrule
\end{tabular}}
\vspace{-5mm}
\end{table}

\begin{figure*}[t]
    \centering
    \begin{minipage}[t]{1.025\columnwidth}
        \centering
        \includegraphics[width=\linewidth]{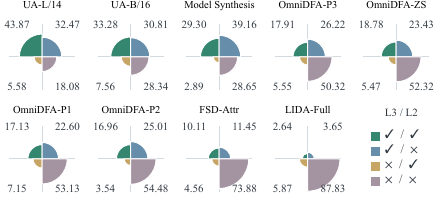}
        \centering \footnotesize (a) Joint L3/L2 correctness
    \end{minipage}
    \quad
    \begin{minipage}[t]{0.975\columnwidth}
        \centering
        \includegraphics[width=\linewidth]{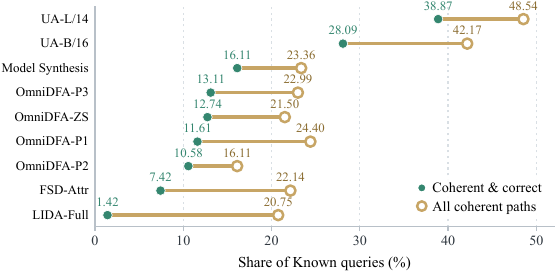}
        \centering \footnotesize (b) L1/L2/L3 path consistency
    \end{minipage}
    \caption{Reference-based joint L3/L2 correctness (a) and L1/L2/L3 path coherence (b) on 15,100 $K$ queries. Connecting segments in (b) indicates coherent but incorrect paths.}
    \label{fig:reference_hierarchical_outcomes}
    \vspace{-5mm}
\end{figure*}

\noindent\textbf{Hierarchical consequences of false acceptance.}~Rejection metrics do not distinguish how falsely accepted identities relate to the true unknown source. We therefore categorize accepted L3 predictions by their hierarchical relationship to the ground truth (\cref{fig:unknown_hierarchical_false_attribution}). Across the six classifiers, UA (CLIP-L/14@336) achieves the lowest false acceptance rates in both conditions (56.09\% on $U_3$ and 72.38\% on $U_2$). Nevertheless, accepted errors retain different degrees of ancestral agreement. Among its falsely accepted $U_3$ queries, 45.77\% remain within the correct family, while only 6.61\% cross paradigms. On $U_2$, 58.19\% of its falsely accepted queries remain within the correct paradigm. Thus, false acceptance can preserve different degrees of ancestral agreement, revealing distinctions that conventional rejection metrics do not capture. 

\subsection{Joint Hierarchical Attribution}
\label{sec:exp_joint}

The preceding results assess level-wise source identification and unknown-source rejection separately, but neither establishes whether all required decisions for a given query jointly form a correct or hierarchically coherent attribution path. We examine these complementary properties through full-path correctness and cross-level consistency.

\noindent\textbf{Full-path correctness.}~According to \cref{tab:fpc}, UA (CLIP-L/14@336) achieves the highest FPC (85.67\%) on $K$, followed by RepMix (75.30\%). Under structural source novelty, UA (CLIP-L/14@336) also leads on $U_3$ and $U_2$, reaching 7.81\% and 11.22\%, respectively, compared with 2.30\% and 3.85\% for RepMix. Despite these improvements, joint correctness remains low under both unknown-source conditions, highlighting the difficulty of simultaneously recovering valid ancestors and rejecting unsupported identities. 

Afterwards, we explore the factors limiting joint correctness. On $U_3$, UA (CLIP-L/14@336) rejects 43.91\% of queries at L3, but only 17.79\% of these rejected queries also have both known ancestors correctly accepted, yielding 7.81\% FPC. On $U_2$, joint L2/L3 rejection is achieved for only 17.48\% of queries, although 64.16\% of those queries retain correct L1 acceptance, resulting in 11.22\% FPC. These results reveal different limitations across the two conditions: conditional ancestor recovery is particularly weak on $U_3$, whereas joint rejection is more restrictive on $U_2$. Thus, improvements in either component alone do not guarantee reliable full-path attribution.

\noindent\textbf{Cross-level prediction consistency.}~As shown in \cref{fig:reference_hierarchical_outcomes}(a), although CLIP-L/14@336 achieves 76.34\% L3 accuracy, only 43.87\% of queries are correctly identified at both L3 and L2. Similarly, CLIP-B/16@224 correctly identifies L3 but not L2 for 30.81\% of queries, illustrating that correct fine-grained attribution does not guarantee correct coarse-grained attribution under independent inference. Additionally, \cref{fig:reference_hierarchical_outcomes}(b) shows that across nine representations, only 16.11-48.54\% of independently predicted L1/L2/L3 paths are hierarchically coherent. CLIP-L/14@336 achieves the highest coherence, yet only 38.87\% of its paths are entirely correct. Consequently, shared reference evidence does not guarantee consistent hierarchical predictions, and that coherence alone cannot establish attribution correctness. 

\subsection{Direct versus Inherited Attribution}
\label{sec:exp_inheritance}

The source hierarchy allows finer-grained predictions to be mapped to their ancestors. We compare these inherited identities with independent predicted coarse-level predictions on identical queries, without rejection thresholds (\cref{tab:direct_vs_lifted}). On $K$ queries, L3-to-L2 inheritance improves accuracy for all six classifiers (1.52-20.82 pp), while L3-to-L1 inheritance benefits four. In particular, UA (CLIP-L/14@336) achieves 99.01\% L2 and 99.63\% L1 accuracy through inheritance. However, these gains do not consistently extend to unseen instances. On $U_3$, L2-to-L1 inheritance outperforms direct L1 prediction for only two classifiers, with differences ranging from $-19.68$ to $+5.18$ pp relative to direct L1 prediction. For UA (CLIP-L/14@336), inherited L1 accuracy decreases from 92.08\% to 88.38\%. These results indicate that inheritance can improve coarse-level attribution of enrolled sources but may propagate finer-level errors under source novelty. Please refer to Supplementary Material for additional results and limitations.

\begin{table}[t]
\centering
\caption{Direct versus inherited attribution accuracy (\%) on $K$ queries for classifier-based methods.}
\label{tab:direct_vs_lifted}
\resizebox{\columnwidth}{!}{%
    \begin{tabular}{lccc}
    \hline
    \multirow{2}{*}{Method} & \multicolumn{2}{c}{$K$} & $U_3$ \\ \cmidrule(lr){2-3} \cmidrule(l){4-4} 
     & L3$\rightarrow$L2 & L3$\rightarrow$L1 & L2$\rightarrow$L1 \\
    \hline
    DNA-Det~\cite{yang2022deepfake} & 54.60 / \textbf{75.42} & \textbf{97.78} / 95.68 & \textbf{89.11} / 88.29 \\ 
    RepMix~\cite{bui2022repmix} & 90.42 / \textbf{91.94} & 93.78 / \textbf{97.41} & \textbf{87.17} / 86.75 \\ 
    DE-FAKE~\cite{sha2023defake} & 69.63 / \textbf{80.46} & 93.95 / \textbf{96.08} & 79.57 / \textbf{83.16} \\ 
    POSE~\cite{yang2023progressive} & 63.73 / \textbf{69.53} & \textbf{87.89} / 86.39 & \textbf{80.19} / 60.51 \\ 
    UA (CLIP-B16@224)~\cite{cioni2024clip} & 78.96 / \textbf{90.26} & 86.85 / \textbf{97.80} & 78.94 / \textbf{84.12} \\ 
    UA (CLIP-L/14@336)~\cite{cioni2024clip} & 97.14 / \textbf{99.01} & 97.55 / \textbf{99.63} & \textbf{92.08} / 88.38 \\
    \hline
    \end{tabular}}
    \vspace{-5mm}
\end{table}

\section{Conclusion}

We introduced HieraSIA-Bench, a benchmark for hierarchical open-set synthetic image source attribution, comprising 1.828 million synthetic images from 183 generator instances across 54 families and three generation paradigms. By distinguishing known instances, unseen instances within known families, and unseen families within known paradigms, the benchmark evaluates valid-ancestor identification and rejection of unsupported finer-grained identities. Experiments with classifier-based and reference-based approaches reveal that strong known-source identification does not guarantee reliable ancestor recovery under structural source novelty. Moreover, low full-path correctness and inconsistencies among independently inferred source identities expose limitations overlooked by level-wise metrics. These findings underscore the importance of evaluating joint attribution correctness and cross-level consistency alongside identification and rejection performance.

\newpage

\section*{LLM Usage Statement}

OpenAI ChatGPT was used for literature review, dataset curation, code development, experimental analysis, and manuscript preparation. Most project-specific scripts were AI-generated based on author-provided specifications, while some implementations were adapted from publicly available source code with AI assistance. The tools also supported discussions and refinement of this work. All AI-assisted content was reviewed and validated by the authors, who retain full responsibility for the methodology, experimental results, citations, and conclusions.

{
    \small
    \bibliographystyle{ieeenat_fullname}
    \bibliography{reference}
}

\clearpage
\setcounter{page}{1}
\maketitlesupplementary

\backrefsetup{disable}

\appendix
\setcounter{table}{0}
\setcounter{figure}{0}
\setcounter{equation}{0}
\renewcommand{\thetable}{S\arabic{table}}
\renewcommand{\thefigure}{S\arabic{figure}}
\renewcommand{\theequation}{S\arabic{equation}}
\makeatletter
\@ifundefined{theHtable}{}{\renewcommand*{\theHtable}{supp.table.\arabic{table}}}
\@ifundefined{theHfigure}{}{\renewcommand*{\theHfigure}{supp.figure.\arabic{figure}}}
\@ifundefined{theHequation}{}{\renewcommand*{\theHequation}{supp.equation.\arabic{equation}}}
\makeatother

\section{Benchmark Construction}
\label{sec:supp_benchmark}

\subsection{Data Collection and Auditing}
\label{sec:supp_data_collection}

We assembled a candidate image pool from 22 collections, combining publicly available synthetic-image datasets with an in-house generation pool. The latter broadens coverage of recent text-to-image models and is generated using a shared prompt protocol. The complete inventory and subsequent source split are established after auditing this candidate pool.

\noindent\textbf{In-house image generation.}~The current checkpoint list is provided in \cref{tab:supp_selfgen_models}, with links to the corresponding Hugging Face repositories. These generation records should be distinguished from the final frozen primary selection: the latter contains 102,760 images attributed to the Self-Generated Subset, while its included L3 identities are defined by the frozen image manifests rather than by downloaded checkpoint names alone. All generators were assigned a fixed 25,000-record text-to-image task manifest derived from three source caption banks (\cref{tab:supp_prompt_bank}). It comprises 15,000 captions from ImageAttributionBench, each with one seed; 1,000 canonical ImageNet-1k-oriented prompts from DRAGON, each with five seed assignments; and 1,000 canonical captions from each of CC3M, MSCOCO, Flickr, SBU, and TextCaps in Co-Spy-Bench, each with one seed. The same prompt texts and assigned seeds were reused across generators, with automatic prompt rewriting or enhancement disabled. Model-specific inference configurations were retained without forcing identical resolutions, sampling schedules, or guidance settings across architectures. 

\noindent\textbf{Collection-level auditing.}~We audit the candidate collections for image readability, format, resolution, and metadata consistency. Failed generations, including blank, near-constant, and safety-blocked outputs, are excluded. Byte-identical images across collections are deduplicated using file hashes while retaining provenance records. Potential perceptual near-duplicates are examined separately, without assuming exhaustive removal of visually similar or re-encoded images. The resulting eligible pool yields 17,892,100 eligible images from 22 collections, comprising 15,949,587 synthetic and 1,942,513 real images, which provides the basis for canonical source selection and image sampling. 

\subsection{Hierarchical Source Taxonomy}
\label{sec:supp_taxonomy}

HieraSIA-Bench organizes synthetic sources into generation paradigm (L1), model family (L2), and generator instance (L3). L1 distinguishes GAN, diffusion/flow, and autoregressive (AR) generation. L2 follows model lineage, not just architectural resemblance alone, while L3 identifies a generator instance represented by source metadata. Source names are reconciled across original collections to account for aliases, inconsistent naming, and differences in annotation granularity. We do not assign unsupported fine-grained identities where metadata are insufficient.

The source taxonomy distinguishes model-family membership from individual generator identities. An L3 identity may denote a released model version, an independently trained checkpoint, or a dataset-specific generator instance. For example, the frozen taxonomy places StyleGAN variants within a common L2 family while preserving distinct L3 identities. Similarly, separately enumerated ProGAN training-seed variants are distinguished at L3. Sharing an L2 family does not imply identical model weights, training sets, or generated-content distributions.

\begin{table}[t]
\centering
\caption{Generators in the Self-Generated generation pool.}
\label{tab:supp_selfgen_models}
\resizebox{\linewidth}{!}{
\begin{tabular}{rcl}
\toprule
Model & Paradigm & Hugging Face checkpoint \\
\midrule
BAGEL-7B-MoT & AR & \href{https://huggingface.co/ByteDance-Seed/BAGEL-7B-MoT}{\texttt{ByteDance-Seed/BAGEL-7B-MoT}} \\
GLM-Image & AR & \href{https://huggingface.co/zai-org/GLM-Image}{\texttt{zai-org/GLM-Image}} \\
NextStep-1.1 & AR & \href{https://huggingface.co/stepfun-ai/NextStep-1.1}{\texttt{stepfun-ai/NextStep-1.1}} \\
i1-3B & Diffusion / Flow & \href{https://huggingface.co/zlab-princeton/i1-3B}{\texttt{zlab-princeton/i1-3B}} \\
Krea-2-Turbo & Diffusion / Flow & \href{https://huggingface.co/krea/Krea-2-Turbo}{\texttt{krea/Krea-2-Turbo}} \\
LongCat-Image & Diffusion / Flow & \href{https://huggingface.co/meituan-longcat/LongCat-Image}{\texttt{meituan-longcat/LongCat-Image}} \\
Lumina-Image-2.0 & Diffusion / Flow & \href{https://huggingface.co/Alpha-VLLM/Lumina-Image-2.0}{\texttt{Alpha-VLLM/Lumina-Image-2.0}} \\
OmniGen2 & Diffusion / Flow & \href{https://huggingface.co/OmniGen2/OmniGen2}{\texttt{OmniGen2/OmniGen2}} \\
Ovis-Image-7B & Diffusion / Flow & \href{https://huggingface.co/ATH-MaaS/Ovis-Image-7B}{\texttt{ATH-MaaS/Ovis-Image-7B}} \\
Qwen-Image-2512 & Diffusion / Flow & \href{https://huggingface.co/Qwen/Qwen-Image-2512}{\texttt{Qwen/Qwen-Image-2512}} \\
SANA1.5-1.6B & Diffusion / Flow & \href{https://huggingface.co/Efficient-Large-Model/SANA1.5_1.6B_1024px_diffusers}{\texttt{Efficient-Large-Model/SANA1.5\_1.6B\_1024px\_diffusers}} \\
\bottomrule
\end{tabular}}
\end{table}

\begin{table}[t]
\centering
\caption{Composition of text-to-image generation task manifest.}
\label{tab:supp_prompt_bank}
\footnotesize
\resizebox{\linewidth}{!}{
\begin{tabular}{rrcc}
\hline
\quad\quad Caption Source & \quad\quad Selected & Seeds & Tasks \\
\hline
ImageAttributionBench~\cite{mou2026imageattributionbench} & 15,000 & 1 & 15,000 \\
DRAGON~\cite{bertazzini2025dragon} & 1,000 & 5 & 5,000 \\
Co-Spy-Bench~\cite{cheng2025cospy} & 5,000 & 1 & 5,000 \\
\hline
Total & 21,000 & -- & 25,000 \\
\hline
\end{tabular}}
\vspace{-4mm}
\end{table}

\begin{table*}[t!]
\centering
\caption{Collection-level composition of the frozen primary benchmark. Counts refer to synthetic images.} 
\label{tab:supp_collection_license}
\resizebox{\linewidth}{!}{
\begin{tabular}{rrrrrrl}
\toprule
Collection & Known & U-L3 & U-L2 & Total & Share (\%) & Access Link \\
\midrule
Attribution88 & 876,000 & 1,500 & 0 & 877,500 & 48.00 & \href{https://github.com/tubui/image_attribution}{https://github.com/tubui/image\_attribution} \\
DNA-Det & 156,000 & 1,500 & 1,000 & 158,500 & 8.67 & \href{https://github.com/ICTMCG/DNA-Det}{https://github.com/ICTMCG/DNA-Det} \\
AbadyBench & 144,000 & 500 & 2,500 & 147,000 & 8.04 & \href{https://modelscope.cn/datasets/AIGCworker94/SynImgAttribution}{https://modelscope.cn/datasets/AIGCworker94/SynImgAttribution} \\
OmniFake & 116,212 & 1,473 & 592 & 118,277 & 6.47 & \href{https://huggingface.co/datasets/MoeNew/OmniFake}{https://huggingface.co/datasets/MoeNew/OmniFake} \\
Self-Generated Subset & 102,260 & 500 & 0 & 102,760 & 5.62 & - \\
OpenFake & 61,635 & 0 & 0 & 61,635 & 3.37 & \href{https://huggingface.co/datasets/ComplexDataLab/OpenFake}{https://huggingface.co/datasets/ComplexDataLab/OpenFake} \\
ARForensics & 55,751 & 0 & 858 & 56,609 & 3.10 & \href{https://huggingface.co/datasets/Yanran21/ARForensics}{https://huggingface.co/datasets/Yanran21/ARForensics} \\
DRAGON & 54,752 & 500 & 500 & 55,752 & 3.05 & \href{https://huggingface.co/datasets/lesc-unifi/dragon}{https://huggingface.co/datasets/lesc-unifi/dragon} \\
Co-Spy-Bench & 53,480 & 985 & 81 & 54,546 & 2.98 & \href{https://huggingface.co/datasets/ruojiruoli/Co-Spy-Bench}{https://huggingface.co/datasets/ruojiruoli/Co-Spy-Bench} \\
DRCT-2M & 39,839 & 0 & 418 & 40,257 & 2.20 & \href{https://modelscope.cn/datasets/BokingChen/DRCT-2M}{https://modelscope.cn/datasets/BokingChen/DRCT-2M} \\
ImageAttributionBench & 35,120 & 2,000 & 0 & 37,120 & 2.03 & \href{https://huggingface.co/datasets/multiitsuki/ImageAttributionBench}{https://huggingface.co/datasets/multiitsuki/ImageAttributionBench} \\
CommunityForensics & 37,049 & 28 & 1 & 37,078 & 2.03 & \href{https://huggingface.co/datasets/OwensLab/CommunityForensics}{https://huggingface.co/datasets/OwensLab/CommunityForensics} \\
DFBench & 21,027 & 0 & 0 & 21,027 & 1.15 & \href{https://huggingface.co/datasets/IntMeGroup/DFBench}{https://huggingface.co/datasets/IntMeGroup/DFBench} \\
WildFake & 12,741 & 987 & 0 & 13,728 & 0.75 & \href{https://www.modelscope.cn/datasets/hy2628982280/WildFake}{https://www.modelscope.cn/datasets/hy2628982280/WildFake} \\
FakeImageDataset & 12,000 & 0 & 0 & 12,000 & 0.66 & \href{https://huggingface.co/datasets/InfImagine/FakeImageDataset}{https://huggingface.co/datasets/InfImagine/FakeImageDataset} \\
Kempner FLUX.2-dev & 12,000 & 0 & 0 & 12,000 & 0.66 & \href{https://huggingface.co/datasets/KempnerInstituteAI/flux.2-dev-synthetic-2M}{https://huggingface.co/datasets/KempnerInstituteAI/flux.2-dev-synthetic-2M} \\
GenImage & 11,491 & 0 & 0 & 11,491 & 0.63 & \href{https://drive.google.com/drive/folders/1jGt10bwTbhEZuGXLyvrCuxOI0cBqQ1FS?usp=sharing}{https://github.com/GenImage-Dataset/GenImage} \\
ShareGPT-4o (T2I) & 5,102 & 0 & 0 & 5,102 & 0.28 & \href{https://huggingface.co/datasets/FreedomIntelligence/ShareGPT-4o-Image}{https://huggingface.co/datasets/FreedomIntelligence/ShareGPT-4o-Image} \\
IABench (CogView4) & 4,510 & 0 & 0 & 4,510 & 0.25 & \href{https://modelscope.cn/datasets/Ant0ny/IABench/summary}{https://modelscope.cn/datasets/Ant0ny/IABench} \\
DARG & 1,031 & 27 & 50 & 1,108 & 0.06 & \href{https://zenodo.org/records/20327170}{https://zenodo.org/records/20327170} \\
\midrule
\textbf{Total} & \textbf{1,812,000} & \textbf{10,000} & \textbf{6,000} & \textbf{1,828,000} & \textbf{100.00} & -- \\
\bottomrule
\end{tabular}}
\vspace{-4mm}
\end{table*}

\subsection{Source Partitioning and Sampling}
\label{sec:supp_partitioning}

After auditing and identity reconciliation, the selected L3 sources are assigned to three mutually exclusive populations: Known (K), unseen instances within enrolled families (U-L3), and instances from held-out families within enrolled paradigms (U-L2). The resulting hierarchy comprises 183 L3 sources from 54 L2 families across 3 L1 paradigms, comprising 151 Known instances from 46 enrolled families, 20 U-L3 instances belonging to enrolled families, and 12 U-L2 instances from 8 families absent from Known. Each U-L3 instance has at least one enrolled L3 sibling in the same family. \Cref{tab:supp_source_inventory} lists every frozen L3 source identity by its L1 paradigm, L2 family, and enrollment role. Source novelty is relative to the enrolled identities at each hierarchy level. Known sources have enrolled L1/L2/L3 identities. U-L3 sources have enrolled L1/L2 identities but unseen L3 identities, whereas U-L2 sources have an enrolled L1 identity but unseen L2/L3 identities. Consequently, the deepest enrolled level is L3, L2, and L1 for Known, U-L3, and U-L2, respectively. Unseen L1 paradigms (U-L1) fall outside the primary evaluation protocol.

\begin{table}[t]
\centering
\caption{Source populations and allocations in HieraSIA-Bench.}
\label{tab:supp_partitions}
\resizebox{\linewidth}{!}{
\begin{tabular}{lclrrr}
\hline
Population & \#L3 & L2 status & Train & Val. & Test \\
\hline
Known & 151 & 46 enrolled families & 1,510,000 & 151,000 & 151,000 \\
U-L3 & 20 & 20 enrolled families & 0 & 0 & 10,000 \\
U-L2 & 12 & 8 held-out families & 0 & 0 & 6,000 \\
\midrule
Total & 183 & 54 families & 1,510,000 & 151,000 & 167,000 \\
\hline
\end{tabular}}
\vspace{-5mm}
\end{table}

\noindent\textbf{Image allocation and sampling.}~Each Known L3 instance contributes 10,000 training, 1,000 validation, and 1,000 test images, while each held-out instance contributes 500 test-only images. Within each source, fixed image budgets are filled with approximately proportional quotas over a shared OpenCLIP-based visual clustering, considering source collection, format, and resolution as secondary balancing criteria. We aim to retain each source's empirical visual-content distribution without forcing a common distribution across generators. \cref{tab:supp_partitions} summarizes image allocations.

\subsection{Dataset Composition and Provenance}
\label{sec:supp_dataset_statistics}

The frozen primary HieraSIA-Bench contains 1,828,000 synthetic images drawn from 20 represented collections. Real images are retained separately and excluded from the primary attribution evaluation. 

\paragraph{Collection composition.}~\Cref{tab:supp_collection_license} reports each original collection's contribution to the frozen primary benchmark and its source access point. Each selected image is counted once under its primary collection provenance, even when the same canonical L3 identity occurs in multiple collections. Accordingly, the collection-level distribution is heterogeneous: Attribution88 accounts for 48.00\% of selected images, and the five largest collections jointly account for 76.81\%. This imbalance is distinct from Known L3 class frequencies, which are equal by construction. Moreover, the same canonical L3 identity may be represented in multiple source collections. Thus, the numbers of L3 identities represented by individual collections are not additive. 

\noindent\textbf{Evaluation class frequencies.}~The Known validation and test sets each contain 1,000 images per L3 identity. Consequently, the Known test set has 100,000 GAN, 41,000 diffusion/flow, and 10,000 AR queries, while L2 family frequencies range from 1,000 to 43,000. Image-weighted accuracy and class-balanced accuracy therefore measure distinct aspects of coarse-level performance. The complete synthetic test population additionally includes 10,000 U-L3 and 6,000 U-L2 queries, for 167,000 images in total.

\noindent\textbf{Licensing and access.}~All reused images remain subject to the original collections' licenses and applicable conditions, including relevant upstream restrictions and permissions communicated by dataset authors. Our use is restricted to the rights granted by those terms and any applicable author permissions. We do not assign a new license to third-party images or claim additional redistribution rights. The access links in \cref{tab:supp_collection_license} refer to the original data releases or author-designated download locations.

\onecolumn
\begingroup
\scriptsize
\setlength{\LTleft}{0pt}
\setlength{\LTright}{0pt}
\setlength{\tabcolsep}{3pt}
\begin{longtable}{@{}>{\raggedright\arraybackslash}p{0.112\textwidth}
                       >{\raggedright\arraybackslash}p{0.150\textwidth}
                       >{\raggedright\arraybackslash}p{0.055\textwidth}
                       >{\raggedright\arraybackslash}p{0.441\textwidth}
                       >{\raggedright\arraybackslash}p{0.078\textwidth}
                       >{\raggedright\arraybackslash}p{0.065\textwidth}}
\caption{\textbf{Complete frozen hierarchical source inventory of HieraSIA-Bench.} All 183 L3 source identities are organized by generation paradigm (L1) and model family (L2). F01--F46 index enrolled L2 families in \cref{fig:supp_known_l1_l2_classwise_recall} (ordered by enrolled instance count).}
\label{tab:supp_source_inventory}
\\
\toprule
\textbf{L1 paradigm} & \textbf{L2 family} & \textbf{L2 ID} & \textbf{L3 source identity} & \textbf{Role} & \textbf{L3 ID} \\
\midrule
\endfirsthead
\multicolumn{6}{@{}l}{\textit{Table \thetable{} (continued)}}\\[2pt]
\toprule
\textbf{L1 paradigm} & \textbf{L2 family} & \textbf{L2 ID} & \textbf{L3 source identity} & \textbf{Role} & \textbf{L3 ID} \\
\midrule
\endhead
\midrule
\multicolumn{6}{r}{\textit{Continued on next page}}\\
\endfoot
\bottomrule
\endlastfoot
\multicolumn{6}{@{}l}{\textbf{GAN} \quad \textit{(12 L2 families; 110 L3: 100 Known, 7 U-L3, 3 U-L2)}}\\[2pt]
\midrule
GAN & BEGAN & F07 & BEGAN CelebA 128 & Known & -- \\
\addlinespace[2pt]
GAN & BigGAN & F18 & UnetBigGAN CelebA & Known & -- \\
\addlinespace[2pt]
GAN & CramerGAN & F42 & Attribution88/\allowbreak{}cramergan/\allowbreak{}airplane & Known & -- \\
GAN & CramerGAN & F42 & Attribution88/\allowbreak{}cramergan/\allowbreak{}bedroom & Known & -- \\
GAN & CramerGAN & F42 & Attribution88/\allowbreak{}cramergan/\allowbreak{}bridge & Known & -- \\
GAN & CramerGAN & F42 & Attribution88/\allowbreak{}cramergan/\allowbreak{}bus & Known & -- \\
GAN & CramerGAN & F42 & Attribution88/\allowbreak{}cramergan/\allowbreak{}cat & Known & -- \\
\end{longtable}
\endgroup
\twocolumn

\begin{figure*}[t!]
\centering
\includegraphics[width=\textwidth]{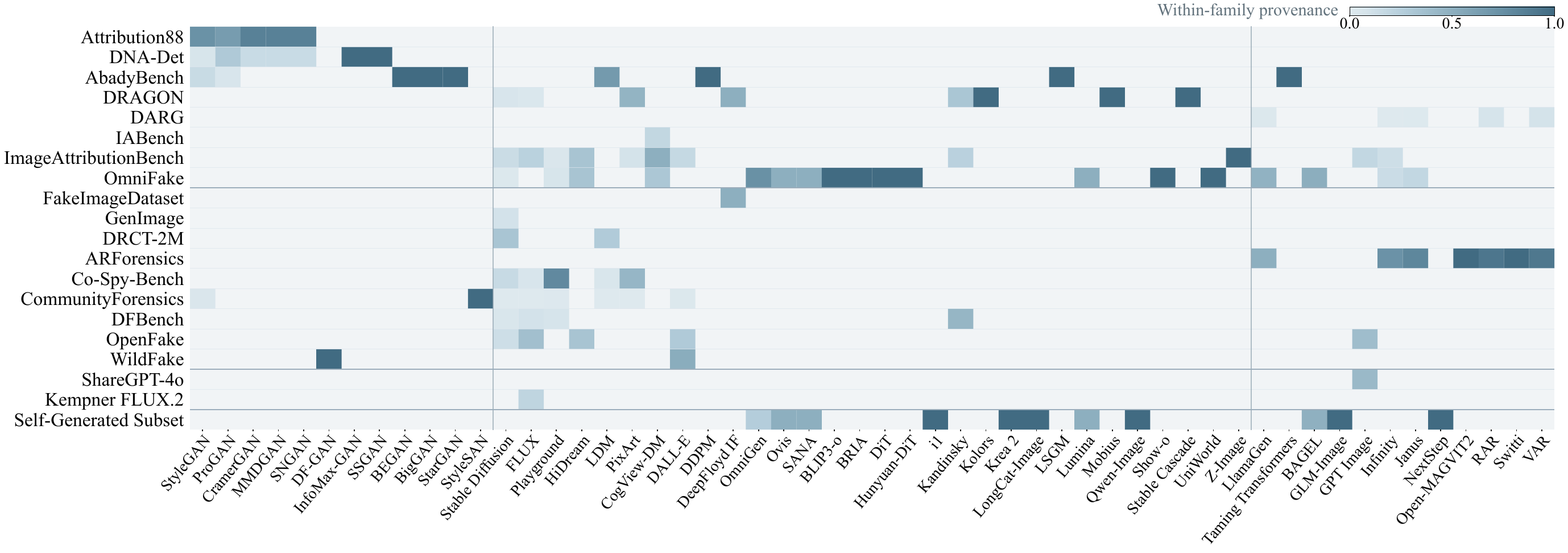}
\vspace{-3mm}
\caption{Collection provenance across 54 L2 model families and 20 source collections. Within each family, constituent L3 instances receive equal weight when aggregating their collection fractions. The heatmap is complementary to the image-weighted totals in \cref{tab:supp_collection_license}.}
\label{fig:supp_provenance}
\vspace{-4mm}
\end{figure*}

\noindent\textbf{Family-level provenance.}~Image-count statistics alone do not reveal whether model-family labels and the contributing collections are associated. To examine this relationship, we aggregate collection provenance over the L3 instances within each L2 family, assigning equal weight to each instance. The provenance composition in \cref{fig:supp_provenance} reveals substantial heterogeneity across model families. In particular, 28 of the 54 model families are represented by a single original collection, and the median family-level share of the dominant collection is 1.0. Dataset origin and source identity are thus not fully disentangled. This concentration indicates that source identity and dataset provenance are not fully disentangled. Consequently, attribution performance may partly reflect collection-specific acquisition or content characteristics. 

\subsection{Semantic Diversity and Qualitative Analysis}
\label{sec:supp_semantic_diversity}

We characterize visual-content diversity using a shared spherical $k$-means codebook with $K=256$, fitted in the frozen OpenCLIP ViT-g/14 feature space using Known-source images. The resulting codebook is fixed when assigning held-out images. For a sampled set from L3 source $g$, let $p_{g,k}$ denote the proportion assigned to cluster $k$. We measure the entropy-based effective number of clusters:
\begin{equation}
N_{\mathrm{eff}}(g)=\exp\!\left(-\sum_{k=1}^{256}p_{g,k}\ln p_{g,k}\right),
\label{eq:supp_effective_clusters}
\end{equation}
where $0\ln 0=0$. Unlike the number of occupied clusters, this measure accounts for the relative frequencies of cluster assignments.

For each of the 151 Known instances, we sample 500 images without replacement from its 12,000 benchmark images in each of ten deterministic runs and average the resulting $N_{\mathrm{eff}}$ values. For each U-L3 and U-L2 instance, we use all 500 frozen test images once. Within each L2 family, we report the median and interquartile range (IQR; 25th--75th percentiles) of the resulting L3-level diversity estimates, as shown in \cref{fig:benchmark_statistics}(b) of the main paper. Across all 183 sources, the median effective cluster counts are 10.02 for GANs, 58.48 for diffusion/flow, and 32.02 for AR models, respectively. These numbers reflect the visual-content coverage of the selected source samples, without implying semantic-category distributions or inherent capabilities of the generation paradigms. Moreover, feature-domain differences between Known and held-out sources can affect assignments to the frozen codebook.

\begin{figure*}
\centering
\includegraphics[width=0.78\linewidth]{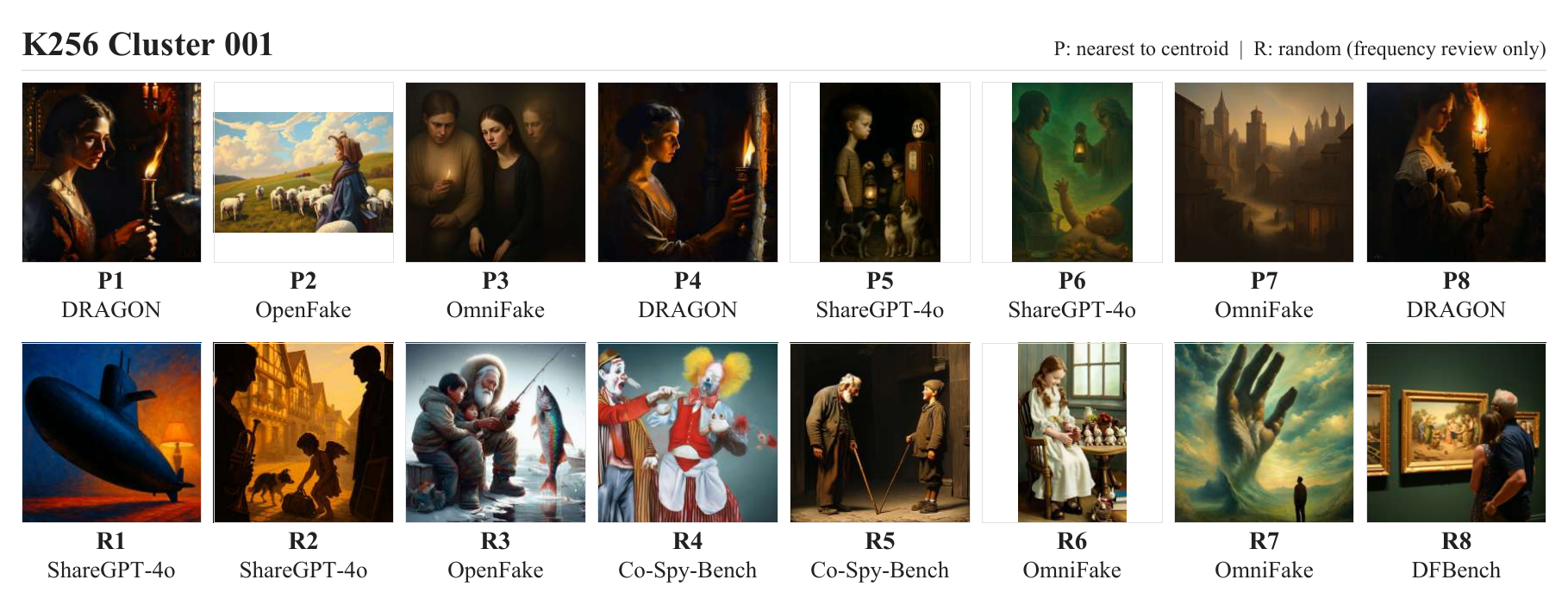}\par\vspace{-1.5mm}
\includegraphics[width=0.78\linewidth]{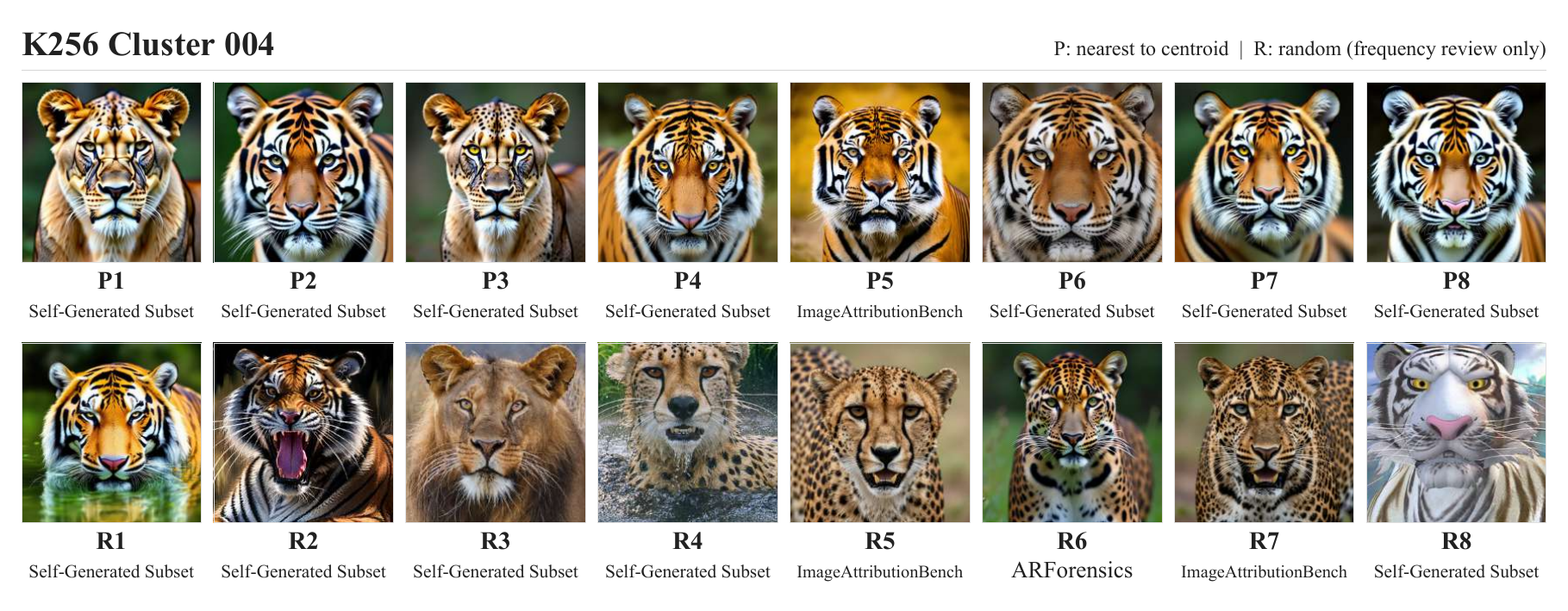}\par\vspace{-1.5mm}
\includegraphics[width=0.78\linewidth]{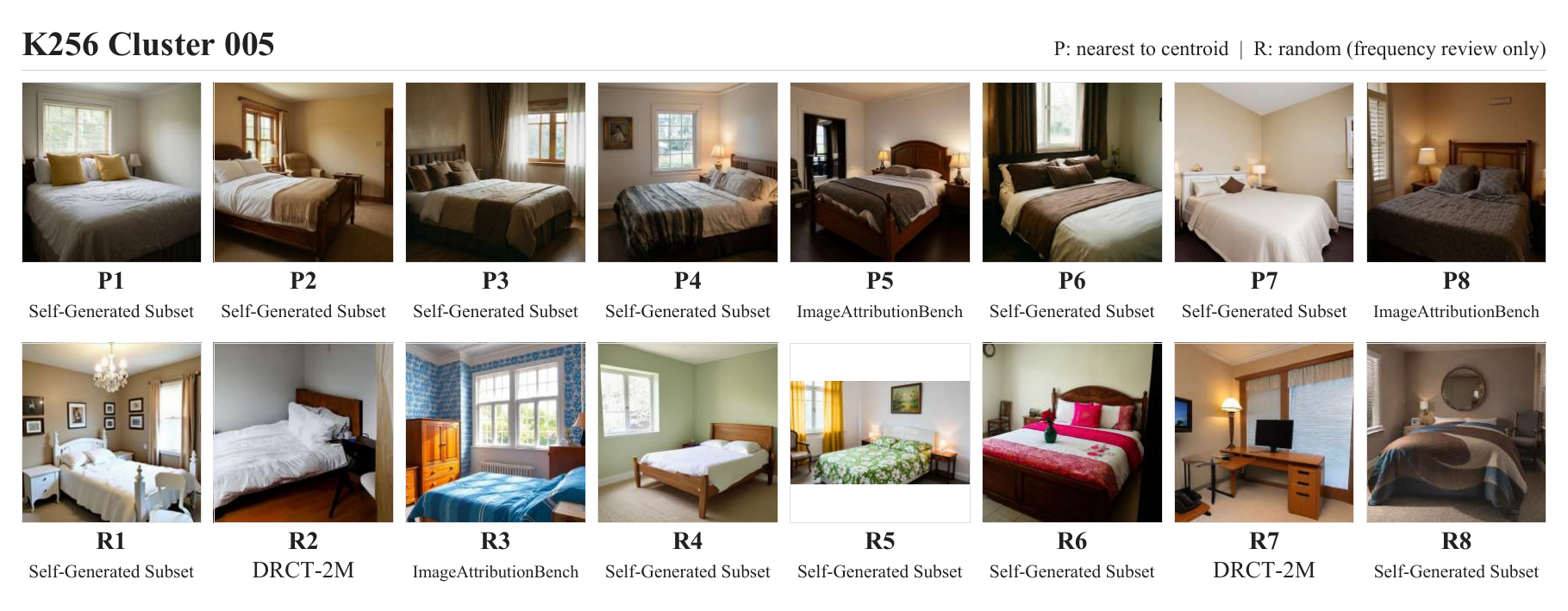}\par\vspace{-1.5mm}
\includegraphics[width=0.78\linewidth]{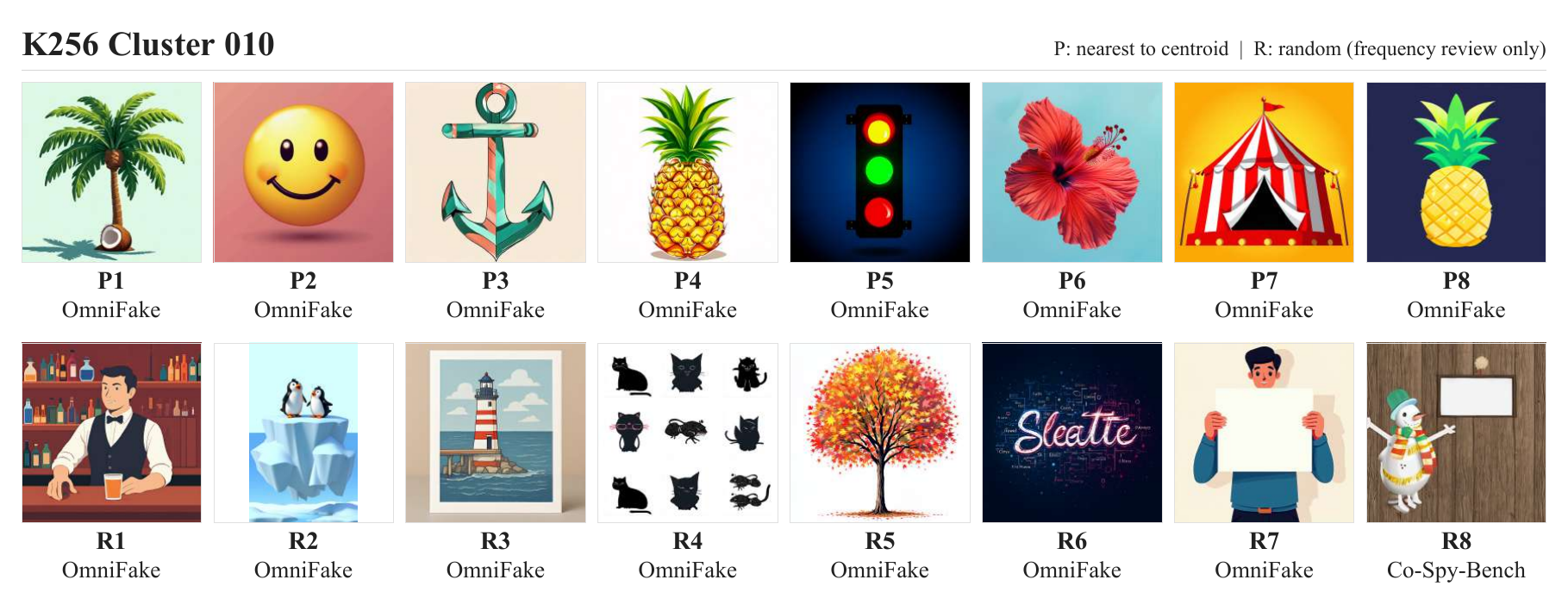}
\caption{\textbf{Qualitative examples of visual clusters (Part I).} Cluster 001: painterly illustrations and scenes; Cluster 004: large felines; Cluster 005: bedrooms and indoor scenes; Cluster 010: icons and stylized graphics. Each cluster contains eight centroid-nearest (P) and eight randomly selected (R) samples, annotated with their source collections.}
\label{fig:supp_clusters_part1}
\end{figure*}

\begin{figure*}
\centering
\includegraphics[width=0.78\linewidth]{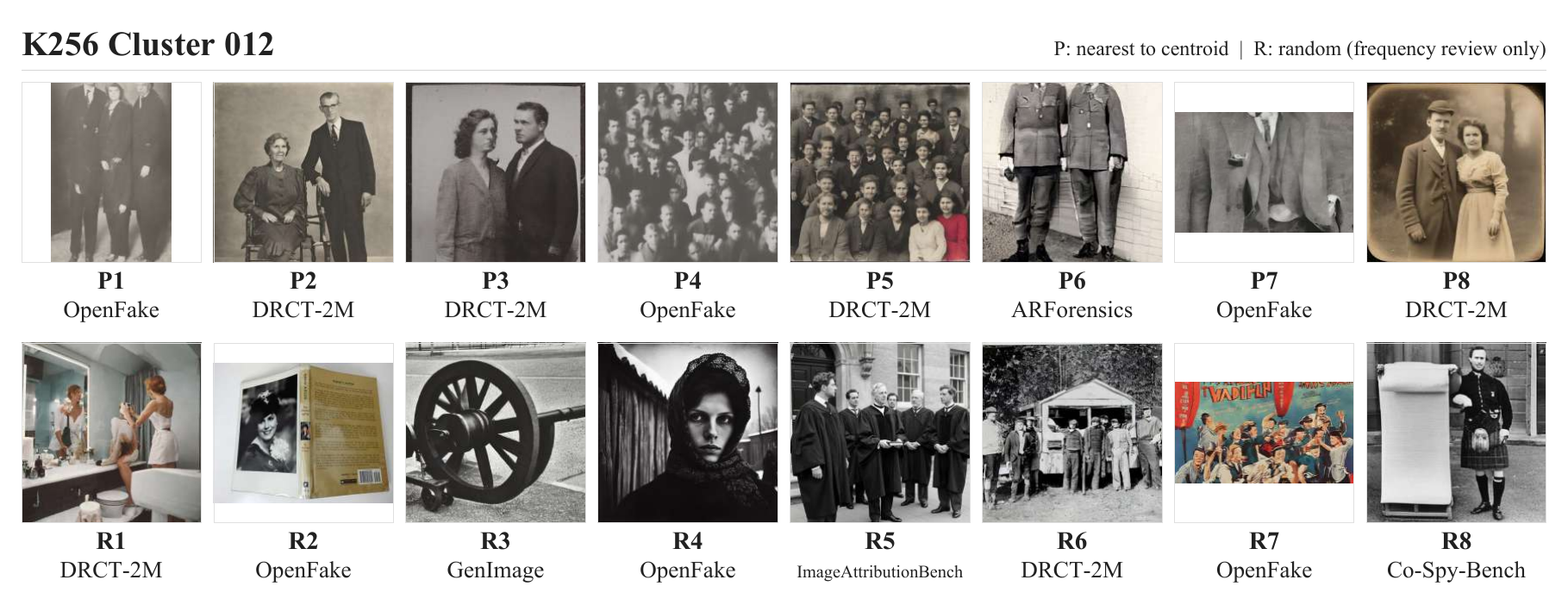}\par\vspace{-1.5mm}
\includegraphics[width=0.78\linewidth]{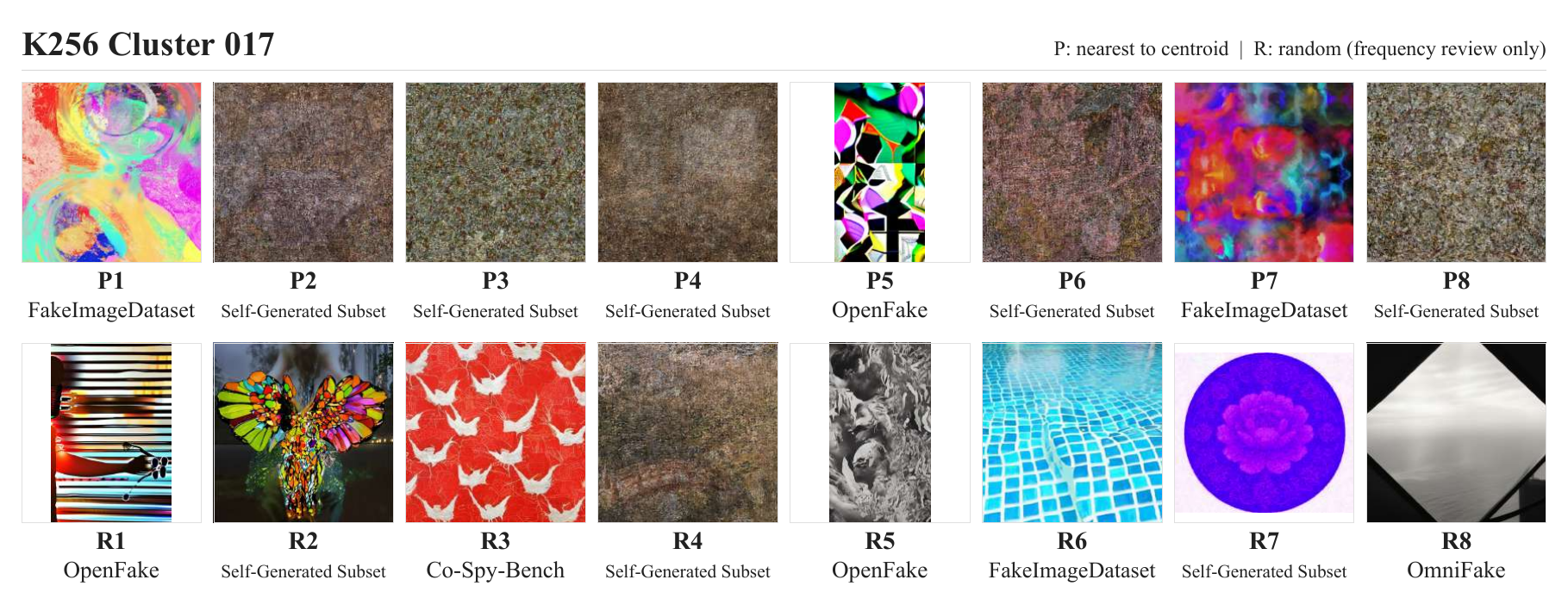}\par\vspace{-1.5mm}
\includegraphics[width=0.78\linewidth]{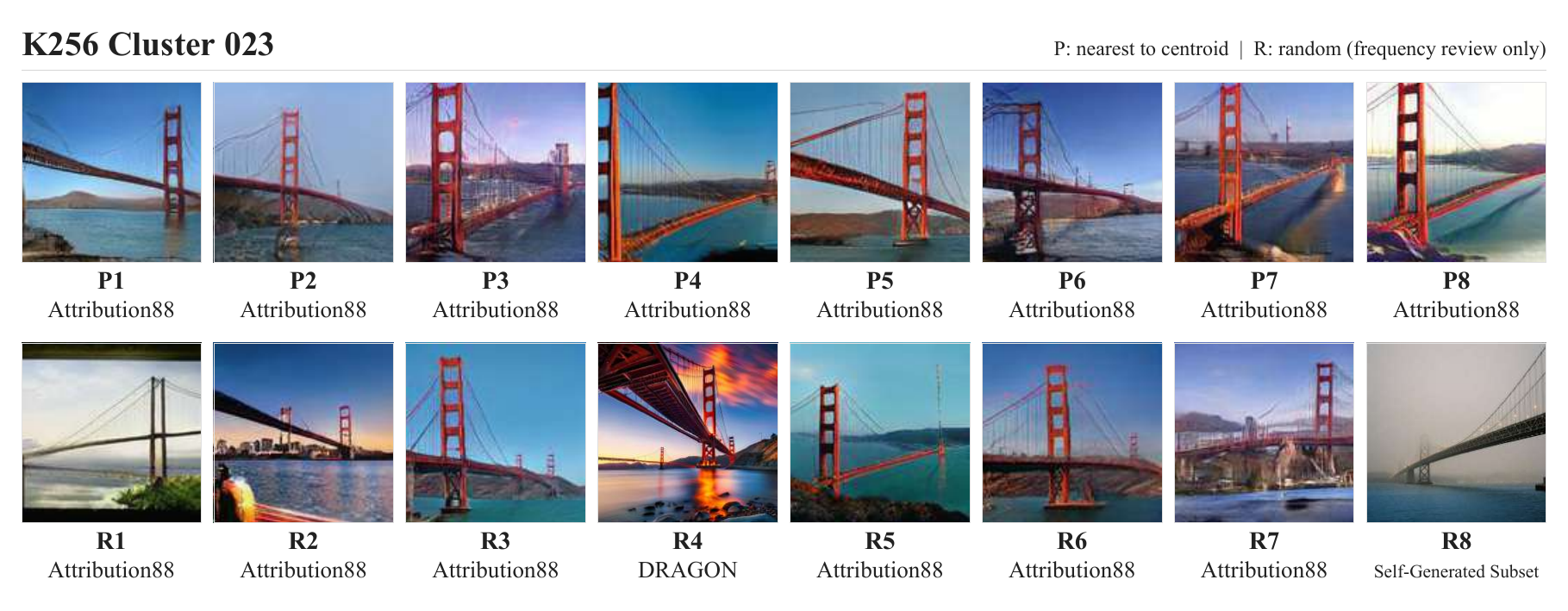}\par\vspace{-1.5mm}
\includegraphics[width=0.78\linewidth]{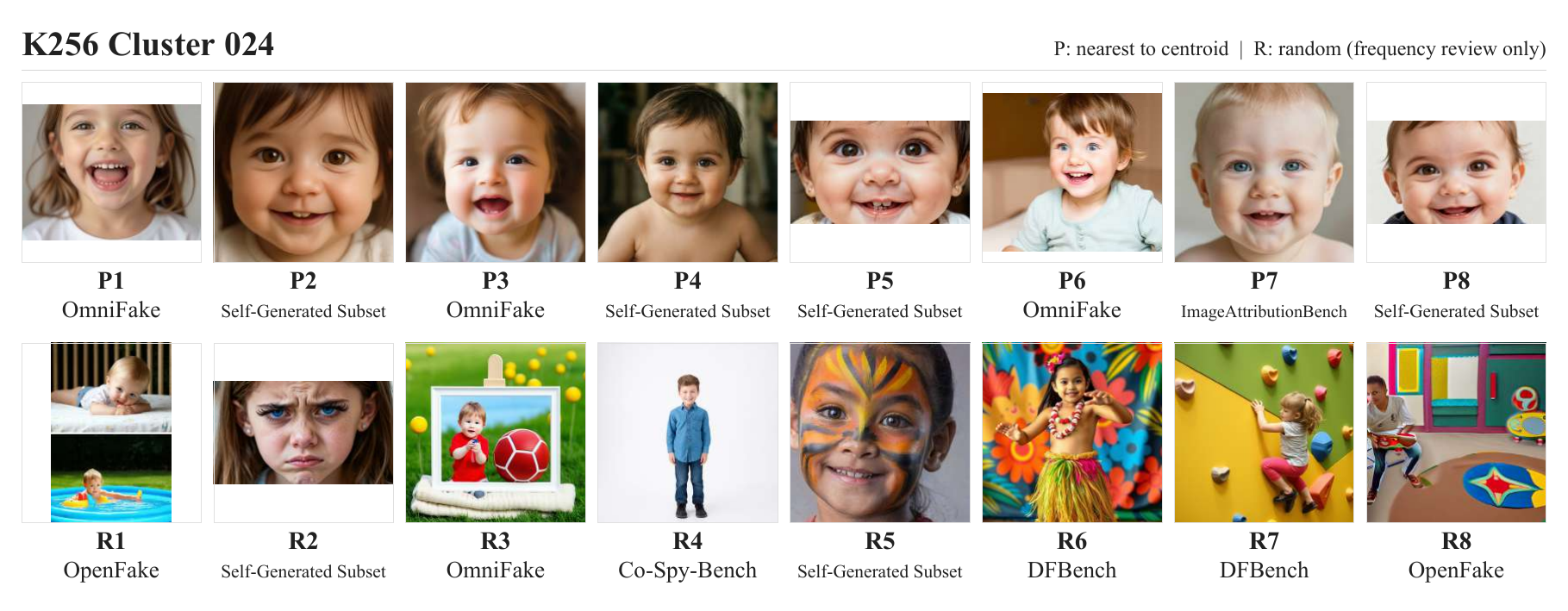}
\caption{\textbf{Qualitative examples of visual clusters (Part II).} Cluster 012: historical or monochrome images; Cluster 017: abstract textures and patterns; Cluster 023: images predominantly depicting the Golden Gate Bridge; Cluster 024: children and child-related scenes. Sampling and source-label conventions follow \cref{fig:supp_clusters_part1}.}
\label{fig:supp_clusters_part2}
\end{figure*}

\noindent\textbf{Qualitative cluster examples.}~To complement the entropy-based measure, \cref{fig:supp_clusters_part1,fig:supp_clusters_part2} presents eight clusters from the same frozen codebook. For each cluster, the first row (P1--P8) contains the eight samples nearest to its centroid in cosine similarity, while the second row (R1--R8) shows randomly selected members of the same cluster. Each sample is annotated with its original source collection. The examples reveal varying degrees of within-cluster coherence. Some clusters capture relatively specific objects or scenes, such as large felines (Cluster 004), bedrooms (Cluster 005), and the Golden Gate Bridge (Cluster 023). Others group images sharing broader visual characteristics, including illustration styles (Clusters 001 and 010), photographic appearance (Cluster 012), or abstract patterns (Cluster 017). Differences between centroid-nearest and random examples further show that visual proximity in OpenCLIP space does not necessarily indicate a shared semantic category. 

\section{Evaluation Protocol \& Baseline Adaptation}
\label{sec:supp_evaluation}

\subsection{Source Access and Evaluation Tracks}

We evaluate two attribution tracks under sample-only access. Benchmark-specific training, model selection, and reference enrollment use only \emph{Known} sources. U-L3 and U-L2 generators are neither queried nor enrolled. Released pretrained representations are used without adaptation to held-out sources, although their original pretraining data may overlap with benchmark sources. Thus, source holdout applies to benchmark-specific supervision and enrollment, not necessarily external pretraining. Classifier-based methods use all 167,000 test queries, whereas reference-based methods use a fixed, source-balanced subset of 18,300 queries. Results are compared within tracks.

\noindent\textbf{Granularity-specific prediction.}~We employ separate L1/L2/L3 predictors for classifier-based methods because different attribution granularities may require distinct discriminative cues and decision boundaries. In contrast, reference-based methods use frozen representations shared across all levels. Since enrolled coarse-level sources comprise known finer-level sources, we reuse the L3 reference gallery and derive L2/L1 scores through fixed aggregation rather than constructing separate reference sets. This design maintains consistent reference evidence across levels and avoids additional reference selection or optimization. Although alternative aggregation strategies are possible, our protocol focuses on evaluating the same representations under a standardized hierarchical scoring rule.

\subsection{Classifier-Based Baselines}

We adapt DNA-Det, RepMix, DE-FAKE, POSE, and two Universal Attribution (UA) classifiers to separate L1/L2/L3 prediction tasks. The following descriptions distinguish their original mechanisms from our implementations.

\noindent\textbf{DNA-Det~\cite{yang2022deepfake}.}~Originally developed for GAN architecture attribution, DNA-Det\footnote{https://github.com/ICTMCG/DNA-Det} combines image-transformation classification pretraining with patchwise contrastive learning to capture spatially consistent forensic traces. We train an attribution predictor for each enrolled label space.

\noindent\textbf{RepMix~\cite{bui2022repmix}.}~RepMix\footnote{https://github.com/tubui/image\_attribution} mixes intermediate representations during supervised learning to reduce dependence on semantics and image transformations. It jointly optimizes authenticity detection and source attribution. We retain this formulation by adding a Real class (label 0) at each level, yielding 4/47/152 output classes for L1/L2/L3. The Real class remains in the softmax normalization when computing synthetic-class probabilities, without renormalization. We extend its predominantly closed-set attribution setting with score-based rejection at inference.

\noindent\textbf{DE-FAKE~\cite{sha2023defake}.}~We adapt its hybrid image-text attributor\footnote{https://github.com/zeyangsha/De-Fake}. A BLIP-base captioner generates captions using deterministic three-beam decoding. Frozen CLIP ViT-B/32 encodes images and captions into 512-dimensional features, concatenated without normalization and fed to an multilayer perceptron with hidden dimensions 512 and 256 for source prediction. Captions and CLIP features are precomputed and cached for training and evaluation. Rejection of unsupported identities is added to the closed-set predictions.

\noindent\textbf{POSE~\cite{yang2023progressive}.}~POSE\footnote{https://github.com/ICTMCG/POSE} is explicitly designed for open-set model attribution by progressively learning augmentation models that expand the space of forensic traces beyond the enrolled generators. We retain its open-set-oriented training mechanism while fitting separate predictors to the benchmark hierarchy levels.

\noindent\textbf{Universal Attribution (UA)~\cite{cioni2024clip}.}~UA\footnote{https://github.com/ciodar/UniversalAttribution} applies lightweight supervised classification to intermediate representations of pretrained visual encoders. We fit logistic regression separately at each level using frozen LAION-2B-pretrained \href{https://huggingface.co/timm/vit_base_patch16_clip_224.laion2b}{CLIP ViT-B/16@224} (L6) and OpenAI-pretrained \href{https://huggingface.co/timm/vit_large_patch14_clip_336.openai}{CLIP ViT-L/14@336} (L12) features, denoted as \textbf{UA-B/16} and \textbf{UA-L/14}, respectively, in subsequent experiments.
\begin{table}[t]
\centering
\caption{Level-specific synthetic-class training budgets. RepMix additionally includes one Real class at each level.}
\label{tab:supp_training_budgets}
\footnotesize
\setlength{\tabcolsep}{5pt}
\begin{tabular}{rccr}
\toprule
Level & Classes & Images/class & Total \\
\midrule
L1: Paradigm & 3 & 50,000 & 150,000 \\
L2: Family   & 46 & 10,000 & 460,000 \\
L3: Instance & 151 & 10,000 & 1,510,000 \\
\bottomrule
\end{tabular}
\vspace{-4mm}
\end{table}

\noindent\textbf{Level-specific supervision.}~Simply relabeling the full L3 training set would give disproportionate weight to ancestors with more enrolled descendants. We therefore balance each training set at its prediction level (\cref{tab:supp_training_budgets}), allocating each L1/L2 class quota approximately equally among its Known L3 descendants. For example, the 50,000-image L1 quota corresponds to 500 images per GAN instance (100 instances), approximately 1,219--1,220 per diffusion/flow instance (41 instances), and 5,000 per AR instance (10 instances). A singleton L2 family supplies 10,000 images from its sole enrolled instance, while a 43-instance family supplies approximately 232--233 per instance. This balances supervision at the target level without altering validation/test distributions. Model selection uses Known validation data. RepMix additionally uses 50,000/10,000/10,000 Real training images at L1/L2/L3, respectively.

\subsection{Reference-Based Representations}

We compare nine frozen representations through a common gallery matcher instead of reproducing every method's native attribution head. The representation is held fixed, thus only the enrolled reference evidence and benchmark decision rule determine its predictions.

\noindent\textbf{CLIPs.}~We use frozen 768- and 1,024-dimensional intermediate CLS-token features from CLIP ViT-B/16@224 (L6)~\cite{cherti2023reproducible}, pretrained on LAION-2B, and ViT-L/14@336 (L12)~\cite{radford2021learning}, pretrained on OpenAI's web image--text pairs. Both encoders learn visual representations through contrastive image--text pretraining without explicit generator-identity supervision. Following UA~\cite{cioni2024clip}, we reuse these features but replace logistic regression with reference-based cosine matching. The two configurations are denoted as \textbf{CLIP-B/16} and \textbf{CLIP-L/14} in subsequent experiments.

\noindent\textbf{FSD-Attr~\cite{nguyen2025fsd}.}~Forensic Self-Descriptions (FSD) characterize multiscale forensic microstructures derived from image residuals. Its residual extractor is learned self-supervised from real images, followed by learned detection- and attribution-specific feature transformations. We use the released v1.2.0 attribution-transformed, 960-dimensional descriptors\footnote{https://github.com/ductai199x/Forensic-Self-Descriptions-CVPR25} and replace the native source-specific Gaussian mixture models with the common reference matcher.

\noindent\textbf{Model Synthesis~\cite{yang2025modelsynthesis}.}~Model Synthesis trains a transferable fingerprint extractor using 5,760 synthesized surrogate models spanning 288 architectures, with CelebA and LSUN images as source content. Image residuals are extracted by a denoiser and transformed into Fourier magnitude spectra, from which a ResNet50-based encoder learns discriminative fingerprints. We use the released extractor\footnote{https://github.com/TianyunYoung/Model-Fingerprint}, averaging features from nine $128\times128$ crops into a 2,048-dimensional descriptor. Its native 1:N identification averages ten support features per source into a prototype, and queries are compared with these prototypes by cosine similarity. We instead apply the common reference-wise matcher.

\noindent\textbf{LIDA-Full~\cite{wang2026lida}.}~LIDA learns forensic representations from low-bit-plane image information through real-image pretraining on ImageNet, followed by few-shot attribution adaptation using real and generator-labeled synthetic images. We use the released fine-tuned checkpoint\footnote{https://github.com/hongsong-wang/LIDA} and extract 2,048-dimensional full-image features. Its native Rank-1 attribution selects the gallery image with the highest cosine similarity to the query. 

\noindent\textbf{OmniDFA~\cite{wu2026few}.}~OmniDFA combines global and local forensic cues through a dual-backbone encoder trained on real and generator-labeled synthetic images from OmniFake. We evaluate four released checkpoints\footnote{https://github.com/teheperinko541/OmniDFA}: Part1, Part2, and Part3, each trained with 30 generator classes, and ZeroShot, trained with 33 generator classes. We extract 128-dimensional features and replace its native mean-prototype classifier with the common reference-wise matcher.

\noindent\textbf{Reference budget and matching.}~To ensure identical reference evidence, we enroll 100 fixed Known-training images per L3 source, yielding a 15,100-image gallery disjoint from test queries. For all representations, L3 scores are computed as the maximum cosine similarity over each source's references. L2 and L1 scores are obtained by equally averaging their enrolled immediate-child scores, with independent predictions at each level. 


\subsection{Evaluation Conventions}

\noindent\textbf{Knownness and rejection.}~At each hierarchy level, the highest-scoring enrolled identity is selected, with its score $s_\ell(x)$ serving as the knownness measure. Classifier-based methods use method-specific attribution scores, typically maximum softmax probability (MSP) over enrolled synthetic classes. For RepMix, the additional Real output remains in the softmax normalization. Reference-based methods use the maximum enrolled-class score. These scores enable open-set evaluation without enrolling unknown sources, although their numerical scales are not directly comparable across methods.

AUROC and AU-OSCR assess open-set discrimination by sweeping knownness thresholds. For evaluation at a fixed operating point, a separate threshold $\tau_\ell$ is calibrated for each method and hierarchy level using only Known validation scores, targeting 95\% Known acceptance. A query is accepted at level $\ell$ if $s_\ell(x)\ge\tau_\ell$ and rejected otherwise. 

\begin{figure*}[t]
    \centering
    \begin{minipage}[t]{\columnwidth}
        \centering
        \includegraphics[width=\linewidth]{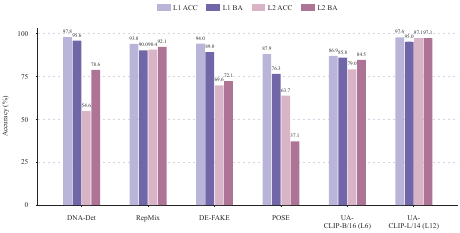}
        \centering \footnotesize (a) Classifier-based methods
    \end{minipage}
    \quad
    \begin{minipage}[t]{\columnwidth}
        \centering
        \includegraphics[width=\linewidth]{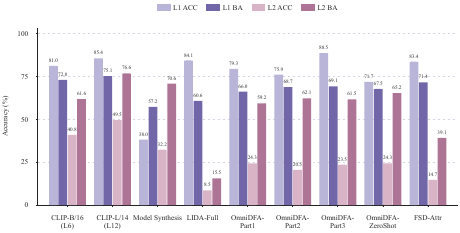}
        \centering \footnotesize (b) Reference-based methods
    \end{minipage}
    \caption{\textbf{Overall (ACC) and balanced (BA)
    attribution accuracy on Known queries.} ACC values are identical to those reported in \cref{tab:classifier_main,tab:reference_main}.}
    \label{fig:supp_known_acc_ba}
    \vspace{-4mm}
\end{figure*}

\noindent\textbf{Metric cohorts.}~Top-1 accuracy (ACC) is measured before rejection wherever the target identity is enrolled: L1 on $K$, $U_3$, and $U_2$; L2 on $K$ and $U_3$; and L3 on $K$. AUROC measures known--unknown score separation, whereas AU-OSCR additionally requires correct identification of accepted Known queries. All open-set comparisons use $K$ as the known-positive cohort: $K$ versus $U_2$ at L2, and $K$ versus $U_3$ or $U_2$ separately at L3. The L2 accuracy on $U_3$ is reported separately, despite its valid enrolled family identity. Let $c_\ell(x)=\mathbf{1}[\hat y_\ell(x)=y^{(\ell)}(x)]$ indicate correct identification of a Known query at level $\ell$. For an unknown cohort $\mathcal U$ and threshold $t$, the true positive rate (TPR), correct classification rate (CCR), and false positive rate (FPR) are
\begin{equation}
\label{eq:supp_oscr_rates}
\begin{aligned}
\mathrm{TPR}_\ell(t)
&=\frac{1}{|K|}
\sum_{x\in K}\mathbf{1}[s_\ell(x)\ge t],\\
\mathrm{CCR}_\ell(t)
&=\frac{1}{|K|}
\sum_{x\in K}c_\ell(x)
\mathbf{1}[s_\ell(x)\ge t],\\
\mathrm{FPR}_\ell(t)
&=\frac{1}{|\mathcal U|}
\sum_{x\in\mathcal U}
\mathbf{1}[s_\ell(x)\ge t].
\end{aligned}
\end{equation}
AUROC and AU-OSCR are the areas under the TPR--FPR and CCR--FPR curves, respectively. Both curves sweep all distinct knownness scores, including the reject-all and accept-all endpoints, with tied scores handled jointly.

\begin{table}[t]
\centering
\caption{\textbf{Test-set composition across hierarchical levels.} \#L2 and \#L3 denote the numbers of distinct families and instances within each population. Cls. / Ref. Track denote the query sets for classifier-based / reference-based methods, respectively.}
\label{tab:supp_test_composition}
\resizebox{\columnwidth}{!}{%
\begin{tabular}{llrrrr}
\toprule
Test Population & Paradigm & \#L2 & \#L3 & Cls. Track & Ref. Track \\
\midrule
\multirow{4}{*}{Known}
 & GAN     & 10 & 100 & 100,000 & 10,000 \\
 & DM/Flow & 26 &  41 &  41,000 &  4,100 \\
 & AR      & 10 &  10 &  10,000 &  1,000 \\
\cmidrule(l){2-6}
 & \textit{Subtotal} & 46 & 151 & 151,000 & 15,100 \\
\midrule
\multirow{4}{*}{U-L3}
 & GAN     &  7 &  7 & 3,500 & 700 \\
 & DM/Flow & 11 & 11 & 5,500 & 1,100 \\
 & AR      &  2 &  2 & 1,000 & 200 \\
\cmidrule(l){2-6}
 & \textit{Subtotal} & 20 & 20 & 10,000 & 2,000 \\
\midrule
\multirow{4}{*}{U-L2}
 & GAN     & 2 & 3 & 1,500 & 300 \\
 & DM/Flow & 4 & 7 & 3,500 & 700 \\
 & AR      & 2 & 2 & 1,000 & 200 \\
\cmidrule(l){2-6}
 & \textit{Subtotal} & 8 & 12 & 6,000 & 1,200 \\
\midrule
\multicolumn{2}{l}{\textbf{Total (unique)}}
 & 54 & 183 & 167,000 & 18,300 \\
\bottomrule
\end{tabular}%
}
\vspace{-4mm}
\end{table}

\section{Additional Experimental Results}
\label{sec:supp_experiments}

We provide additional diagnostics for the three source-knowledge conditions defined in the main paper. Unless stated otherwise, analyses use the frozen evaluation splits and method-specific prediction records.

\subsection{Attribution of Known Sources}
\label{sec:supp_known}

We first examine hierarchy-induced class imbalance and its impact on aggregate evaluation metrics (\cref{sec:acc_balanced_acc}), followed by an analysis of where class-wise performance disparities occur (\cref{sec:class_wise_attr_performance}). We then investigate potential acquisition-attribute shortcuts (\cref{sec:shortcut_diagnostic}) and assess how much source information is preserved in incorrect predictions through hierarchical error analysis (\cref{sec:hiera_error_severity}).

\noindent\textbf{Hierarchy-Induced Class Imbalance.}~The test queries are balanced at the L3 instance level within each population, but not necessarily at coarser levels. As shown in \cref{tab:supp_test_composition}, GAN, diffusion/flow, and AR account for 66.23\%, 27.15\%, and 6.62\% of Known queries, respectively. Diffusion/flow instead constitutes the largest share of U-L3 (55.00\%) and U-L2 (58.33\%) queries. This imbalance is more pronounced across L2 families. As displayed in \cref{fig:benchmark_statistics}(a), the 36 singleton families represent 78.26\% of the enrolled families but only 23.84\% of Known queries, while the largest family contains 43 enrolled instances. Thus, uniform L3 instance-level sampling induces unequal class supports at coarser levels. The relative class composition is identical across the two evaluation tracks within each population, although their query counts differ.

\subsubsection{Class-Balanced Attribution Performance}
\label{sec:acc_balanced_acc}

To account for unequal class support, we complement overall accuracy (ACC) with balanced accuracy (BA), the macro-averaged recall across ground-truth classes. Specifically, for class recall $r_c$ and support $n_c$,
\begin{equation}
\mathrm{ACC}=\frac{\sum_{c=1}^{C}n_c r_c}{\sum_{c=1}^{C}n_c},
\qquad
\mathrm{BA}=\frac{1}{C}\sum_{c=1}^{C}r_c.
\end{equation}
BA equals ACC for Known L3 and U-L3 L2 due to equal class support. We therefore focus on Known L1/L2 in \cref{fig:supp_known_acc_ba}. At L1, BA is lower than ACC for all six classifiers and eight of nine reference-based representations. Class balancing also reverses the ranking of CLIP-L/14 and OmniDFA-Part3 (75.08\% vs. 69.12\% BA). At L2, classifier BA--ACC differences range from $-26.68$ pp (POSE) to $+24.03$ pp (DNA-Det), while UA-L/14 achieves nearly identical scores (97.11\% BA vs. 97.14\% ACC). All nine representations instead show higher BA than ACC, by 6.98--41.60 pp, indicating lower recall among higher-support families on average. Notably, Model Synthesis achieves 70.65\% BA despite only 32.19\% ACC. These discrepancies motivate examining recall at the individual class level.

\begin{figure*}[t]
    \centering
    \resizebox{\textwidth}{!}{%
        \includegraphics{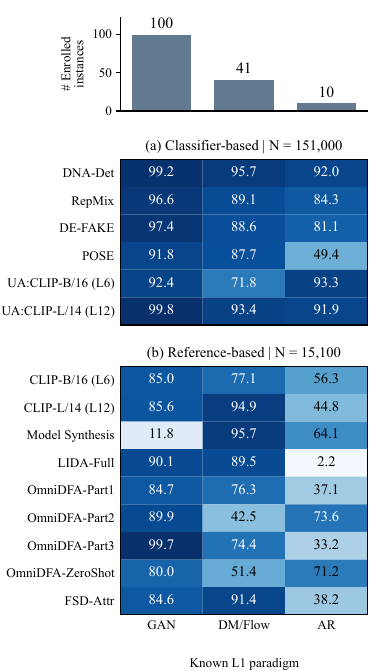}%
        \hspace{2mm}%
        \includegraphics{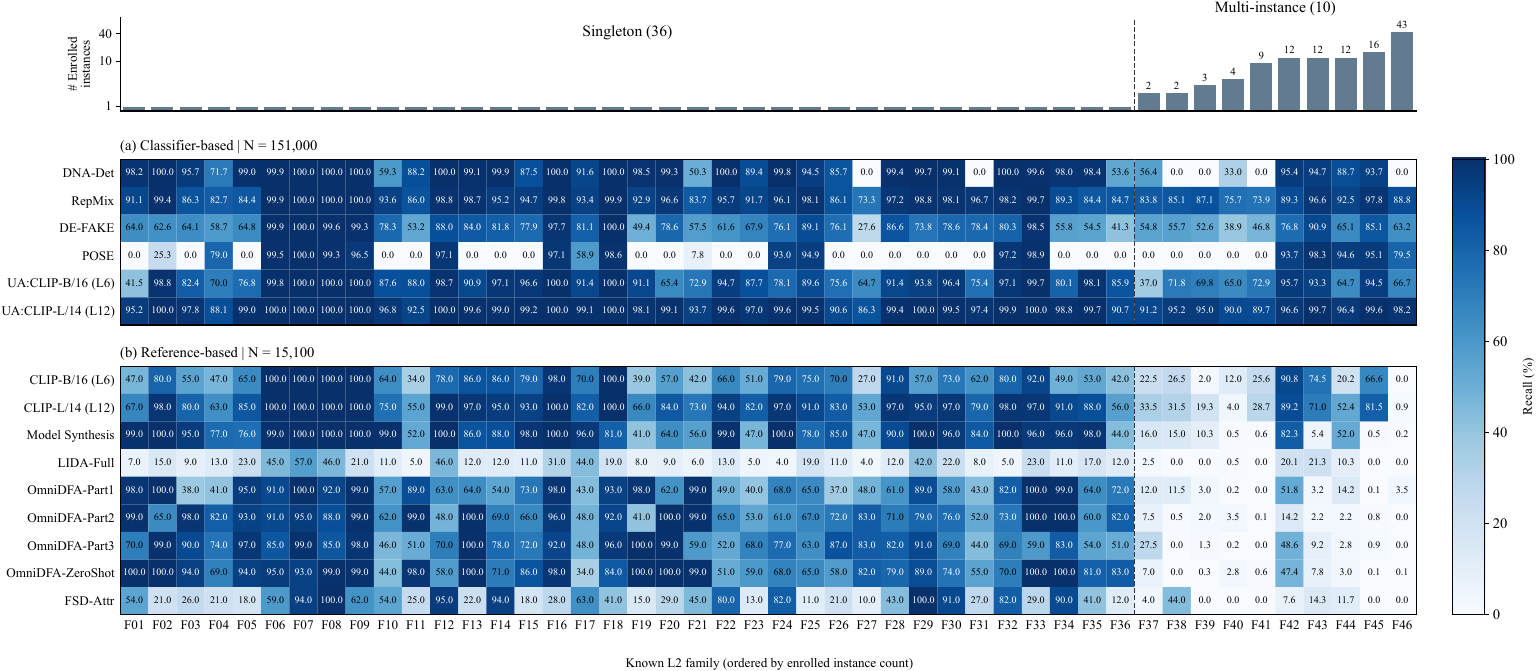}%
    }
    \caption{\textbf{L1 per-paradigm (left) and L2 per-family (right) class-wise attribution performance on Known queries.} The top panels indicate the number of enrolled L3 instances per class. Classifier-based and reference-based methods are evaluated on 151,000 and 15,100 Known queries, respectively. Families F01--F46 are defined in \cref{tab:supp_source_inventory}. All recall values are computed before rejection.}
    \label{fig:supp_known_l1_l2_classwise_recall}
    \vspace{-4mm}
\end{figure*}

\begin{figure}[t]
    \centering
    \includegraphics[width=\linewidth]{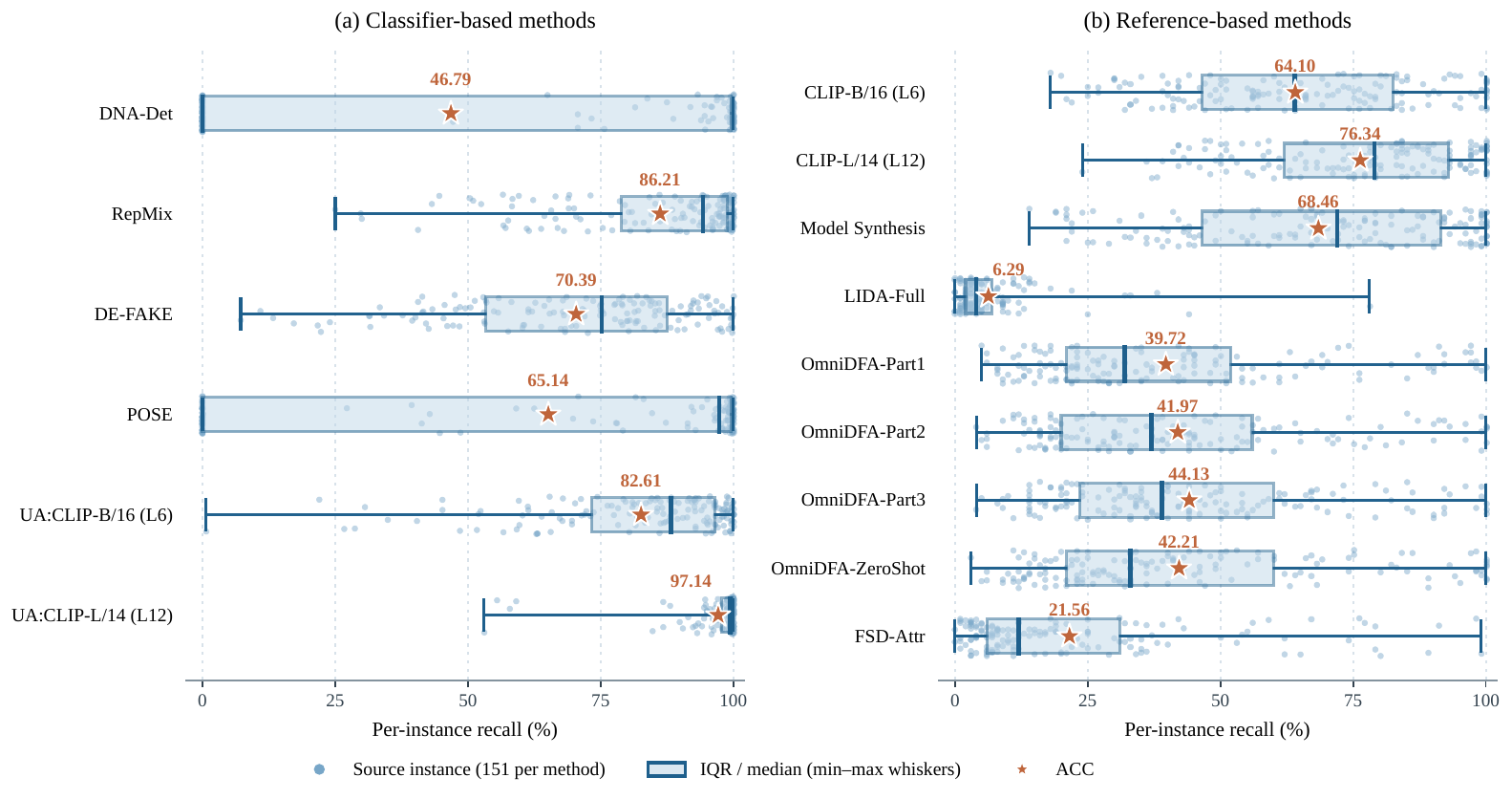}
    \caption{\textbf{Distribution of L3 per-instance recall across 151 Known sources.} Boxes denote the interquartile range and median. ACC values are identical to those reported in \cref{tab:classifier_main,tab:reference_main}.}
    \label{fig:supp_l3_instance_recall_distribution}
    \vspace{-4mm}
\end{figure}

\subsubsection{Class-wise Attribution Performance}
\label{sec:class_wise_attr_performance}

\Cref{fig:supp_known_l1_l2_classwise_recall,fig:supp_l3_instance_recall_distribution} reveal substantial class-wise heterogeneity. At L1, most methods favor GAN over AR sources. For example, OmniDFA-Part3 achieves 99.73\% GAN recall but only 33.20\% AR recall, whereas Model Synthesis favors diffusion/flow over GAN sources. At L2, all nine reference-based representations achieve higher family-macro recall on singleton than multi-instance families, with gaps of 12.80--75.15 pp. This trend is not universal among classifiers: POSE favors multi-instance families by 11.59 pp, while UA-L/14 performs consistently well in both groups (95.18\% and 97.64\%). At L3, despite ACC equaling BA, DNA-Det and POSE completely fail on 77 and 44 of the 151 instances, respectively. POSE nevertheless attains 97.30\% median recall. In contrast, UA-L/14 exhibits a narrow interquartile range of 97.80--99.80\%. Reference-based median recalls range from 4\% (LIDA-Full) to 79\% (CLIP-L/14). Thus, even class-balanced aggregate metrics can conceal pronounced instance-level disparities.


\begin{figure*}[t]
    \centering
    \begin{minipage}[t]{\columnwidth}
        \centering
        \includegraphics[width=\linewidth]{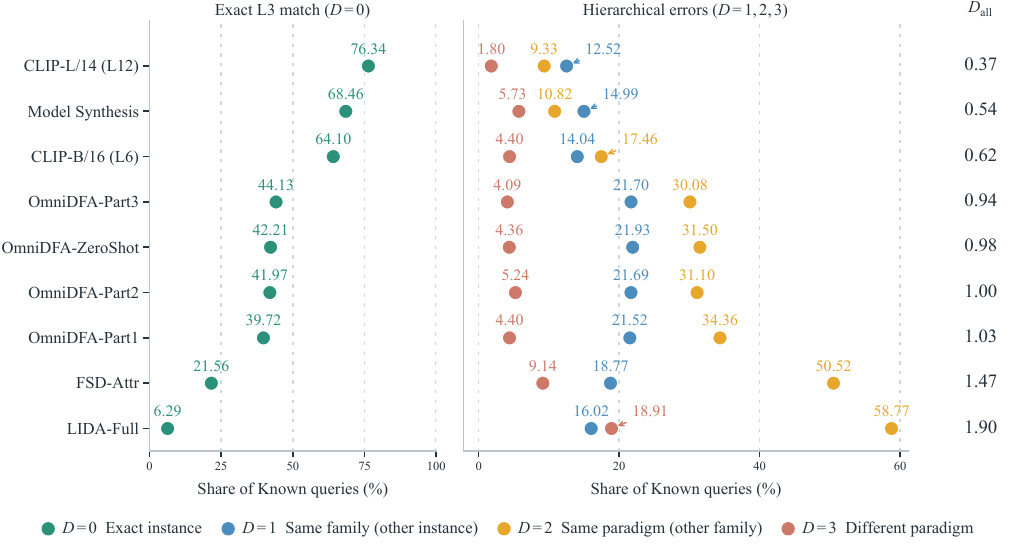}
        \centering \footnotesize (a) L3 instance-level attribution
    \end{minipage}
    \quad
    \begin{minipage}[t]{\columnwidth}
        \centering
        \includegraphics[width=\linewidth]{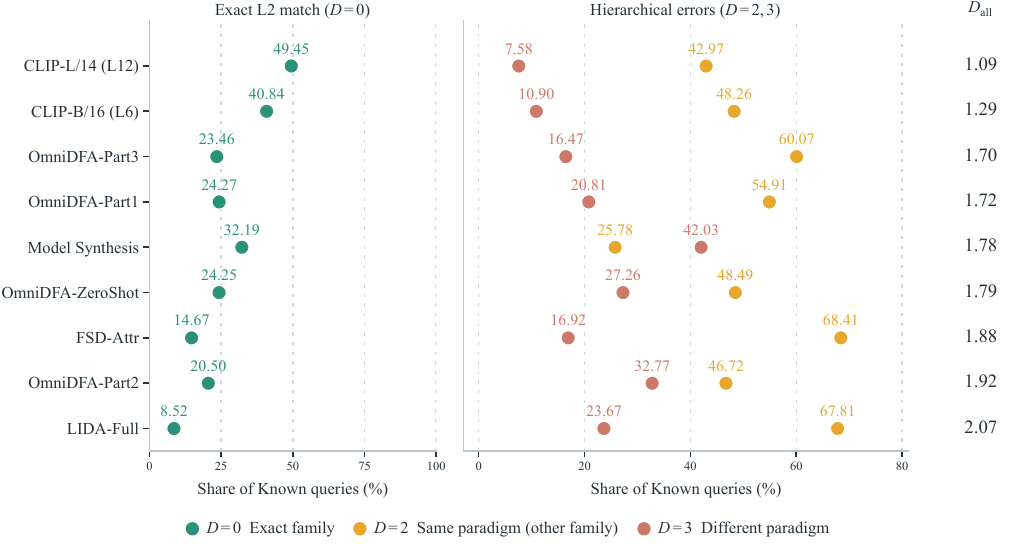}
        \centering \footnotesize (b) L2 family-level attribution
    \end{minipage}
    \vspace{-2mm}
    \caption{\textbf{Hierarchical composition of reference-based attribution predictions on 15,100 Known queries.} (a) L3 instance-level and (b) L2 family-level attribution. Following \cref{fig:classifier_l3_hierarchical_distance}, predictions are grouped by hierarchical distance $D$.} 
    \label{fig:supp_reference_hierarchical_distance}
    \vspace{-2mm}
\end{figure*}

\begin{figure}[t]
    \centering
    \includegraphics[width=\columnwidth]{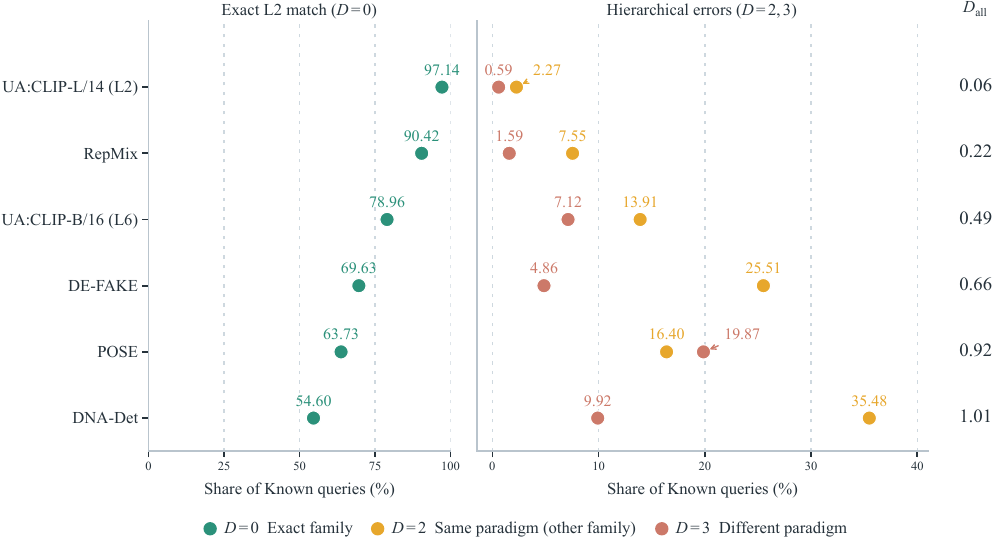}
    \vspace{-4mm}
    \caption{\textbf{Hierarchical composition of classifier-based L2 attribution predictions on 151,000 Known queries.} The hierarchical distance $D$ is defined following \cref{fig:classifier_l3_hierarchical_distance}.} 
    \label{fig:supp_classifier_l2_hierarchical_distance}
    \vspace{-4mm}
\end{figure}

\subsubsection{Acquisition-Attribute Shortcut Diagnostic}
\label{sec:shortcut_diagnostic}

We assess potential acquisition-attribute shortcuts using frequency-based lookup classifiers. For each metadata signature, the classifier predicts the most frequent source label at the corresponding hierarchy level from a labeled Core reference pool of 15,100 Known images (100 per L3 source). Ties are resolved deterministically, and unseen signatures fall back to the global majority class. Evaluation uses 15,100 image-disjoint Known queries, relying only on native image format, resolution, and aspect ratio, without accessing image pixels or learned representations. \Cref{tab:supp_metadata_shortcut} reports two baselines: Chance assumes uniform random guessing over enrolled classes, whereas Majority always predicts the most frequent class in the reference pool. Resolution alone achieves 87.45\% L1 accuracy, compared with 66.23\% for Majority. Combining format and resolution yields the highest metadata-only L2 and L3 accuracies (38.07\% and 9.97\%), exceeding their Majority baselines by 9.59 and 9.31 percentage points, respectively. These results demonstrate source-correlated acquisition attributes but do not establish whether attribution methods exploit them.

\begin{table}[t]
\centering
\caption{Metadata-only attribution ACC on Known queries (\%).}
\label{tab:supp_metadata_shortcut}
\resizebox{\linewidth}{!}{%
\begin{tabular}{lcccccc}
\toprule
Level & Chance & Majority & Format & Resolution & Aspect & Format+Resolution \\
\midrule
L1 (3)   & 33.33 & 66.23 & 70.52 & \textbf{87.45} & 70.13 & 87.44 \\
L2 (46)  &  2.17 & 28.48 & 31.64 & 36.02 & 29.64 & \textbf{38.07} \\
L3 (151) &  0.66 &  0.66 &  1.99 &  7.25 &  1.62 & \textbf{9.97} \\
\bottomrule
\end{tabular}}
\vspace{-4mm}
\end{table}

\subsubsection{Hierarchical Error Severity}
\label{sec:hiera_error_severity}

We extend the classifier-based L3 hierarchical error analysis in \cref{fig:classifier_l3_hierarchical_distance} to classifier-based L2 (\cref{fig:supp_classifier_l2_hierarchical_distance}) and reference-based L2/L3 attribution (\cref{fig:supp_reference_hierarchical_distance}). The results reveal substantial differences in error severity across methods. For instance, DNA-Det's L2 errors predominantly remain within the correct paradigm, whereas POSE exhibits more cross-paradigm errors. Moreover, higher ACC does not necessarily imply lower hierarchical distance: at L2, Model Synthesis achieves higher ACC than OmniDFA-Part3 (32.19\% vs. 23.46\%) but a larger $D_{\mathrm{all}}$ (1.78 vs. 1.70), primarily reflecting its substantially higher cross-paradigm error rate (42.03\% versus 16.47\%). Therefore, hierarchical error analysis complements ACC by quantifying the source information preserved in incorrect predictions.

\subsection{Attribution under Source Novelty}
\label{sec:supp_novelty}

We extend the analysis of source novelty in four directions: source-wise recovery of enrolled ancestors (\cref{sec:ancester_recovery}), open-set attribution across operating regions (\cref{sec:openset_oscr}), source-dependent rejection difficulty (\cref{sec:sourcewise_false_acceptance}), and the hierarchical consequences of failed rejection (\cref{sec:hierarchical_false_acceptance}).

\subsubsection{Source-wise Ancestor Recovery}
\label{sec:ancester_recovery}

We examine recovery of enrolled ancestors at L2 and L1 for the 20 U-L3 instances and at L1 for the 12 U-L2 instances. For each held-out instance $s$ and attribution level $\ell$, we compute the accuracy change relative to matched Known queries:
\begin{equation}
\label{eq:supp_sourcewise_change}
\Delta_s^{(\ell)}
= A_{U,s}^{(\ell)}-A_{K,\mathrm{match}(s)}^{(\ell)},
\end{equation}
where $A_{U,s}^{(\ell)}$ is the accuracy on queries from $s$, and $A_{K,\mathrm{match}(s)}^{(\ell)}$ is the accuracy at level $\ell$ on Known queries from the same L2 family for U-L3 or the same L1 paradigm for U-L2. Each held-out instance contributes 500 classifier-based or 100 reference-based queries and receives equal weight in the source-macro averages. \Cref{tab:c02_sourcewise_summary} summarizes the matched Known accuracy ($K$), held-out accuracy ($U$), and signed change ($\Delta=U-K$).

\begin{table}[t]
\centering
\caption{Source-macro ancestor recovery performance. $K$ and $U$ denote matched Known and held-out accuracies (\%), respectively. $\Delta=U-K$ is expressed in percentage points (pp).}
\label{tab:c02_sourcewise_summary}
\resizebox{\linewidth}{!}{%
\begin{tabular}{l*{9}{r}}
\toprule
& \multicolumn{3}{c}{L2 @ U-L3} & \multicolumn{3}{c}{L1 @ U-L3} & \multicolumn{3}{c}{L1 @ U-L2} \\
\cmidrule(lr){2-4}\cmidrule(lr){5-7}\cmidrule(lr){8-10}
Method & K & U & $\Delta$ & K & U & $\Delta$ & K & U & $\Delta$ \\
\midrule
\multicolumn{10}{l}{\textit{Classifier-based}} \\
DNA-Det & 69.14 & 21.72 & -47.42 & 96.08 & 89.11 & -6.97 & 95.95 & 57.63 & -38.31 \\
RepMix & 89.65 & 35.62 & -54.03 & 90.93 & 87.17 & -3.76 & 90.21 & 55.37 & -34.84 \\
DE-FAKE & 68.97 & 14.83 & -54.14 & 91.71 & 79.57 & -12.14 & 89.56 & 60.45 & -29.11 \\
POSE & 37.81 & 19.67 & -18.14 & 84.56 & 80.19 & -4.37 & 82.35 & 54.18 & -28.17 \\
UA-B/16 & 78.73 & 30.39 & -48.34 & 80.04 & 78.94 & -1.10 & 80.53 & 54.57 & -25.96 \\
UA-L/14 & 96.10 & 39.98 & -56.12 & 93.77 & 92.08 & -1.69 & 94.74 & 73.28 & -21.45 \\
\addlinespace[2pt]
\multicolumn{10}{l}{\textit{Reference-based}} \\
CLIP-B/16 & 50.98 & 12.05 & -38.93 & 82.24 & 83.85 & +1.61 & 75.64 & 68.92 & -6.72 \\
CLIP-L/14 & 62.85 & 20.90 & -41.95 & 89.79 & 86.15 & -3.64 & 84.20 & 65.00 & -19.20 \\
Model Synthesis & 51.19 & 22.40 & -28.79 & 64.70 & 67.55 & +2.85 & 69.45 & 55.33 & -14.12 \\
LIDA-Full & 12.64 & 7.60 & -5.04 & 79.34 & 87.65 & +8.31 & 75.10 & 40.58 & -34.51 \\
OmniDFA-Part1 & 42.94 & 19.90 & -23.04 & 83.21 & 90.50 & +7.29 & 71.89 & 49.00 & -22.89 \\
OmniDFA-Part2 & 44.95 & 17.85 & -27.10 & 65.75 & 71.80 & +6.05 & 59.54 & 51.33 & -8.20 \\
OmniDFA-Part3 & 44.33 & 18.80 & -25.53 & 88.44 & 90.40 & +1.96 & 73.89 & 43.17 & -30.72 \\
OmniDFA-ZeroShot & 47.00 & 17.40 & -29.60 & 68.89 & 77.15 & +8.26 & 61.85 & 46.92 & -14.94 \\
FSD-Attr & 23.78 & 10.55 & -13.23 & 86.22 & 89.50 & +3.28 & 80.86 & 50.25 & -30.61 \\
\bottomrule
\end{tabular}}
\vspace{-4mm}
\end{table}

\noindent\textbf{Family recovery under instance novelty (L2@U-L3).}~All 15 configurations exhibit negative source-macro changes ($-56.12$ to $-5.04$ pp; \cref{tab:c02_sourcewise_summary}). UA-L/14 drops from 96.10\% to 39.98\%, whereas LIDA-Full exhibits the smallest decline but achieves only 7.60\% on U-L3, illustrating why relative changes must be interpreted alongside absolute accuracy. The source-wise results (\cref{tab:c02_L2_UL3_classifier,tab:c02_L2_UL3_reference}) reveal substantial variation: 12 configurations achieve at most 5\% accuracy on U3-07, whereas DNA-Det and Model Synthesis reach 96.20\% and 98.00\%, respectively, on U3-09.

\noindent\textbf{Paradigm recovery under instance novelty (L1@U-L3).}~On the same U-L3 queries, paradigm-level attribution is less affected. All six classifiers exhibit smaller declines at L1 than at L2 ($-12.14$ to $-1.10$ pp), while eight of nine reference-based configurations achieve positive L1 changes. For U3-01, L2 accuracy declines under all configurations, yet 14 attain 100\% L1 accuracy. This preservation is not uniform: L1 accuracy on U3-17 ranges from 1\% to 100\% (\cref{tab:c02_L1_UL3_classifier,tab:c02_L1_UL3_reference}). Positive changes reflect performance relative to the matched Known baseline and do not, by themselves, establish improved generalization.

\clearpage
\begin{table*}[t]
\centering
\caption{L2 ancestor recovery on U-L3 queries for classifier-based methods. Each row represents a held-out instance and reports $K$, $U$, and $\Delta$ (\%/\%/pp), where $K$ is matched within the same L2 family and $\Delta=U-K$. Source identifiers follow \cref{tab:supp_source_inventory}.}
\label{tab:c02_L2_UL3_classifier}
\tiny
\renewcommand{\arraystretch}{1.25}
\resizebox{\textwidth}{!}{%
\begin{tabular}{llrrrrrrrrrrrrrrrrrr}
\toprule
Source & Family & \multicolumn{3}{c}{DNA-Det} & \multicolumn{3}{c}{RepMix} & \multicolumn{3}{c}{DE-FAKE} & \multicolumn{3}{c}{POSE} & \multicolumn{3}{c}{UA-B/16} & \multicolumn{3}{c}{UA-L/14} \\
\cmidrule(lr){3-5} \cmidrule(lr){6-8} \cmidrule(lr){9-11} \cmidrule(lr){12-14} \cmidrule(lr){15-17} \cmidrule(lr){18-20}
 & & K & U & $\Delta$ & K & U & $\Delta$ & K & U & $\Delta$ & K & U & $\Delta$ & K & U & $\Delta$ & K & U & $\Delta$ \\
\midrule
U3-01 & CramerGAN & 95.40 & 0.80 & -94.60 & 89.28 & 5.20 & -84.08 & 76.80 & 2.80 & -74.00 & 93.70 & 29.20 & -64.50 & 95.68 & 50.40 & -45.28 & 96.61 & 21.20 & -75.41 \\
U3-02 & StyleGAN & 0.00 & 0.00 & +0.00 & 88.76 & 92.20 & +3.44 & 63.19 & 50.40 & -12.79 & 79.52 & 99.80 & +20.28 & 66.67 & 75.20 & +8.53 & 98.16 & 98.80 & +0.64 \\
U3-03 & MMDGAN & 88.72 & 1.40 & -87.32 & 92.47 & 50.40 & -42.07 & 65.08 & 1.80 & -63.28 & 94.60 & 22.20 & -72.40 & 64.72 & 61.00 & -3.72 & 96.40 & 68.00 & -28.40 \\
U3-04 & ProGAN & 93.66 & 99.80 & +6.14 & 97.82 & 95.20 & -2.62 & 85.08 & 60.80 & -24.28 & 95.09 & 99.00 & +3.91 & 94.51 & 95.20 & +0.69 & 99.61 & 98.40 & -1.21 \\
U3-05 & Taming Transformers & 100.00 & 98.20 & -1.80 & 100.00 & 98.00 & -2.00 & 99.30 & 18.60 & -80.70 & 96.50 & 3.40 & -93.10 & 100.00 & 12.60 & -87.40 & 100.00 & 68.20 & -31.80 \\
U3-06 & SNGAN & 94.73 & 100.00 & +5.27 & 96.56 & 88.60 & -7.96 & 90.86 & 44.20 & -46.66 & 98.30 & 58.40 & -39.90 & 93.27 & 100.00 & +6.73 & 99.67 & 99.60 & -0.08 \\
\bottomrule
\end{tabular}%
}
\end{table*}

\begin{table*}[!p]
\centering
\caption{L2 ancestor recovery on U-L3 queries for reference-based methods. Each row represents a held-out instance and reports $K$, $U$, and $\Delta$ (\%/\%/pp), where $K$ is matched within the same L2 family and $\Delta=U-K$. Source identifiers follow \cref{tab:supp_source_inventory}.}
\label{tab:c02_L2_UL3_reference}
\renewcommand{\arraystretch}{1.25}
\resizebox{\textwidth}{!}{%
\begin{tabular}{llrrrrrrrrrrrrrrrrrrrrrrrrrrr}
\toprule
Source & Family & \multicolumn{3}{c}{CLIP-B/16} & \multicolumn{3}{c}{CLIP-L/14} & \multicolumn{3}{c}{Model Synthesis} & \multicolumn{3}{c}{LIDA-Full} & \multicolumn{3}{c}{OmniDFA-Part1} & \multicolumn{3}{c}{OmniDFA-Part2} & \multicolumn{3}{c}{OmniDFA-Part3} & \multicolumn{3}{c}{OmniDFA-ZeroShot} & \multicolumn{3}{c}{FSD-Attr} \\
\cmidrule(lr){3-5} \cmidrule(lr){6-8} \cmidrule(lr){9-11} \cmidrule(lr){12-14} \cmidrule(lr){15-17} \cmidrule(lr){18-20} \cmidrule(lr){21-23} \cmidrule(lr){24-26} \cmidrule(lr){27-29}
 & & K & U & $\Delta$ & K & U & $\Delta$ & K & U & $\Delta$ & K & U & $\Delta$ & K & U & $\Delta$ & K & U & $\Delta$ & K & U & $\Delta$ & K & U & $\Delta$ & K & U & $\Delta$ \\
\midrule
U3-01 & CramerGAN & 90.75 & 8.00 & -82.75 & 89.25 & 36.00 & -53.25 & 82.33 & 26.00 & -56.33 & 20.08 & 11.00 & -9.08 & 51.83 & 0.00 & -51.83 & 14.17 & 0.00 & -14.17 & 48.58 & 0.00 & -48.58 & 47.42 & 0.00 & -47.42 & 7.58 & 0.00 & -7.58 \\
U3-02 & StyleGAN & 0.00 & 0.00 & +0.00 & 0.91 & 0.00 & -0.91 & 0.21 & 0.00 & -0.21 & 0.00 & 0.00 & +0.00 & 3.53 & 1.00 & -2.53 & 0.00 & 0.00 & +0.00 & 0.00 & 0.00 & +0.00 & 0.07 & 0.00 & -0.07 & 0.00 & 0.00 & +0.00 \\
U3-03 & MMDGAN & 20.17 & 4.00 & -16.17 & 52.42 & 2.00 & -50.42 & 52.00 & 44.00 & -8.00 & 10.33 & 25.00 & +14.67 & 14.25 & 25.00 & +10.75 & 2.25 & 8.00 & +5.75 & 2.83 & 7.00 & +4.17 & 3.00 & 4.00 & +1.00 & 11.67 & 20.00 & +8.33 \\
U3-04 & ProGAN & 66.62 & 4.00 & -62.62 & 81.50 & 75.00 & -6.50 & 0.50 & 0.00 & -0.50 & 0.00 & 0.00 & +0.00 & 0.12 & 0.00 & -0.12 & 0.75 & 0.00 & -0.75 & 0.94 & 0.00 & -0.94 & 0.06 & 0.00 & -0.06 & 0.00 & 0.00 & +0.00 \\
U3-05 & Taming Transformers & 100.00 & 15.00 & -85.00 & 100.00 & 52.00 & -48.00 & 100.00 & 11.00 & -89.00 & 21.00 & 15.00 & -6.00 & 99.00 & 84.00 & -15.00 & 99.00 & 96.00 & -3.00 & 98.00 & 91.00 & -7.00 & 99.00 & 99.00 & +0.00 & 62.00 & 53.00 & -9.00 \\
\bottomrule
\end{tabular}%
}
\end{table*}

\begin{table*}[t]
\centering
\caption{L1 ancestor recovery on U-L3 queries for classifier-based methods. Each row represents a held-out instance and reports $K$, $U$, and $\Delta$ (\%/\%/pp), where $K$ is matched within the same L2 family and $\Delta=U-K$. Source identifiers follow \cref{tab:supp_source_inventory}.}
\label{tab:c02_L1_UL3_classifier}
\tiny
\renewcommand{\arraystretch}{1.25}
\resizebox{\textwidth}{!}{%
\begin{tabular}{llrrrrrrrrrrrrrrrrrr}
\toprule
Source & Family & \multicolumn{3}{c}{DNA-Det} & \multicolumn{3}{c}{RepMix} & \multicolumn{3}{c}{DE-FAKE} & \multicolumn{3}{c}{POSE} & \multicolumn{3}{c}{UA-B/16} & \multicolumn{3}{c}{UA-L/14} \\
\cmidrule(lr){3-5} \cmidrule(lr){6-8} \cmidrule(lr){9-11} \cmidrule(lr){12-14} \cmidrule(lr){15-17} \cmidrule(lr){18-20}
 & & K & U & $\Delta$ & K & U & $\Delta$ & K & U & $\Delta$ & K & U & $\Delta$ & K & U & $\Delta$ & K & U & $\Delta$ \\
\midrule
U3-01 & CramerGAN & 100.00 & 100.00 & +0.00 & 99.98 & 100.00 & +0.02 & 99.93 & 100.00 & +0.07 & 99.67 & 100.00 & +0.33 & 99.33 & 100.00 & +0.67 & 99.98 & 100.00 & +0.02 \\
U3-02 & StyleGAN & 98.74 & 100.00 & +1.26 & 95.79 & 100.00 & +4.21 & 96.70 & 100.00 & +3.30 & 89.12 & 100.00 & +10.88 & 92.91 & 99.80 & +6.89 & 99.77 & 100.00 & +0.23 \\
U3-03 & MMDGAN & 100.00 & 100.00 & +0.00 & 99.98 & 100.00 & +0.02 & 99.97 & 100.00 & +0.03 & 99.83 & 100.00 & +0.17 & 99.34 & 98.80 & -0.54 & 99.99 & 100.00 & +0.01 \\
U3-04 & ProGAN & 99.69 & 100.00 & +0.31 & 98.21 & 95.00 & -3.21 & 98.34 & 99.80 & +1.46 & 86.01 & 100.00 & +13.99 & 80.23 & 80.20 & -0.03 & 99.97 & 100.00 & +0.03 \\
U3-05 & Taming Transformers & 100.00 & 100.00 & +0.00 & 100.00 & 97.00 & -3.00 & 98.00 & 10.60 & -87.40 & 83.40 & 13.20 & -70.20 & 99.60 & 93.60 & -6.00 & 99.90 & 98.80 & -1.10 \\
U3-06 & SNGAN & 99.97 & 100.00 & +0.03 & 99.53 & 100.00 & +0.47 & 99.94 & 100.00 & +0.06 & 99.76 & 100.00 & +0.24 & 98.61 & 100.00 & +1.39 & 100.00 & 100.00 & +0.00 \\
\bottomrule
\end{tabular}%
}
\end{table*}

\begin{table*}[t]
\centering
\caption{L1 ancestor recovery on U-L3 queries for reference-based methods. Each row represents a held-out instance and reports $K$, $U$, and $\Delta$ (\%/\%/pp), where $K$ is matched within the same L2 family and $\Delta=U-K$. Source identifiers follow \cref{tab:supp_source_inventory}.}
\label{tab:c02_L1_UL3_reference}
\renewcommand{\arraystretch}{1.25}
\resizebox{\textwidth}{!}{%
\begin{tabular}{llrrrrrrrrrrrrrrrrrrrrrrrrrrr}
\toprule
Source & Family & \multicolumn{3}{c}{CLIP-B/16} & \multicolumn{3}{c}{CLIP-L/14} & \multicolumn{3}{c}{Model Synthesis} & \multicolumn{3}{c}{LIDA-Full} & \multicolumn{3}{c}{OmniDFA-Part1} & \multicolumn{3}{c}{OmniDFA-Part2} & \multicolumn{3}{c}{OmniDFA-Part3} & \multicolumn{3}{c}{OmniDFA-ZeroShot} & \multicolumn{3}{c}{FSD-Attr} \\
\cmidrule(lr){3-5} \cmidrule(lr){6-8} \cmidrule(lr){9-11} \cmidrule(lr){12-14} \cmidrule(lr){15-17} \cmidrule(lr){18-20} \cmidrule(lr){21-23} \cmidrule(lr){24-26} \cmidrule(lr){27-29}
 & & K & U & $\Delta$ & K & U & $\Delta$ & K & U & $\Delta$ & K & U & $\Delta$ & K & U & $\Delta$ & K & U & $\Delta$ & K & U & $\Delta$ & K & U & $\Delta$ & K & U & $\Delta$ \\
\midrule
U3-01 & CramerGAN & 100.00 & 100.00 & +0.00 & 100.00 & 100.00 & +0.00 & 14.33 & 67.00 & +52.67 & 98.67 & 100.00 & +1.33 & 99.00 & 100.00 & +1.00 & 96.33 & 100.00 & +3.67 & 99.83 & 100.00 & +0.17 & 98.08 & 100.00 & +1.92 & 100.00 & 100.00 & +0.00 \\
U3-02 & StyleGAN & 72.16 & 100.00 & +27.84 & 74.12 & 100.00 & +25.88 & 14.37 & 27.00 & +12.63 & 83.12 & 100.00 & +16.88 & 71.40 & 100.00 & +28.60 & 81.40 & 100.00 & +18.60 & 99.58 & 100.00 & +0.42 & 64.60 & 95.00 & +30.40 & 72.72 & 100.00 & +27.28 \\
U3-03 & MMDGAN & 100.00 & 100.00 & +0.00 & 100.00 & 100.00 & +0.00 & 21.33 & 21.00 & -0.33 & 99.58 & 100.00 & +0.42 & 98.83 & 100.00 & +1.17 & 96.33 & 100.00 & +3.67 & 99.83 & 100.00 & +0.17 & 96.42 & 100.00 & +3.58 & 100.00 & 100.00 & +0.00 \\
U3-04 & ProGAN & 93.75 & 100.00 & +6.25 & 92.00 & 100.00 & +8.00 & 2.94 & 12.00 & +9.06 & 87.62 & 99.00 & +11.38 & 93.56 & 100.00 & +6.44 & 98.31 & 100.00 & +1.69 & 99.94 & 100.00 & +0.06 & 93.62 & 100.00 & +6.38 & 93.75 & 100.00 & +6.25 \\
U3-05 & Taming Transformers & 95.00 & 80.00 & -15.00 & 93.00 & 74.00 & -19.00 & 100.00 & 83.00 & -17.00 & 0.00 & 0.00 & +0.00 & 5.00 & 38.00 & +33.00 & 0.00 & 1.00 & +1.00 & 95.00 & 86.00 & -9.00 & 0.00 & 0.00 & +0.00 & 100.00 & 95.00 & -5.00 \\
\bottomrule
\end{tabular}%
}
\end{table*}

\begin{table*}[t]
\centering
\caption{L1 ancestor recovery on U-L2 queries for classifier-based methods. Each row represents a held-out instance and reports $K$, $U$, and $\Delta$ (\%/\%/pp), where $K$ is matched within the same L1 paradigm and $\Delta=U-K$. Source identifiers follow \cref{tab:supp_source_inventory}.}
\tiny
\label{tab:c02_L1_UL2_classifier}
\renewcommand{\arraystretch}{1.25}
\resizebox{\textwidth}{!}{%
\begin{tabular}{llrrrrrrrrrrrrrrrrrr}
\toprule
Source & Family & \multicolumn{3}{c}{DNA-Det} & \multicolumn{3}{c}{RepMix} & \multicolumn{3}{c}{DE-FAKE} & \multicolumn{3}{c}{POSE} & \multicolumn{3}{c}{UA-B/16} & \multicolumn{3}{c}{UA-L/14} \\
\cmidrule(lr){3-5} \cmidrule(lr){6-8} \cmidrule(lr){9-11} \cmidrule(lr){12-14} \cmidrule(lr){15-17} \cmidrule(lr){18-20}
 & & K & U & $\Delta$ & K & U & $\Delta$ & K & U & $\Delta$ & K & U & $\Delta$ & K & U & $\Delta$ & K & U & $\Delta$ \\
\midrule
U2-01 & DDPM & 95.66 & 2.20 & -93.46 & 89.13 & 6.00 & -83.13 & 88.59 & 23.00 & -65.59 & 87.70 & 34.00 & -53.70 & 71.80 & 0.20 & -71.60 & 93.36 & 13.20 & -80.16 \\
U2-02 & DDPM & 95.66 & 0.00 & -95.66 & 89.13 & 12.20 & -76.93 & 88.59 & 44.00 & -44.59 & 87.70 & 30.80 & -56.90 & 71.80 & 0.40 & -71.40 & 93.36 & 24.80 & -68.56 \\
U2-03 & StarGAN & 99.22 & 81.00 & -18.22 & 96.63 & 32.20 & -64.43 & 97.44 & 70.40 & -27.04 & 91.82 & 81.60 & -10.22 & 92.38 & 99.80 & +7.42 & 99.84 & 98.00 & -1.84 \\
U2-04 & LDM & 95.66 & 0.00 & -95.66 & 89.13 & 8.40 & -80.73 & 88.59 & 0.80 & -87.79 & 87.70 & 8.80 & -78.90 & 71.80 & 13.00 & -58.80 & 93.36 & 52.80 & -40.56 \\
U2-05 & LDM & 95.66 & 0.00 & -95.66 & 89.13 & 61.60 & -27.53 & 88.59 & 41.80 & -46.79 & 87.70 & 65.60 & -22.10 & 71.80 & 23.40 & -48.40 & 93.36 & 75.80 & -17.56 \\
U2-06 & InfoMax-GAN & 99.22 & 100.00 & +0.78 & 96.63 & 100.00 & +3.37 & 97.44 & 100.00 & +2.56 & 91.82 & 99.80 & +7.98 & 92.38 & 91.00 & -1.38 & 99.84 & 100.00 & +0.16 \\
\bottomrule
\end{tabular}%
}
\end{table*}

\begin{table*}[t]
\centering
\caption{L1 ancestor recovery on U-L2 queries for reference-based methods. Each row represents a held-out instance and reports $K$, $U$, and $\Delta$ (\%/\%/pp), where $K$ is matched within the same L1 paradigm and $\Delta=U-K$. Source identifiers follow \cref{tab:supp_source_inventory}.}
\label{tab:c02_L1_UL2_reference}
\renewcommand{\arraystretch}{1.25}
\resizebox{\textwidth}{!}{%
\begin{tabular}{llrrrrrrrrrrrrrrrrrrrrrrrrrrr}
\toprule
Source & Family & \multicolumn{3}{c}{CLIP-B/16} & \multicolumn{3}{c}{CLIP-L/14} & \multicolumn{3}{c}{Model Synthesis} & \multicolumn{3}{c}{LIDA-Full} & \multicolumn{3}{c}{OmniDFA-Part1} & \multicolumn{3}{c}{OmniDFA-Part2} & \multicolumn{3}{c}{OmniDFA-Part3} & \multicolumn{3}{c}{OmniDFA-ZeroShot} & \multicolumn{3}{c}{FSD-Attr} \\
\cmidrule(lr){3-5} \cmidrule(lr){6-8} \cmidrule(lr){9-11} \cmidrule(lr){12-14} \cmidrule(lr){15-17} \cmidrule(lr){18-20} \cmidrule(lr){21-23} \cmidrule(lr){24-26} \cmidrule(lr){27-29}
 & & K & U & $\Delta$ & K & U & $\Delta$ & K & U & $\Delta$ & K & U & $\Delta$ & K & U & $\Delta$ & K & U & $\Delta$ & K & U & $\Delta$ & K & U & $\Delta$ & K & U & $\Delta$ \\
\midrule
U2-01 & DDPM & 77.15 & 0.00 & -77.15 & 94.85 & 1.00 & -93.85 & 95.68 & 79.00 & -16.68 & 89.49 & 1.00 & -88.49 & 76.34 & 0.00 & -76.34 & 42.51 & 0.00 & -42.51 & 74.44 & 0.00 & -74.44 & 51.39 & 0.00 & -51.39 & 91.44 & 0.00 & -91.44 \\
U2-02 & DDPM & 77.15 & 0.00 & -77.15 & 94.85 & 0.00 & -94.85 & 95.68 & 98.00 & +2.32 & 89.49 & 0.00 & -89.49 & 76.34 & 0.00 & -76.34 & 42.51 & 0.00 & -42.51 & 74.44 & 0.00 & -74.44 & 51.39 & 0.00 & -51.39 & 91.44 & 0.00 & -91.44 \\
U2-03 & StarGAN & 85.02 & 100.00 & +14.98 & 85.60 & 100.00 & +14.40 & 11.81 & 0.00 & -11.81 & 90.11 & 100.00 & +9.89 & 84.70 & 100.00 & +15.30 & 89.89 & 100.00 & +10.11 & 99.73 & 100.00 & +0.27 & 80.03 & 100.00 & +19.97 & 84.62 & 7.00 & -77.62 \\
U2-04 & LDM & 77.15 & 80.00 & +2.85 & 94.85 & 81.00 & -13.85 & 95.68 & 4.00 & -91.68 & 89.49 & 0.00 & -89.49 & 76.34 & 0.00 & -76.34 & 42.51 & 0.00 & -42.51 & 74.44 & 0.00 & -74.44 & 51.39 & 0.00 & -51.39 & 91.44 & 0.00 & -91.44 \\
U2-05 & LDM & 77.15 & 97.00 & +19.85 & 94.85 & 100.00 & +5.15 & 95.68 & 95.00 & -0.68 & 89.49 & 0.00 & -89.49 & 76.34 & 0.00 & -76.34 & 42.51 & 0.00 & -42.51 & 74.44 & 0.00 & -74.44 & 51.39 & 0.00 & -51.39 & 91.44 & 0.00 & -91.44 \\
\bottomrule
\end{tabular}%
}
\end{table*}

\clearpage

\begin{table*}[t]
\centering
\caption{Maximum correct classification rate (CCR, \%) on the empirical test OSCR curve at or below each false-positive-rate (FPR) limit. Best results within each attribution track and evaluation setting are highlighted.}
\label{tab:supp_oscr_operating_regions}
\resizebox{\textwidth}{!}{%
\begin{tabular}{lrrrr|rrrr|rrrr}
\toprule
& \multicolumn{4}{c|}{L2: Known vs. U-L2} 
& \multicolumn{4}{c|}{L3: Known vs. U-L3} 
& \multicolumn{4}{c}{L3: Known vs. U-L2} \\
\cmidrule(lr){2-5}\cmidrule(lr){6-9}\cmidrule(l){10-13}
Method 
& FPR$\leq$1\% & FPR$\leq$5\% & FPR$\leq$10\% & FPR$\leq$20\%
& FPR$\leq$1\% & FPR$\leq$5\% & FPR$\leq$10\% & FPR$\leq$20\%
& FPR$\leq$1\% & FPR$\leq$5\% & FPR$\leq$10\% & FPR$\leq$20\% \\
\midrule
\multicolumn{13}{l}{\textit{Classifier-based}} \\
DNA-Det
& 0.00 & 0.00 & 0.00 & 7.50 & 12.45 & 26.13 & 33.03 & 39.31 & 0.00 & 0.00 & 0.00 & 4.71 \\
RepMix
& \textbf{10.75} & \textbf{26.01} & \textbf{40.15} & \textbf{59.59} & 3.43 & 20.10 & 37.27 & 58.39 & \textbf{9.78} & \textbf{24.00} & \textbf{36.70} & \textbf{54.98} \\
DE-FAKE
& 0.00 & 2.74 & 4.27 & 9.51 & 5.20 & 13.63 & 22.13 & 38.08 & 4.43 & 7.82 & 10.83 & 18.09 \\
POSE
& 8.24 & 15.59 & 24.70 & 39.85 & \textbf{39.41} & \textbf{51.09} & 55.89 & 60.97 & 8.72 & 21.04 & 29.28 & 42.24 \\
UA-B/16
& 0.01 & 0.04 & 0.11 & 0.46 & 6.37 & 18.58 & 32.03 & 49.82 & 0.00 & 0.00 & 0.00 & 0.00 \\
\bottomrule
\end{tabular}}
\vspace{-4mm}
\end{table*}

\noindent\textbf{Paradigm recovery under family novelty (L1@U-L2).}~All 15 configurations exhibit negative L1 changes ($-38.31$ to $-6.72$ pp), with UA-L/14 achieving the highest U-L2 accuracy (73.28\%). L1 accuracy is lower on U-L2 than on U-L3 for every configuration, by 12.22--47.23 pp, although the two cohorts contain different sources. The family-level patterns also differ: averaging the held-out instances within each family, DDPM (U2-01/02) and LDM (U2-04/05/09) exhibit negative changes under all configurations, whereas InfoMax-GAN (U2-06/07) exhibits positive changes under 13 (\cref{tab:c02_L1_UL2_classifier,tab:c02_L1_UL2_reference}).

\subsubsection{Open-Set Performance across Operating Regions}
\label{sec:openset_oscr}

\begin{figure}
    \centering
    \begin{minipage}[t]{0.49\columnwidth}
        \centering
        \includegraphics[width=\columnwidth]{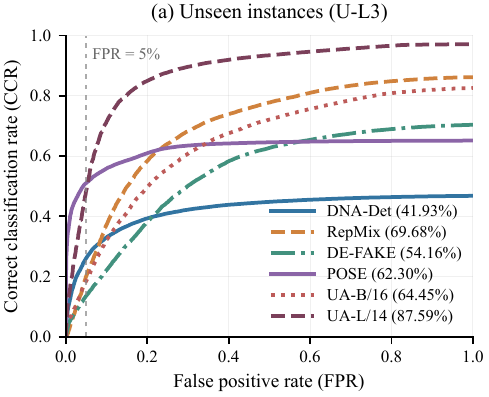}
    \end{minipage}
    \hfill
    \begin{minipage}[t]{0.49\columnwidth}
        \centering
        \includegraphics[width=\columnwidth]{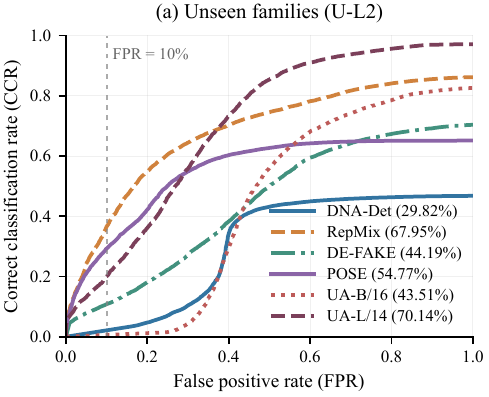}
    \end{minipage}

    \begin{minipage}[t]{0.49\columnwidth}
        \centering
        \includegraphics[width=\columnwidth]{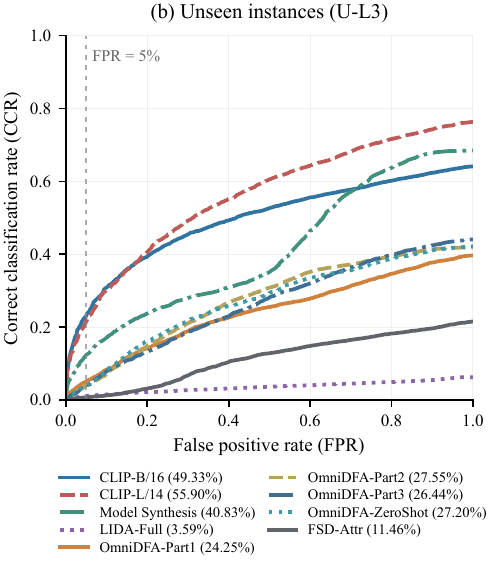}
    \end{minipage}
    \hfill
    \begin{minipage}[t]{0.49\columnwidth}
        \centering
        \includegraphics[width=\columnwidth]{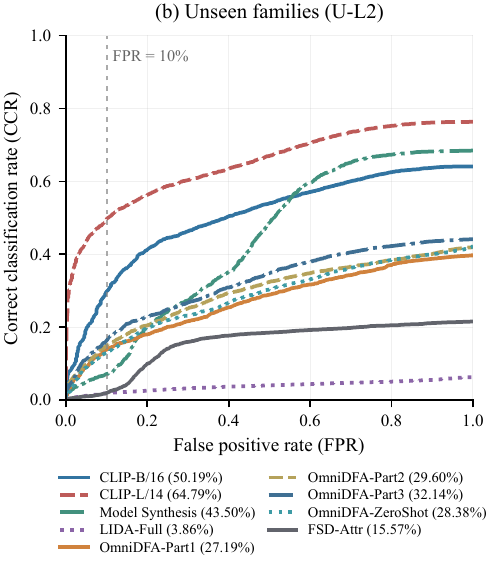}
    \end{minipage}
    \caption{L3 OSCR curves for Known versus U-L3 (left column) and U-L2 (right column) using (a) classifier-based and (b) reference-based methods. Parentheses report AU-OSCR (\%), as in \cref{tab:classifier_main,tab:reference_main}. Dashed lines mark FPR limits of 5\% and 10\%.}
    \label{fig:l3_oscr_curves}
\end{figure}
\begin{figure}
    \centering
    \begin{minipage}[t]{0.49\columnwidth}
    \vspace{0pt}
        \centering
        \includegraphics[width=\columnwidth]{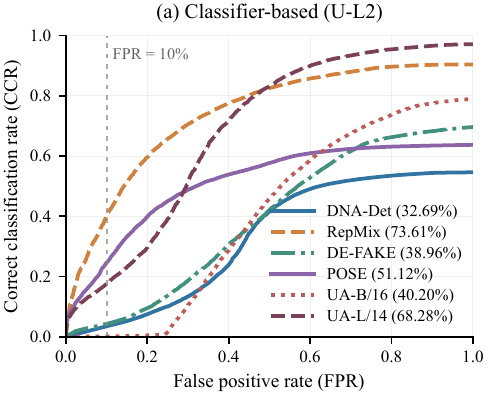}
    \end{minipage}
    \hfill
    \begin{minipage}[t]{0.49\columnwidth}
    \vspace{0pt}
        \centering
        \includegraphics[width=\columnwidth]{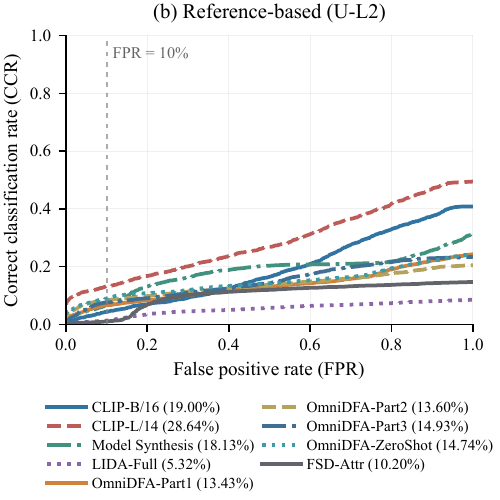}
    \end{minipage}
    \caption{L2 OSCR curves for Known versus U-L2 using (a) classifier-based and (b) reference-based methods. Parentheses report AU-OSCR (\%), as in \cref{tab:classifier_main,tab:reference_main}. Dashed lines mark the 10\% FPR limit.}
    \label{fig:l2_oscr_curves}
    \vspace{-4mm}
\end{figure}

To complement AUROC and AU-OSCR, we examine the correct classification rate (CCR) at false-positive-rate (FPR) limits of 1\%, 5\%, 10\%, and 20\%. We evaluate Known against U-L2 at L2, and separately against U-L3 and U-L2 at L3. \Cref{tab:supp_oscr_operating_regions} reports the maximum CCR attained on each empirical OSCR curve at or below the specified FPR limit, without splitting tied scores (\cref{fig:l2_oscr_curves,fig:l3_oscr_curves}). These test-curve operating points are descriptive rather than validation-calibrated thresholds.

At L2, RepMix and CLIP-L/14 lead their respective tracks at all four FPR limits. At FPR $\leq 10\%$, RepMix achieves 40.15\% CCR versus 17.83\% for UA-L/14, despite the latter's higher unconstrained Known accuracy. FSD-Attr also illustrates the distinction between rejection and attribution: its AUROC exceeds that of CLIP-L/14 (75.68\% versus 46.81\%), but its AU-OSCR is lower (10.20\% versus 28.64\%), as is its CCR at the same FPR limit (1.01\% versus 13.18\%).

At L3, method rankings depend on both the operating region and novelty regime. Against U-L3, POSE leads the classifiers at FPR limits of 1\% and 5\% (39.41\% and 51.09\% CCR), whereas UA-L/14 leads at 10\% and 20\% (71.50\% and 84.97\%). A similar reversal occurs among reference-based methods: CLIP-B/16 leads at the first three limits, but CLIP-L/14 leads at 20\% and achieves higher AU-OSCR (55.90\% versus 49.33\%).

Against U-L2 at L3, RepMix and CLIP-L/14 lead their respective tracks at all four FPR limits. At FPR $\leq 10\%$, RepMix achieves 36.70\% CCR versus 20.09\% for UA-L/14, despite its lower AU-OSCR (67.95\% versus 70.14\%). CLIP-L/14 reaches 49.79\% CCR, whereas UA-B/16 yields zero CCR throughout the four evaluated constraints.

Thus, score separation, integrated open-set performance, and attribution performance under specific rejection constraints need not rank methods consistently.

\begin{figure}[t]
    \centering
    \includegraphics[width=\linewidth]{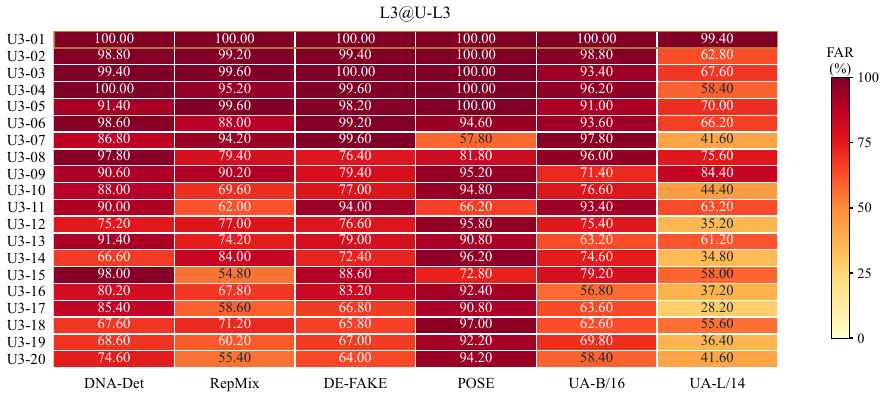}
    \includegraphics[width=\linewidth]{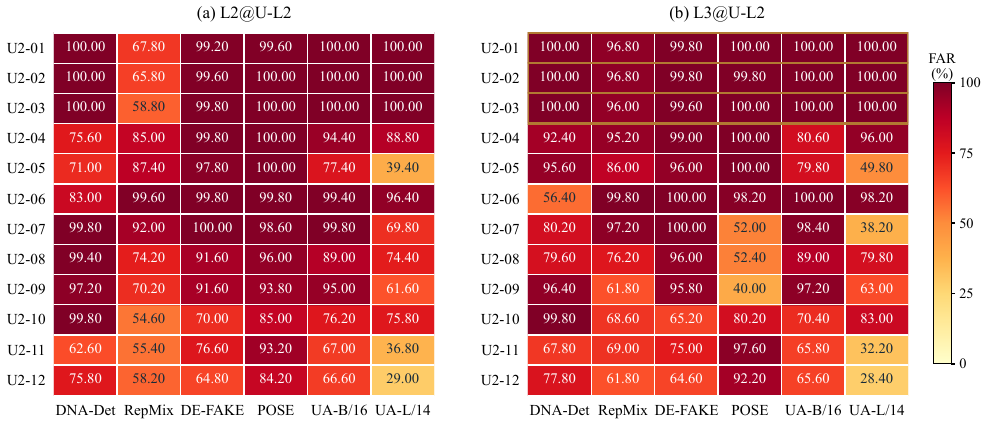}
    \caption{\textbf{Source-wise false acceptance rates (FARs) of classifier-based methods.} Thresholds target 95\% Known-validation acceptance. Source IDs follow \cref{tab:supp_source_inventory}.}
    \label{fig:c02_classifier_source_far}
    \vspace{-4mm}
\end{figure}

\begin{figure}[t]
    \centering
    \includegraphics[width=\linewidth]{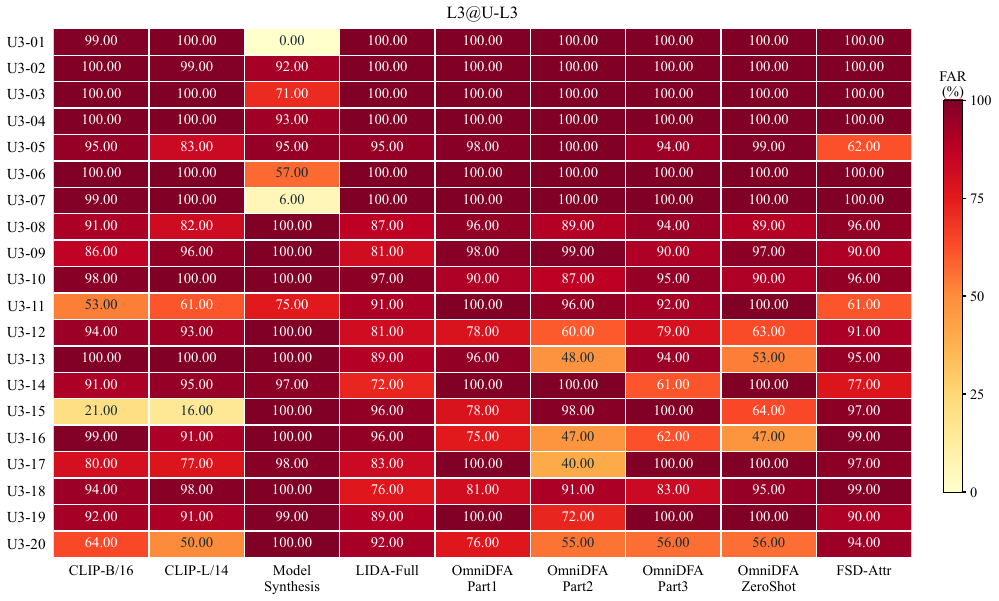}
    \includegraphics[width=\linewidth]{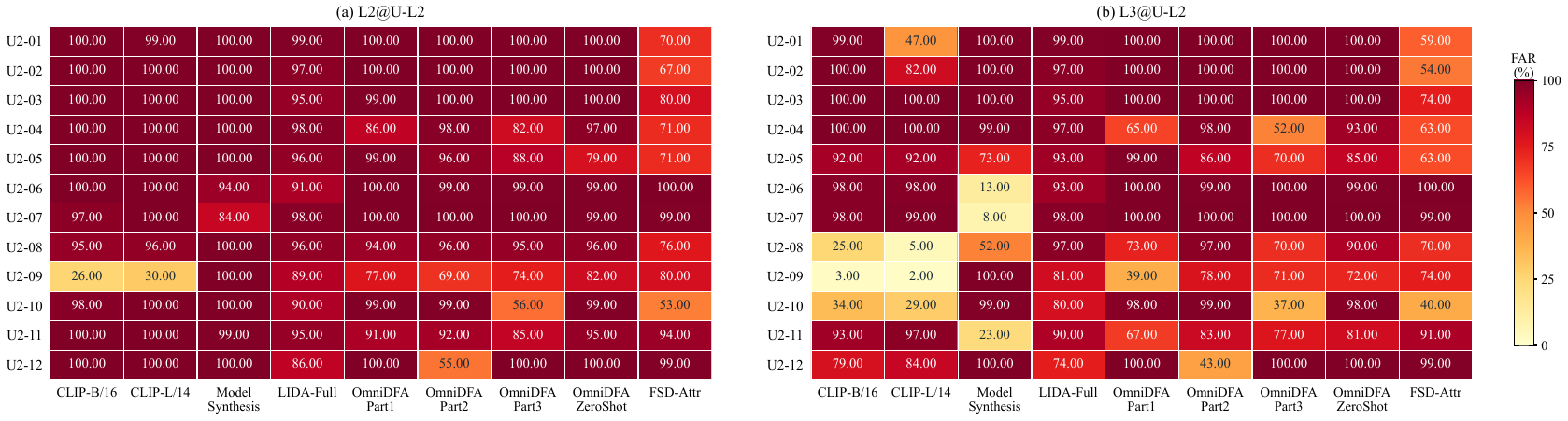}
    \caption{\textbf{Source-wise false acceptance rates (FARs) of reference-based methods.} Thresholds target 95\% Known-validation acceptance. Source IDs follow \cref{tab:supp_source_inventory}.}
    \label{fig:c02_reference_source_far}
    \vspace{-4mm}
\end{figure}

\begin{figure*}[t]
    \centering
    \includegraphics[width=\textwidth]{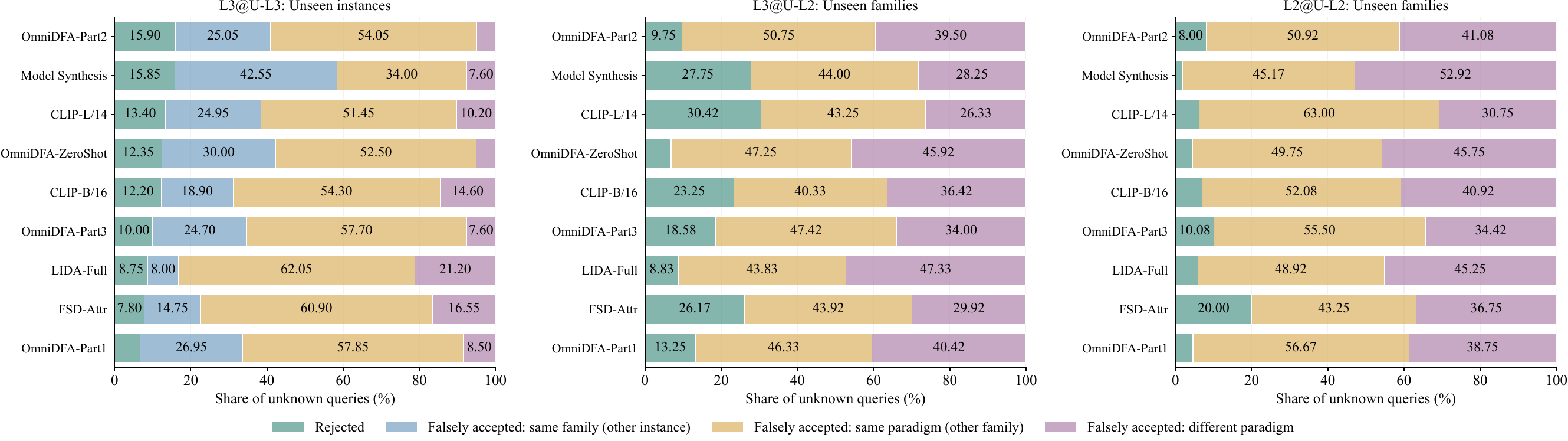}
    \caption{\textbf{Hierarchical rejection and false-acceptance outcomes for reference-based methods.}}
    \label{fig:supp_reference_hfa}
    \vspace{-4mm}
\end{figure*}

\subsubsection{Source-wise False Acceptance}
\label{sec:sourcewise_false_acceptance}

We next examine source-wise false acceptance rates (FARs) at a fixed operating point. For each method and level, a threshold is calibrated to target 95\% acceptance of Known \textbf{validation} queries. An unknown test query is falsely accepted if its predicted source is enrolled at the evaluated level and its confidence meets the threshold. At L3, the same threshold is applied to U-L3 and U-L2. Cross-track comparisons are descriptive, given the different fixed query sets.

As shown in \cref{fig:c02_classifier_source_far,fig:c02_reference_source_far}, aggregate FAR exceeds 50\% in all 45 method--scenario combinations. Across the three scenarios, source-wise FARs averaged separately over the methods in each track exhibit positive rank correlations (Spearman's $\rho=0.60$--$0.71$), suggesting partially shared rejection difficulties. Nevertheless, no source has FAR $\geq 95\%$ under all 15 configurations in any scenario. On U3-01, for instance, 14 configurations yield FARs of at least 99\%, whereas Model Synthesis achieves 0\%.

The relative performance of methods and tracks also varies across sources. At L3 on U2-09, FARs range from 40.0\% to 97.2\% among classifiers and from 2.0\% to 100\% among reference-based methods. Reference-based methods yield a lower mean FAR than classifiers on U2-09 (57.78\% versus 75.70\%), but a higher mean FAR on U2-12 (86.56\% versus 65.07\%).

Under the shared L3 thresholds, FAR is lower on U-L2 than on U-L3 for seven reference-based configurations (including a negligible difference for LIDA-Full), but higher for OmniDFA-Part2 and OmniDFA-ZeroShot. Classifier-based configurations likewise exhibit mixed trends. Greater source novelty is therefore not consistently associated with easier rejection across the evaluated cohorts.

\begin{figure}[t]
    \centering
    \includegraphics[width=0.8\linewidth]{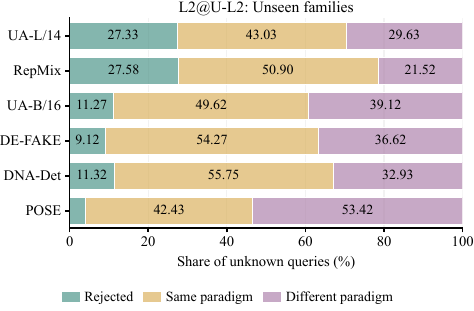}
    \caption{\textbf{L2 rejection and false-acceptance outcomes on $U_2$ for classifier-based methods.}}
    \label{fig:supp_classifier_hfa_l2}
    \vspace{-4mm}
\end{figure}

\subsubsection{Hierarchical Consequences of False Acceptance}
\label{sec:hierarchical_false_acceptance}

Complementing \cref{fig:unknown_hierarchical_false_attribution} of the main paper, we extend the analysis to reference-based L3 attribution and L2 attribution in both tracks (\cref{fig:supp_reference_hfa,fig:supp_classifier_hfa_l2}). Under the preceding thresholds, unknown queries are either rejected or falsely attributed within the correct family, to another family in the correct paradigm, or across paradigms. The categorization follows the ancestry of the accepted prediction; percentages are relative to all unknown queries.

Across both tracks, most falsely accepted U-L3 queries are assigned to sources within the correct paradigm. At L3, however, cross-paradigm false acceptance accounts for 3.71--24.44\% of U-L3 queries versus 26.33--47.33\% of U-L2 queries, increasing for all 15 configurations. This complements the ancestor recovery analysis: family-level novelty is associated with more frequent loss of paradigm information, even when attribution proceeds at L3.

Similar FARs can mask different hierarchical outcomes. On U-L3, Model Synthesis and OmniDFA-Part2 achieve nearly identical FARs (84.15\% and 84.10\%), yet assign 42.55\% and 25.05\% of all unknown queries, respectively, to other instances within the correct family.

The comparison between L2 and L3 on the same U-L2 queries further shows that lower FAR need not imply fewer cross-paradigm errors. All nine reference-based configurations yield lower FARs at L3, yet three exhibit higher cross-paradigm false-acceptance rates. For OmniDFA-Part1, FAR decreases from 95.42\% to 86.75\%, while cross-paradigm false acceptance increases from 38.75\% to 40.42\%. Classifiers exhibit contrasting trends: both rates decrease for POSE but increase for RepMix. Since thresholds and prediction rules are level-specific, these differences characterize the evaluated configurations rather than the isolated effect of hierarchy depth. Rejection reliability and hierarchical error severity should therefore be assessed jointly.

\begin{table}[t]
\centering
\caption{Full-path correctness (FPC) and its decomposition into Rej. and CAR for reference-based methods(\%).}
\label{tab:supp_c03_reference_fpc}
\resizebox{\columnwidth}{!}{%
\begin{tabular}{lccccccc}
\toprule
\multirow{2}{*}{Method} & Known & \multicolumn{3}{c}{U-L3} & \multicolumn{3}{c}{U-L2} \\
\cmidrule(lr){2-2} \cmidrule(lr){3-5} \cmidrule(l){6-8}
& FPC & Rej. & CAR & FPC & Rej. & CAR & FPC \\
\midrule
CLIP-B/16 & 26.21 & 12.20 & 4.92 & 0.60 & 6.92 & 4.82 & 0.33 \\
CLIP-L/14 & \textbf{36.04} & 13.40 & 4.85 & \textbf{0.65} & 6.25 & 2.67 & 0.17 \\
Model Synthesis & 15.25 & 15.85 & 1.58 & 0.25 & 1.92 & 4.35 & 0.08 \\
LIDA-Full & 1.30 & 8.75 & 0.57 & 0.05 & 5.25 & 11.11 & 0.58 \\
OmniDFA-Part1 & 9.96 & 6.70 & \textbf{8.96} & 0.60 & 4.17 & 28.00 & 1.17 \\
OmniDFA-Part2 & 7.63 & \textbf{15.90} & 2.20 & 0.35 & 6.33 & 28.95 & 1.83 \\
OmniDFA-Part3 & 9.57 & 10.00 & 4.00 & 0.40 & 9.00 & \textbf{38.89}
& \textbf{3.50} \\
OmniDFA-ZeroShot & 9.28 & 12.35 & 0.00 & 0.00 & 2.25 & 22.22 & 0.50 \\
FSD-Attr & 6.13 & 7.80 & 3.21 & 0.25 & \textbf{19.67} & 8.05 & 1.58 \\
\bottomrule
\end{tabular}}
\vspace{-4mm}
\end{table}

\begin{table*}[t]
\centering
\caption{Query-wise candidate correctness across levels on Known queries (\%), before rejection. For each two-level pair, Joint denotes both correct; F only and C only denote correctness exclusively at the finer or coarser level. For L3/L2/L1, Joint denotes all-three-correct and Coh.\ denotes a structurally coherent path, possibly incorrect.}
\label{tab:supp_c03_known_paired}
\resizebox{\linewidth}{!}{%
\begin{tabular}{l*{3}{rrrr}rr}
\toprule
\multirow{2}{*}{Method} & \multicolumn{4}{c}{L3/L2} & \multicolumn{4}{c}{L2/L1} & \multicolumn{4}{c}{L3/L1} & \multicolumn{2}{c}{L3/L2/L1} \\
\cmidrule(lr){2-5} \cmidrule(lr){6-9} \cmidrule(lr){10-13} \cmidrule(l){14-15} & Joint & F only & C only & Neither & Joint & F only & C only & Neither & Joint & F only & C only & Neither & Joint & Coh. \\
\midrule
\multicolumn{15}{l}{\textit{Classifier-based}} \\
DNA-Det & 31.43 & 15.36 & 23.17 & 30.04 & 53.75 & 0.86 & 44.03 & 1.37 & 46.08 & 0.71 & 51.69 & 1.51 & 30.97 & 43.73 \\
RepMix & 80.74 & 5.47 & 9.68 & 4.11 & 86.21 & 4.21 & 7.57 & 2.01 & 82.28 & 3.93 & 11.50 & 2.29 & 77.75 & 83.55 \\
DE-FAKE & 57.39 & 13.00 & 12.24 & 17.37 & 67.17 & 2.45 & 26.78 & 3.59 & 67.75 & 2.64 & 26.21 & 3.41 & 55.73 & 69.34 \\
POSE & 58.30 & 6.84 & 5.43 & 29.43 & 59.81 & 3.93 & 28.09 & 8.18 & 61.39 & 3.75 & 26.50 & 8.36 & 56.10 & 61.29 \\
UA-B/16 & 69.87 & 12.74 & 9.09 & 8.29 & 70.39 & 8.57 & 16.46 & 4.57 & 72.55 & 10.06 & 14.30 & 3.09 & 62.07 & 71.95 \\
UA-L/14 & 95.07 & 2.07 & 2.07 & 0.79 & 95.04 & 2.10 & 2.51 & 0.35 & 94.97 & 2.17 & 2.58 & 0.28 & \textbf{93.05} & \textbf{95.30} \\
\midrule
\multicolumn{15}{l}{\textit{Reference-based}} \\
CLIP-B/16 & 33.28 & 30.81 & 7.56 & 28.34 & 34.70 & 6.15 & 46.28 & 12.87 & 52.30 & 11.80 & 28.68 & 7.22 & 28.09 & 42.17 \\
CLIP-L/14 & 43.87 & 32.47 & 5.58 & 18.08 & 44.17 & 5.28 & 41.24 & 9.31 & 65.72 & 10.63 & 19.70 & 3.96 & \textbf{38.87} & \textbf{48.54} \\
Model Synthesis & 29.30 & 39.16 & 2.89 & 28.65 & 17.56 & 14.64 & 20.49 & 47.32 & 25.37 & 43.09 & 12.68 & 18.87 & 16.11 & 23.36 \\
LIDA-Full & 2.64 & 3.65 & 5.87 & 87.83 & 6.72 & 1.80 & 77.40 & 14.08 & 4.01 & 2.28 & 80.11 & 13.60 & 1.42 & 20.75 \\
OmniDFA-Part1 & 17.13 & 22.60 & 7.15 & 53.13 & 17.96 & 6.31 & 61.32 & 14.41 & 28.93 & 10.79 & 50.35 & 9.93 & 11.61 & 24.40 \\
OmniDFA-Part2 & 16.96 & 25.01 & 3.54 & 54.48 & 13.16 & 7.34 & 62.79 & 16.71 & 30.19 & 11.79 & 45.76 & 12.26 & 10.58 & 16.11 \\
OmniDFA-Part3 & 17.91 & 26.22 & 5.55 & 50.32 & 17.99 & 5.47 & 70.46 & 6.07 & 37.27 & 6.86 & 51.19 & 4.68 & 13.11 & 22.99 \\
OmniDFA-ZeroShot & 18.78 & 23.43 & 5.47 & 52.32 & 17.56 & 6.70 & 54.11 & 21.64 & 28.88 & 13.33 & 42.79 & 15.00 & 12.74 & 21.50 \\
FSD-Attr & 10.11 & 11.45 & 4.56 & 73.88 & 11.27 & 3.40 & 72.13 & 13.21 & 14.92 & 6.64 & 68.48 & 9.96 & 7.42 & 22.14 \\
\bottomrule
\end{tabular}}
\vspace{-2mm}
\end{table*}

\begin{table}[t]
\centering
\caption{Ancestor retention conditional on L3 rejection for U-L3 queries (\%). $n_{\mathrm{rej}}$ counts rejected queries out of 10,000 classifier-based or 2,000 reference-based queries. Ancestor correctness requires both correct identification and acceptance.}
\label{tab:supp_c03_u3_retention}
\resizebox{\columnwidth}{!}{%
\begin{tabular}{lrrrrr}
\toprule
Method & $n_{\mathrm{rej}}$ & Both (CAR) & L1 only & L2 only & Neither \\
\midrule
\multicolumn{6}{l}{\textit{Classifier-based}} \\
DNA-Det & 1,255 & 7.17 & 65.50 & 0.40 & 26.93 \\
RepMix & 2,099 & 10.96 & 64.60 & 0.62 & 23.82 \\
DE-FAKE & 1,569 & 3.19 & 65.71 & 0.83 & 30.27 \\
POSE & 937 & 2.13 & 54.86 & 14.30 & 28.71 \\
UA-B/16 & 1,941 & 6.96 & 55.80 & 1.60 & 35.65 \\
UA-L/14 & 4,391 & \textbf{17.79} & 60.40 & 1.14 & 20.68 \\
\midrule
\multicolumn{6}{l}{\textit{Reference-based}} \\
CLIP-B/16 & 244 & 4.92 & 33.20 & 3.69 & 58.20 \\
CLIP-L/14 & 268 & 4.85 & 51.12 & 4.85 & 39.18 \\
Model Synthesis & 317 & 1.58 & 10.41 & 6.31 & 81.70 \\
LIDA-Full & 175 & 0.57 & 24.57 & 0.00 & 74.86 \\
OmniDFA-Part1 & 134 & \textbf{8.96} & 79.10 & 0.00 & 11.94 \\
OmniDFA-Part2 & 318 & 2.20 & 38.36 & 0.00 & 59.43 \\
OmniDFA-Part3 & 200 & 4.00 & 77.00 & 2.00 & 17.00 \\
OmniDFA-ZeroShot & 247 & 0.00 & 35.22 & 0.00 & 64.78 \\
FSD-Attr & 156 & 3.21 & 62.18 & 0.00 & 34.62 \\
\bottomrule
\end{tabular}}
\vspace{-2mm}
\end{table}

\subsection{Joint Hierarchical Attribution}
\label{sec:supp_joint}

Beyond level-wise attribution, we examine whether independent decisions jointly satisfy the hierarchical attribution objective. We analyze full-path correctness and partial ancestor recovery under rejection (\cref{sec:fpc_and_ancester_retention}), followed by cross-level candidate correctness and structural coherence before rejection (\cref{sec:cross_level_pcc}). These analyses extend the results in \cref{sec:exp_joint} and reveal limitations that marginal performance measures cannot capture.

\subsubsection{Full-Path Correctness and Ancestor Retention}
\label{sec:fpc_and_ancester_retention}

Full-path correctness (FPC) requires all applicable identification, acceptance, and rejection decisions to be correct for the \emph{same query}. We complement the classifier-based results in \cref{tab:fpc} with the reference-based results in \cref{tab:supp_c03_reference_fpc}, using level-specific thresholds calibrated for 95\% acceptance on Known validation queries.

Under source novelty, rejection and ancestor recovery do not necessarily improve together. On U-L3, OmniDFA-Part2 achieves the highest rejection rate (15.90\%) among reference-based methods but recovers both known ancestors for only 2.20\% of rejected queries. Conversely, OmniDFA-Part1 achieves the highest CAR (8.96\%) but rejects only 6.70\% of queries. Consequently, no reference-based method achieves 1\% FPC. A similar discrepancy arises on U-L2: FSD-Attr rejects both unknown levels more frequently than OmniDFA-Part3 (19.67\% vs.\ 9.00\%), yet its substantially lower CAR (8.05\% vs.\ 38.89\%) results in lower FPC. Thus, the limiting component of full-path attribution depends on both the novelty condition and the attribution method, rather than rejection performance alone.

To characterize partial recovery beyond aggregate CAR, we partition successfully rejected U-L3 queries according to whether their L1 and L2 ancestors are correctly identified and accepted (\cref{tab:supp_c03_u3_retention}). Across all methods, \emph{L1 only} is more frequent than \emph{L2 only}, indicating that partial recovery more often preserves the paradigm than the family identity. However, the dominant failure pattern differs across methods. While \emph{L1 only} predominates for all classifiers, five reference-based methods fail to correctly accept either ancestor for more than half of their rejected queries. Hence, incomplete recovery is not limited to the loss of finer-grained information but may extend to the entire known ancestry. Conversely, the non-negligible \emph{L2 only} outcome for POSE (14.30\%) demonstrates that retaining a descendant does not necessarily preserve its independently predicted ancestor. 

\subsubsection{Cross-Level Path Correctness and Coherence}
\label{sec:cross_level_pcc}

Complementing the rejection-conditioned analysis, we examine independent candidate predictions on Known queries before rejection. \Cref{tab:supp_c03_known_paired} extends the analysis in \cref{fig:reference_hierarchical_outcomes} to both attribution tracks and all three level pairs, including the non-adjacent L3/L1 pair.

The asymmetric pairwise outcomes reveal that attribution difficulty does not necessarily increase with granularity. Although coarse-only outcomes are prevalent when comparing L1 with finer levels, eight of the nine reference-based methods exhibit more fine-only than coarse-only outcomes for L3/L2. Model Synthesis, for example, correctly identifies the instance but not its family for 39.16\% of Known queries. This pattern is consistent with the reference-based scoring mechanism: strong evidence for an individual instance need not translate into the highest family score when evidence is averaged over its constituent instances. Thus, source-discriminative evidence at L3 is not necessarily preserved by aggregation to L2, making family-level attribution a potential bottleneck rather than an intrinsically easier task.

Three-level results further distinguish structural coherence from attribution correctness. A coherent prediction satisfies both parent--child relationships but may correspond to an incorrect source path. For example, LIDA-Full produces coherent paths for 20.75\% of Known queries, yet only 1.42\% are entirely correct. Moreover, more than half of the predictions from every reference-based method are structurally incoherent. The coexistence of incoherent predictions and coherent-but-incorrect paths indicates that hierarchical attribution requires both cross-level compatibility and discriminative evidence at each level. Enforcing structural consistency alone may eliminate invalid paths, but cannot guarantee correct source attribution.

\begin{table}[t]
\centering
\caption{Direct versus inherited attribution on Known queries (top-1 ACC, \%). Inherited predictions are obtained by mapping finer-level candidates to their enrolled ancestors. Bold indicates the highest accuracy within each method and target level.} 
\label{tab:supp_inheritance_known}
\resizebox{\linewidth}{!}{%
\begin{tabular}{lccccc}
\toprule
& \multicolumn{2}{c}{L2: Family} & \multicolumn{3}{c}{L1: Paradigm} \\
\cmidrule(lr){2-3}\cmidrule(l){4-6}
Method & Direct & From L3 & Direct & From L3 & From L2 \\
\midrule
\multicolumn{6}{l}{\textit{Classifier-based}} \\
DNA-Det & 54.60 & \textbf{75.42} & \textbf{97.78} & 95.68 & 90.08 \\
RepMix & 90.42 & \textbf{91.94} & 93.78 & 97.41 & \textbf{97.97} \\
DE-FAKE & 69.63 & \textbf{80.46} & 93.95 & \textbf{96.08} & 95.14 \\
POSE & 63.73 & \textbf{69.53} & \textbf{87.89} & 86.39 & 80.13 \\
UA (CLIP-B/16@224) & 78.96 & \textbf{90.26} & 86.85 & \textbf{97.80} & 92.88 \\
UA (CLIP-L/14@336) & 97.14 & \textbf{99.01} & 97.55 & \textbf{99.63} & 99.41 \\
\midrule
\multicolumn{6}{l}{\textit{Reference-based}} \\
CLIP-B/16@224 (L6) & 40.84 & \textbf{78.14} & 80.98 & \textbf{95.60} & 89.10 \\
CLIP-L/14@336 (L12) & 49.45 & \textbf{88.87} & 85.41 & \textbf{98.20} & 92.42 \\
Model Synthesis & 32.19 & \textbf{83.45} & 38.05 & \textbf{94.27} & 57.97 \\
LIDA-Full & 8.52 & \textbf{22.31} & \textbf{84.12} & 81.09 & 76.33 \\
OmniDFA-Part1 & 24.27 & \textbf{61.25} & 79.28 & \textbf{95.60} & 79.19 \\
OmniDFA-Part2 & 20.50 & \textbf{63.66} & 75.95 & \textbf{94.76} & 67.23 \\
OmniDFA-Part3 & 23.46 & \textbf{65.83} & 88.46 & \textbf{95.91} & 83.53 \\
OmniDFA-ZeroShot & 24.25 & \textbf{64.14} & 71.67 & \textbf{95.64} & 72.74 \\
FSD-Attr & 14.67 & \textbf{40.34} & 83.40 & \textbf{90.86} & 83.08 \\
\bottomrule
\end{tabular}}
\vspace{-4mm}
\end{table}

\subsection{Direct versus Inherited Attribution}
\label{sec:supp_inheritance}

Coarse-level source identities can be predicted directly or inherited from finer-level candidates. We first compare direct and inherited attribution across hierarchical levels on Known queries (\cref{sec:supp_inheritance_cross_level}) and under source novelty (\cref{sec:supp_inheritance_novelty}), then examine family-dependent error migration (\cref{sec:supp_inheritance_migration}), and finally analyze how hierarchical score aggregation influences family preference (\cref{sec:supp_inheritance_aggregation}).

\subsubsection{Cross-Level Inheritance}
\label{sec:supp_inheritance_cross_level}

Extending the main-paper comparison in \cref{tab:direct_vs_lifted}, we evaluate all three inheritance paths on matched Known queries without rejection thresholds (\cref{tab:supp_inheritance_known}). L3-to-L2 inheritance improves accuracy for all 15 configurations. At L1, L3-to-L1 inheritance outperforms direct prediction for four classifiers and eight reference-based representations, whereas L2-to-L1 inheritance benefits four configurations in each track. Moreover, inheriting L1 directly from L3 also outperforms inheritance from L2 for five classifiers and all nine reference-based representations. Thus, intermediate-level predictions do not necessarily yield more reliable ancestors than finer-level predictions.

\begin{table}[t]
\centering
\caption{Direct versus inherited known-ancestor attribution on U-L3 and U-L2 queries (top-1 ACC, \%). Each entry is Direct / Inherited. U-L3 retains enrolled L1/L2 ancestors; U-L2 retains only L1. Classifier-based and reference-based tracks use 10,000/6,000 and 2,000/1,200 U-L3/U-L2 queries, respectively.}
\label{tab:supp_inheritance_unknown}
\resizebox{\linewidth}{!}{%
\begin{tabular}{lccccc}
\toprule
& \multicolumn{3}{c}{U-L3} & \multicolumn{2}{c}{U-L2} \\
\cmidrule(lr){2-4}\cmidrule(l){5-6}
Method & $L2\!\leftarrow\!L3$ & $L1\!\leftarrow\!L2$ & $L1\!\leftarrow\!L3$ & $L1\!\leftarrow\!L2$ & $L1\!\leftarrow\!L3$ \\
\midrule
\multicolumn{6}{l}{\textit{Classifier-based}} \\
DNA-Det & 21.72 / \textbf{35.24} & \textbf{89.11} / 88.29 & 89.11 / \textbf{91.28} & 57.63 / \textbf{63.95} & 57.63 / \textbf{59.08} \\
RepMix & \textbf{35.62} / 29.49 & \textbf{87.17} / 86.75 & 87.17 / \textbf{87.36} & 55.37 / \textbf{64.98} & 55.37 / \textbf{60.83} \\
DE-FAKE & 14.83 / \textbf{14.93} & 79.57 / \textbf{83.16} & 79.57 / \textbf{82.87} & \textbf{60.45} / 60.42 & \textbf{60.45} / 55.72 \\
POSE & \textbf{19.67} / 16.83 & \textbf{80.19} / 60.51 & \textbf{80.19} / 71.48 & \textbf{54.18} / 43.98 & \textbf{54.18} / 46.47 \\
UA (CLIP-B/16@224) & \textbf{30.39} / 26.21 & 78.94 / \textbf{84.12} & 78.94 / \textbf{83.67} & 54.57 / \textbf{57.12} & 54.57 / \textbf{56.95} \\
UA (CLIP-L/14@336) & \textbf{39.98} / 37.68 & \textbf{92.08} / 88.38 & \textbf{92.08} / 88.93 & \textbf{73.28} / 63.25 & \textbf{73.28} / 64.77 \\
\midrule
\multicolumn{6}{l}{\textit{Reference-based}} \\
CLIP-B/16@224 (L6) & 12.05 / \textbf{19.85} & \textbf{83.85} / 81.75 & \textbf{83.85} / 81.55 & \textbf{68.92} / 53.17 & \textbf{68.92} / 46.33 \\
CLIP-L/14@336 (L12) & 20.90 / \textbf{26.50} & \textbf{86.15} / 85.85 & 86.15 / \textbf{86.20} & \textbf{65.00} / 63.58 & \textbf{65.00} / 55.75 \\
Model Synthesis & 22.40 / \textbf{47.75} & 67.55 / \textbf{76.85} & 67.55 / \textbf{88.00} & \textbf{55.33} / 45.50 & \textbf{55.33} / 55.17 \\
LIDA-Full & 7.60 / \textbf{8.40} & \textbf{87.65} / 78.10 & \textbf{87.65} / 75.60 & 40.58 / \textbf{51.58} & 40.58 / \textbf{47.08} \\
OmniDFA-Part1 & 19.90 / \textbf{28.00} & \textbf{90.50} / 85.45 & 90.50 / \textbf{90.85} & 49.00 / \textbf{58.92} & 49.00 / \textbf{53.08} \\
OmniDFA-Part2 & 17.85 / \textbf{27.15} & \textbf{71.80} / 71.65 & 71.80 / \textbf{91.20} & 51.33 / \textbf{55.42} & 51.33 / \textbf{57.50} \\
OmniDFA-Part3 & 18.80 / \textbf{25.90} & \textbf{90.40} / 88.85 & 90.40 / \textbf{91.40} & 43.17 / \textbf{62.17} & 43.17 / \textbf{58.08} \\
OmniDFA-ZeroShot & 17.40 / \textbf{31.40} & 77.15 / \textbf{79.35} & 77.15 / \textbf{93.80} & 46.92 / \textbf{52.50} & 46.92 / \textbf{50.50} \\
FSD-Attr & 10.55 / \textbf{15.85} & \textbf{89.50} / 80.50 & \textbf{89.50} / 80.75 & 50.25 / \textbf{52.50} & 50.25 / \textbf{55.08} \\
\bottomrule
\end{tabular}}
\vspace{-4mm}
\end{table}

\subsubsection{Inheritance under Source Novelty}
\label{sec:supp_inheritance_novelty}

We next examine known-ancestor recovery under source novelty (\cref{tab:supp_inheritance_unknown}). U-L3 retains enrolled L1/L2 ancestors, whereas U-L2 retains only L1. Projections from unknown levels are forced candidate decisions, and the comparisons do not evaluate rejection of unseen identities. In contrast to the consistent Known L3-to-L2 gains, U-L3 inheritance improves family accuracy for only two of six classifiers, but all nine reference-based representations. For U-L3 paradigm recovery, L3-to-L1 inheritance improves over direct prediction for four classifiers and six reference-based representations, versus two in each track for L2-to-L1 inheritance. The relative advantage of inheriting L1 from L3 rather than L2 also diminishes across test populations: it holds for 5/6 classifiers and 9/9 reference-based representations on Known queries, 4/6 and 7/9 on U-L3, but only 2/6 and 3/9 on U-L2. Under U-L2, for example, L3-to-L1 inheritance reduces CLIP-B/16@224 (L6) accuracy by 22.59 percentage points (pp) relative to direct L1 prediction, while improving OmniDFA-Part3 by 14.91 pp. Hence, inheritance does not consistently improve valid-ancestor recovery. These test populations differ in source composition, so the changes cannot be attributed solely to novelty depth.

\subsubsection{Family-Dependent Error Migration}
\label{sec:supp_inheritance_migration}

We further partition Known queries by the number of enrolled instances in the ground-truth family: 36 families are singletons and 10 contain multiple instances, accounting for 23.84\% and 76.16\% of queries, respectively. All 15 configurations exhibit the same directional trade-off (\cref{tab:supp_inheritance_migration}): L3-to-L2 inheritance decreases singleton accuracy but increases multi-instance accuracy. The changes are $-32.04$ to $-0.21$ pp and $+2.52$ to $+37.37$ pp for classifiers, compared with $-11.03$ to $-3.47$ pp and $+20.57$ to $+69.02$ pp for reference-based representations. Paired error counts reveal a difference between tracks. All six classifiers correct some singleton queries through inheritance, but incur more new singleton errors. In contrast, none of the nine reference-based representations corrects a singleton query that was misclassified by direct L2 attribution. The latter behavior can be explained by their shared L3 scores and aggregation rules.

\begin{table}[t]
\centering
\caption{Family-dependent changes in Known L2 accuracy under L3-to-L2 inheritance. S/M denote singleton/multi-instance families; $\Delta$ is inherited minus direct ACC (pp). C/L are the numbers of corrected/lost queries. C counts predictions incorrect under direct attribution but correct under inheritance, and L counts the reverse. The classifier-based track contains 36,000/115,000 S/M queries and the reference-based track 3,600/11,500.}
\label{tab:supp_inheritance_migration}
\footnotesize
\resizebox{\linewidth}{!}{%
\begin{tabular}{lrrrr}
\toprule
& \multicolumn{2}{c}{ACC change (pp)} & \multicolumn{2}{c}{Corrected / Lost (count)} \\
\cmidrule(lr){2-3}\cmidrule(l){4-5} Method & S: $\Delta$ & M: $\Delta$ & S: C/L & M: C/L \\
\midrule
\multicolumn{5}{l}{\textit{Classifier-based}} \\
DNA-Det & -32.04 & +37.37 & 484 / 12,019 & 51,445 / 8,470 \\
RepMix & -12.79 & +6.01 & 513 / 5,119 & 9,205 / 2,296 \\
DE-FAKE & -9.23 & +17.12 & 1,667 / 4,989 & 23,834 / 4,147 \\
POSE & -6.89 & +9.77 & 2,357 / 4,836 & 11,559 / 327 \\
UA (CLIP-B/16@224) & -1.43 & +15.29 & 408 / 923 & 21,148 / 3,570 \\
UA (CLIP-L/14@336) & -0.21 & +2.52 & 178 / 252 & 3,047 / 149 \\
\midrule
\multicolumn{5}{l}{\textit{Reference-based}} \\
CLIP-B/16@224 (L6) & -5.69 & +50.76 & 0 / 205 & 6,209 / 372 \\
CLIP-L/14@336 (L12) & -3.47 & +52.84 & 0 / 125 & 6,270 / 193 \\
Model Synthesis & -5.47 & +69.02 & 0 / 197 & 8,024 / 87 \\
LIDA-Full & -7.83 & +20.57 & 0 / 282 & 2,828 / 463 \\
OmniDFA-Part1 & -7.50 & +50.90 & 0 / 270 & 6,334 / 481 \\
OmniDFA-Part2 & -9.75 & +59.72 & 0 / 351 & 6,967 / 99 \\
OmniDFA-Part3 & -8.39 & +58.25 & 0 / 302 & 6,999 / 300 \\
OmniDFA-ZeroShot & -7.39 & +54.69 & 0 / 266 & 6,607 / 318 \\
FSD-Attr & -11.03 & +37.16 & 0 / 397 & 4,462 / 189 \\
\bottomrule
\end{tabular}}
\vspace{-4mm}
\end{table}

\subsubsection{Aggregation-Dependent Family Preference}
\label{sec:supp_inheritance_aggregation}

Reference-based direct L2 attribution averages L3 scores within each enrolled family (\cref{eq:hierarchy_mean}), whereas inheriting the top-ranked L3 instance is equivalent to family-wise max aggregation:
\begin{equation}
\label{eq:supp_inheritance_max}
\hat{a}_{\mathrm{inh}}(x) = \arg\max_{a} \max_{g\in\mathcal{G}_a}s_3(x,g).
\end{equation} 
For a singleton family $a$, mean and maximum scores coincide, whereas the maximum score of any competing multi-instance family cannot be lower than its mean. Consequently, excluding tie-breaking effects, a singleton family correctly selected by max aggregation must also be selected by mean aggregation. This explains the absence of inherited-only singleton corrections in \cref{tab:supp_inheritance_migration}.

Mean aggregation assigns 45.38--95.20\% of Known queries to singleton families, far exceeding their 23.84\% true share (\cref{tab:supp_inheritance_ref_bias}). Inheritance reduces this share to 23.67--26.87\%. Across all nine representations, family size is negatively correlated with family-wise L2 accuracy under mean aggregation (Spearman $\rho=-0.712$ to $-0.429$), with weaker associations after inheritance ($\rho=-0.343$ to $+0.375$). These findings are consistent with the class-wise disparities in \cref{fig:supp_known_l1_l2_classwise_recall}. Max aggregation can favor families with more candidate instances, and structurally consistent inherited predictions need not be correct. Consequently, the Known accuracy gains do not establish an unbiased decision rule or improved unknown-source rejection.

\begin{table}[t]
\centering
\caption{Reference-based family-size diagnostics on 15,100 Known queries. Singleton pred. is the share (\%) of predictions assigned to singleton families (true share: 23.84\%). $\rho$ is Spearman's correlation between family size and family-wise L2 ACC over 46 families. Mean/Inh. denote direct/inherited attribution.}
\label{tab:supp_inheritance_ref_bias}
\resizebox{\linewidth}{!}{%
\begin{tabular}{lrrrr}
\toprule
& \multicolumn{2}{c}{Singleton pred. (\%)}
& \multicolumn{2}{c}{Spearman $\rho$} \\
\cmidrule(lr){2-3}\cmidrule(l){4-5}
Representation & Mean & Inh. & Mean & Inh. \\
\midrule
CLIP-B/16@224 (L6) & 48.65 & 24.28 & -0.429 & +0.169 \\
CLIP-L/14@336 (L12) & 45.38 & 24.25 & -0.569 & +0.004 \\
Model Synthesis & 83.52 & 26.87 & -0.651 & -0.161 \\
LIDA-Full & 80.67 & 23.73 & -0.448 & +0.375 \\
OmniDFA-Part1 & 73.66 & 24.20 & -0.675 & -0.193 \\
OmniDFA-Part2 & 95.20 & 23.67 & -0.712 & -0.183 \\
OmniDFA-Part3 & 85.26 & 23.75 & -0.696 & -0.139 \\
OmniDFA-ZeroShot & 86.09 & 24.93 & -0.700 & -0.343 \\
FSD-Attr & 88.65 & 24.47 & -0.621 & +0.110 \\
\bottomrule
\end{tabular}}
\vspace{-4mm}
\end{table}

\section{Limitations}

\noindent\textbf{Data heterogeneity and potential shortcuts.}~HieraSIA-Bench integrates heterogeneous data sources, and within-source semantic stratification does not ensure semantic alignment across generators. Source labels may remain correlated with content distributions, collection provenance, generation settings, and acquisition attributes. Consequently, observed performance differences cannot be attributed exclusively to generator-specific forensic traces or source novelty.

\noindent\textbf{Source taxonomy and novelty coverage.}~Source identities rely on documented model lineage and version information, which may be incomplete or ambiguous, particularly for proprietary generators. The three-level, single-parent hierarchy simplifies potentially complex model relationships, while uneven family coverage limits source representativeness. Moreover, source novelty is evaluated only within known generation paradigms.

\noindent\textbf{Evaluation scope and deployment.}~Differences in supervision, external pretraining, query populations, and decision rules limit direct comparability across evaluation tracks. Rejection thresholds calibrated on Known validation data may not generalize to unseen source distributions or deployment conditions. Robustness to post-processing and temporal shifts remains to be systematically evaluated.

\noindent\textbf{Data redistribution and reproducibility.}~Redistribution of third-party images is subject to their original licenses and usage restrictions. Exact reproduction may be limited by unavailable checkpoints, evolving proprietary services, and incomplete historical generation settings.

\end{document}